\documentclass{article}

\ifdefined\pdfminorversion
\fi

\PassOptionsToPackage{numbers, compress}{natbib}

\usepackage[main, final]{neurips_2026}

\usepackage[utf8]{inputenc}
\usepackage[T1]{fontenc}
\usepackage{hyperref}
\usepackage{url}
\usepackage{booktabs}
\usepackage{amsfonts}
\usepackage{microtype}
\usepackage{graphicx}
\usepackage{subcaption}
\usepackage[table]{xcolor}
\usepackage{amsmath}
\usepackage{amssymb}
\usepackage{mathtools}
\usepackage{wrapfig}
\usepackage{caption}
\usepackage{enumitem}
\usepackage{placeins}
\usepackage[capitalize,noabbrev]{cleveref}
\usepackage{multirow}

\usepackage{amsmath,amsfonts,bm}

\def\eqref#1{equation~\ref{#1}}

\def\1{\bm{1}}

\def\rx{{\textnormal{x}}}

\def\rmP{{\mathbf{P}}}

\def\rmW{{\mathbf{W}}}

\def\mD{{\bm{D}}}
\def\mE{{\bm{E}}}

\DeclareMathAlphabet{\mathsfit}{\encodingdefault}{\sfdefault}{m}{sl}
\SetMathAlphabet{\mathsfit}{bold}{\encodingdefault}{\sfdefault}{bx}{n}

\def\gL{{\mathcal{L}}}

\def\gS{{\mathcal{S}}}
\def\gT{{\mathcal{T}}}

\def\gX{{\mathcal{X}}}

\def\sR{{\mathbb{R}}}

\def\sZ{{\mathbb{Z}}}

\newcommand{\R}{\mathbb{R}}

\newcommand{\sigmoid}{\sigma}

\newcommand{\Softmax}{\operatorname{softmax}}
\newcommand{\GELU}{\operatorname{GELU}}
\newcommand{\LN}{\operatorname{LN}}
\newcommand{\MLP}{\operatorname{MLP}}

\title{Revisiting Autoregressive GCNs\\for Vehicle Routing Problems}

\author{%
  \textbf{Zhipeng Zhong}$^{1,*}$ \quad \textbf{Junquan Huang}$^{1,2,*}$ \quad \textbf{Yu Huang}$^{2}$ \quad \textbf{Boyuan Zheng}$^{2}$ \\
  \textbf{Jungang Li}$^{2}$ \quad \textbf{Zihao Dongfang}$^{2}$ \quad \textbf{Song Dai}$^{2}$ \quad \textbf{Xuming Hu}$^{2}$ \quad \textbf{Zong-Gan Chen}$^{1,\dagger}$ \\
  \textnormal{$^{1}$School of Computer Science, South China Normal University} \\
  \textnormal{$^{2}$AI Thrust, The Hong Kong University of Science and Technology (Guangzhou)}
}

\hypersetup{%
  pdftitle={Revisiting Autoregressive GCNs for Vehicle Routing Problems},
  pdfauthor={Zhipeng Zhong, Junquan Huang, Yu Huang, Boyuan Zheng, Jungang Li, Zihao Dongfang, Song Dai, Xuming Hu, Zong-Gan Chen}
}

\date{}

\makeatletter
\renewcommand{\thefootnote}{\fnsymbol{footnote}}
\makeatother

\begin{document}

\maketitle

\begingroup
\renewcommand{\thefootnote}{\fnsymbol{footnote}}
\footnotetext[1]{Equal contribution: \texttt{zhipeng@m.scnu.edu.cn}, \texttt{jewel.huang@connect.hkust-gz.edu.cn}}
\footnotetext[2]{Corresponding author: \texttt{charleszg@qq.com}}
\endgroup

\begin{abstract}
Autoregressive (AR) Attention Models have become the dominant paradigm in neural solvers for vehicle routing problems (VRPs), while GCNs are almost exclusively paired with non-autoregressive (NAR) decoding and post-search algorithms. In this work, we revisit the role of decoding strategies and model properties in neural VRP solvers, and challenge the conventional pairing of NAR decoding with GCNs. We propose AR-GCN, an efficient and generalizable architecture for both Symmetric and Asymmetric VRPs (SVRPs and AVRPs). Extensive benchmarks across multiple tasks show that AR-GCN achieves advanced generalization performance, particularly on AVRPs (e.g., achieving an optimality gap of \textbf{1.64\%} on ATSP-1K and \textbf{-5.29\%} on ACVRP-1K). In particular, AR-GCN requires only \textbf{0.628M} learnable parameters and \textbf{3-epoch} training, providing new insights into the design of AR solvers for general VRPs.  Our code and data are publicly available at \textcolor{blue!60!black}{\url{https://github.com/HamJewel/AR-GCN-VRP}.}
\end{abstract}

\section{Introduction}
\label{sec:introduction}
With the rapid development of Neural Combinatorial Optimization~(NCO), various paradigms leveraging neural models have emerged to solve Vehicle Routing Problems~(VRPs), such as the Traveling Salesman Problem (TSP) and the Capacitated Vehicle Routing Problem~(CVRP). Heatmap-guided methods and constructive methods are two representative frameworks among the many solution paradigms. Specifically, heatmap-guided methods~\citep{GatedGCN,Att-GCN,DIFUSCO} generate edge-indicative heatmaps in a \textbf{non-autoregressive}~(NAR) manner, and then leverage these heatmaps to guide post-search algorithms to obtain concrete route solutions. In contrast, constructive methods~\citep{Attention,MatNet,LEHD} adopt an \textbf{autoregressive}~(AR) strategy to iteratively predict the next node, thereby progressively constructing a complete tour. Based on a synthesis of prior work, there exist conventional pairings between model architectures and decoding strategies: NAR decoding is commonly combined with Graph Convolutional Networks (GCNs), while AR decoding is typically paired with Attention Models. Adhering to these established configurations has left the performance potential of combining AR decoding with GCNs largely underexplored.

\paragraph{Revisiting Edge Awareness for Asymmetry}
Symmetric VRPs~(SVRPs) in Euclidean space have been extensively studied over a long period of time. Recently, Asymmetric VRPs~(AVRPs) have gained increasing interest in the field, as their formulations are closer to real-world scenarios and more challenging. SVRPs can be represented either by explicit node coordinates or by a distance matrix, whereas AVRPs can only be fully represented using a distance matrix. This also implies that node-aware models cannot solve AVRPs, whereas edge-aware models can handle both SVRPs and AVRPs. However, Vanilla Attention Models are node-aware in nature: they only encode node coordinates and therefore cannot handle AVRPs. Furthermore, Anisotropic GCNs with Gating Mechanism~\citep{ResGatedGCN} are inherently edge-aware, yet they have not been well exploited on AVRPs. \citet{UniCO} propose an Asymmetric TSP solver using GCNs in heatmap-based (NAR) paradigms, but its performance is limited under NAR decoding. Overall, it is worthwhile to revisit and fully leverage the potential of Anisotropic GCNs for AVRPs.

\begin{figure}[htbp]
  \centering
  \hfill
  \includegraphics[width=0.329\linewidth]{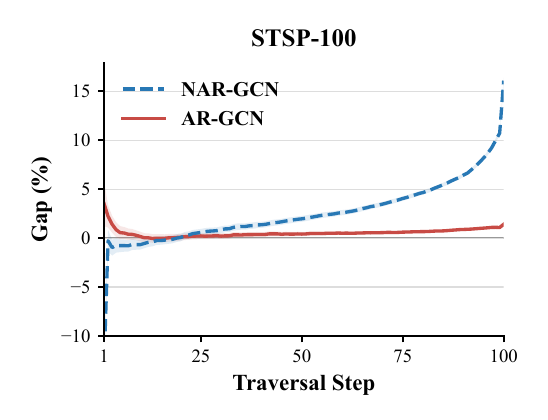}
  \hfill
  \includegraphics[width=0.329\linewidth]{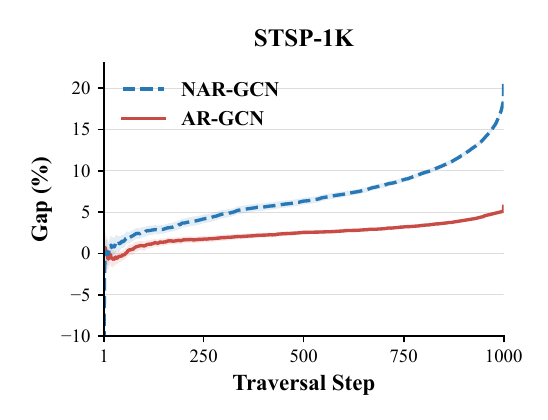}
  \hfill
  \includegraphics[width=0.329\linewidth]{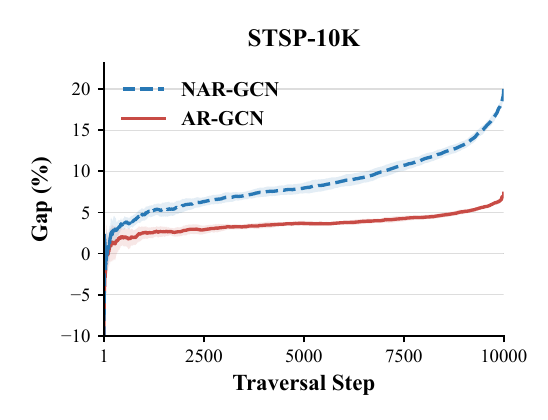}
  \hfill
  \captionsetup{font=small}
  \caption{Cumulative optimality gap versus the number of traversal steps for AR-GCN and NAR-GCN.}
  \label{fig:dynamic_decision}
\end{figure}

\paragraph{Revisiting Dynamic Decision-Making Capability}
Our study reveals that different decoding strategies lead to variations in the dynamic decision-making capability of models. Specifically, when Greedy Search is used to obtain tour solutions, heatmap-guided (NAR) methods are more prone to getting stuck in local optima, whereas constructive (AR) methods exhibit better generalization performance. As shown in \cref{fig:dynamic_decision}, the cumulative optimality gap of AR-GCN and NAR-GCN on Symmetric TSPs evolves as the number of traversal steps increases. At each step, the gap is calculated based on the cumulative route length over all preceding traversal steps, reflecting the overall quality of the sequential decisions made up to that point. We observe that the gap of NAR-GCN gradually increases as the search progresses, with its growth rate becoming particularly pronounced in the later stages. In contrast, AR-GCN maintains a relatively stable optimality gap throughout the process. The reason is that NAR decoding generates a static heatmap in a single forward pass, lacking the ability to perform dynamic corrections during post-search. As a result, when combined with Greedy Search, errors accumulate progressively, thereby degrading solution quality. In contrast, AR-GCN continuously constructs, embeds, and encodes subgraphs during step-by-step prediction, adapting its predictions to the dynamically evolving routing state. Furthermore, NAR decoding heavily relies on post-search algorithms~\citep{LKH,Att-GCN,RsGCN} to refine greedy solutions, which are often based on carefully hand-crafted designs, thereby limiting the flexibility of the solution process.

\paragraph{Combining Anisotropic GCN with AR Decoding}
We revisit GCN-based routing solvers within an autoregressive framework. By synergizing the advantages of Anisotropic GCN and AR decoding, we propose \textbf{\underline{A}uto\underline{R}egressive \underline{GCN}} (AR-GCN), an efficient and generalizable constructive method for solving SVRPs and AVRPs. In addition, we introduce \textbf{Min-Max Clamp} (MMC), a more universal edge normalization method that does not rely on explicit coordinates. MMC is designed to mitigate the influence of start-node outliers on normalization. Empirically, AR-GCN achieves lightweight and efficient networks while exhibiting superior cross-scale and cross-distribution generalization. In particular, our AR-GCN demonstrates remarkable training and parameter efficiency; it achieves superior performance on both SVRPs and AVRPs, with only 0.628M learnable parameters and 3-epoch training on 200K instances. We summarize our primary contributions as follows:
\begin{itemize}[leftmargin=15pt]
    \item We revisit the effects of AR and NAR decoding on GCNs for VRPs. We propose AR-GCN and demonstrate its superior dynamic decision-making capability and its intrinsic suitability to AVRPs, which are often overlooked by prior studies.
    \item Our AR-GCN exhibits high training efficiency, achieving rapid convergence within only 3-epoch training on 200K instances. Furthermore, AR-GCN contains only 0.628M learnable parameters, which is substantially fewer than those of competing baselines.
    \item We evaluate AR-GCN on both SVRPs and AVRPs, achieving advanced cross-scale and cross-distribution generalization. Our findings provide valuable insights into the design of edge-aware models for AVRPs.
\end{itemize}

\section{Related Work}
\label{sec:related_work}
\paragraph{Solution Paradigms for VRPs}
The main solution paradigms of neural VRP solvers include constructive methods~\citep{Attention, BQ-NCO}, heatmap-guided methods~\citep{GatedGCN, Att-GCN}, divide-and-conquer methods~\citep{H-TSP, GLOP}, and reconstruction-based methods~\citep{SIL, DRHG}, among others. Among these solution paradigms, Attention Models~\citep{Attention} and Gated GCNs~\citep{GatedGCN} constitute two classical and effective model backbones. Specifically, Attention Models integrate node features through Attention Mechanisms, whereas Gated GCNs leverage Gating Mechanism that projects edge features into gating scores, thereby modulating graph convolutions and integrating both node and edge features. As observed, NAR decoding is commonly adopted in heatmap-guided methods, whereas AR decoding is more widely used across different paradigms. Furthermore, Attention Models paired with AR decoding and Gated GCNs paired with NAR decoding represent conventional paradigms, whereas the potential of Gated GCNs paired with AR decoding remains underexplored.

\paragraph{Generalization in SVRPs}
Cross-scale and cross-distribution generalization are important objectives in related research, where input normalization plays a key role in achieving them. INViT~\citep{INViT} and RsGCN~\citep{RsGCN} propose the Invariant Nested View and Uniform Unit Square Projection, respectively. The former normalizes the coordinates of subgraph nodes, while the latter normalizes the lengths of subgraph edges. Both methods first construct subgraphs based on $k$-Nearest Neighbors ($k$-NN), then compute normalization coefficients using coordinate statistics, and finally normalize the subgraphs. They greatly facilitate cross-scale and cross-distribution generalization for SVRPs; however, due to their reliance on coordinate statistics, neither method is applicable to AVRPs.

\paragraph{Extension to AVRPs}
Vanilla Attention Models~\citep{LEHD, INViT} rely solely on node coordinates as input and focus on undirected-structure features between nodes, making them ineffective for AVRPs. To address this limitation, MatNet~\citep{MatNet} and GOAL~\citep{GOAL} introduce Mixed Attention Mechanisms to incorporate directed edge features. Specifically, MatNet conducts low-dimensional fusion by linearly combining edge lengths with attention scores, whereas GOAL performs high-dimensional fusion through additive integration of node and edge features. Moreover, GREAT~\citep{GREAT} proposes a Graph Edge Attention Network for information propagation along edges.
Notably, the edge-level Gating Mechanism in Gated GCNs possesses an anisotropic modeling property, making it inherently suitable for AVRPs. MatDIFFNet~\citep{UniCO} further leverages this property for Asymmetric TSPs, which adopts a generative decoder with NAR decoding. However, existing GCN-based solvers for AVRPs exhibit limited performance, and the suitability of their anisotropic property for AVRPs has not been fully exploited. Furthermore, the weak dynamic decision-making capability caused by NAR decoding has become a limiting factor for the performance of Gated GCNs on AVRPs.

\section{Preliminaries}
\label{sec:preliminaries}

TSP and CVRP in two-dimensional (2D) space are classic combinatorial optimization problems. In this paper, we aim to minimize the total length of Hamiltonian cycles that visit each customer node exactly once. Let STSP/ATSP-$n$ denote Symmetric/Asymmetric TSPs with $n$ customer nodes. Similarly, let SCVRP/ACVRP-$n$ denote Symmetric/Asymmetric CVRPs consisting of $n$ customers and \textbf{one depot}. We define the node set as $\gX_n=\{\rx_i\}_{i=1}^n$ for TSPs and $\gX_n=\{\rx_i\}_{i=0}^n$ for CVRPs, where an additional $\rx_0$ denotes the depot for CVRPs. Furthermore, CVRP incorporates vehicle capacity and customer demands, imposing a constraint that the remaining vehicle capacity must not be less than the demand of the customer to be served.

For SVRPs, each node can be represented by specific 2D coordinates; however, this does not apply to AVRPs with non-Euclidean metrics. To provide a unified representation for both SVRPs and AVRPs, we employ the distance matrix $\mD$ to characterize pairwise distances, where $\mD\in\R^{n\times n}$ for TSPs and $\mD\in\R^{(n+1)\times (n+1)}$ for CVRPs. Given a tour $\pi$, its total length $L$ is defined as \cref{eq:tour_length}. Note that unlike a TSP tour which forms a single Hamiltonian cycle, a complete CVRP tour is composed of several Hamiltonian sub-tours, each starting from and ending at the depot to satisfy vehicle capacity constraints.
\begin{align}
  L(\pi, \mD) = \sum_{i=1}^{|\pi|-1} D\left(\rx_{\pi_i}, \rx_{\pi_{i+1}}\right).
  \label{eq:tour_length}
\end{align}

\section{Methodology}
\label{sec:methodology}

\subsection{Subgraph Embedding}
At each step of the autoregressive prediction~\citep{BQ-NCO, INViT}, we construct a subgraph $\gS$ based on the current state, where $\gS$ is a subset of the global node set $\gX$. Specifically, $\gS_1$ denotes the starting node, $\gS_2$ denotes the current node, and $\gS_{3\sim(k+2)}$ denote the candidate nodes. Moreover, $k$-NN sparsification can be optionally enabled. When enabled, $\gS_{3\sim (k+2)}$ denotes the $k$ nearest unvisited nodes; otherwise, it denotes all unvisited nodes. Subsequently, we index the global distance matrix $\mD$ using $\gS$ to obtain the subgraph distance matrix $\mE \in \sR^{(k+2)\times(k+2)}$, where $E_{i,j}$ denotes the distance of $s_i\rightarrow s_j$. Furthermore, three independent tensors $\rmP_{1\sim3} \in \sR^h$ are randomly initialized to represent the starting node, the current node, and the candidate nodes, respectively. Finally, the subgraph is embedded into the $h$-dimensional space as follows:
\begin{align}
  e_{i,j}^0=\rmW_1\tilde{E}_{i,j},\ \ x_1^0&=\rmP_1,\ \ x_2^0=\rmP_2,\ \ x_{3:}^0=\rmP_3, \\
  x_i^0&=x_i^0+
  \begin{cases}
    \rmW_2 \dfrac{r}{c}, & i = 2, \\[7pt]
    \rmW_2 \dfrac{q_i}{c}, & \text{otherwise},
  \end{cases}
\end{align}
where $e_{i,j}^0$ and $x_i^0$ denote the edge $s_i\rightarrow s_j$ and node $s_i$ embeddings, respectively. $\mathbf{W}_1, \mathbf{W}_2 \in \mathbb{R}^{h \times 1}$ are learnable parameter matrices, and $:$ denotes the slicing operation. Specifically, for CVRP, $x_i^0\ \left(i\neq2\right)$ and $x_2^0$ are augmented with the demand embedding and the remaining capacity embedding, respectively, where $r$ denotes the remaining vehicle capacity, $q_i$ denotes the demand of node $s_i$, and $c$ denotes the maximum vehicle capacity. Moreover, $\tilde{\mE}$ is obtained by normalizing $\mE$ as described in \cref{sec:mmc} to ensure stable representations.

\subsection{Min-Max Clamp}
\label{sec:mmc}
Input normalization~\citep{RsGCN,INViT,GLOP} is crucial for improving generalization performance. Meanwhile, outliers can adversely affect the quality of normalization. Specifically, as a tour extends, the current node may become increasingly distant from the starting node, giving rise to pronounced distance outliers. To address outlier starting nodes, INViT~\citep{INViT} proposes clipping the coordinates of the starting node, which relies on the specific coordinate values. To eliminate the dependence on explicit coordinates and enable general applicability to distance-matrix inputs, we introduce Min-Max Clamp as defined in \cref{eq:clamp,eq:reset,eq:scale}:
\begin{align}
  \textbf{\texttt{Clamp}: }&E_{i,1}= \min\left(\max\left(E_{i,2:}\right), E_{i,1}\right),\ i\neq1,
  \label{eq:clamp} \\
  \textbf{\texttt{Reset}: }&E_{1,:}= \mathbf{0},
  \label{eq:reset} \\
  \textbf{\texttt{Scale}: }&E_{i,j}= \frac{E_{i,j} - \min\left(\mE\right)}{\max\left(\mE\right) - \min\left(\mE\right)},
  \label{eq:scale}
\end{align}
where $E_{i,1}$ denotes the edge length from a non-starting node to the starting node; $E_{i,2:}$ denotes the edge lengths among non-starting nodes; $E_{1,:}$ denotes the edge lengths from the starting node to other nodes. First, we apply \texttt{Clamp} to the edges $s_i \rightarrow s_1$. Notably, \texttt{Clamp} is an asymmetric operation, meaning that $E_{i,1}$ and $E_{1,i}$ do not affect each other, which accounts for the input of AVRPs.  Next, we \texttt{Reset} the edges $s_1 \rightarrow s_i$ to zero. This is motivated by the fact that, in VRPs, the model primarily focuses on 1) edges from the current node to candidate nodes and 2) edges from candidate nodes back to the starting node, whereas 3) edges from the starting node to candidate nodes are \textbf{not} traversed in practice and thus have limited relevance. \texttt{Reset} can remove the bias introduced by $s_1 \rightarrow s_i$. Finally, we apply Min-Max \texttt{Scale} to the entire edge matrix, where $\min(\mE)\equiv0$ in practice.

\subsection{Autoregressive GCN (AR-GCN)}
\label{sec:ar_gcn}

\paragraph{Encoding}
To better represent AVRPs, AR-GCN employs dual node representations~\citep{MatNet, UniCO}. \cref{fig:encoder} illustrates the architecture of a single encoder layer, which consists of a shared edge convolution and two node convolutions corresponding to outgoing and incoming nodes (out-node and in-node), respectively. In detail, the $\ell$-th ($\ell \in \sZ^+$) layer encoder is formally defined in \cref{eq:edge_conv,eq:edge_refine,eq:gating,eq:out_node_convolution,eq:in_node_convolution,eq:out_node_refinement,eq:in_node_refinement}:
\begin{figure}[htbp]
  \centering
  \begin{minipage}[c]{0.39\linewidth}
    \centering
    \includegraphics[width=\linewidth]{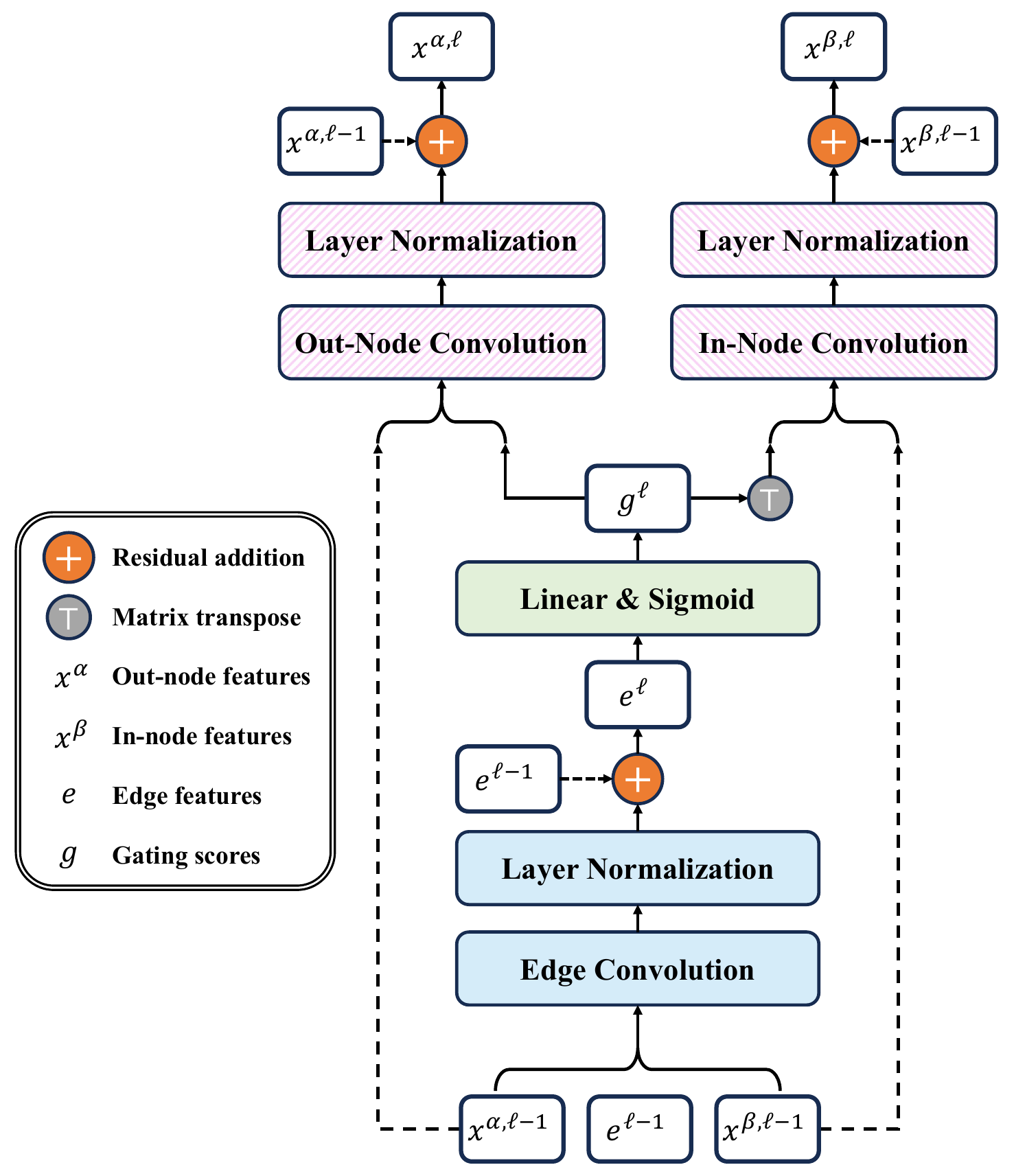}
    \captionsetup{font=small}
    \caption{Overview of the encoder architecture in AR-GCN.}
    \label{fig:encoder}
  \end{minipage}
  \hfill
  \begin{minipage}[c]{0.60\linewidth}
    \begin{align}
      e^\ell_{i,j}&=\rmW^\ell_3 e^{\ell-1}_{i,j} \odot (\rmW^\ell_4 x^{\alpha,\ell-1}_i + \rmW^\ell_5 x^{\beta,\ell-1}_j),
      \label{eq:edge_conv} \\
      e^\ell_{i,j}&=e^{\ell-1}_{i,j}+\LN\left(e^\ell_{i,j}\right),
      \label{eq:edge_refine} \\
      g^\ell_{i,j}&=\sigmoid\left(\rmW^\ell_6 e^\ell_{i,j}\right),
      \label{eq:gating} \\
      x^{\alpha,\ell}_i&=\sum_{j=1}^{k+2}\left(\rmW^\ell_7 x^{\alpha,\ell-1}_j\odot g^\ell_{i,j}\right)\oslash\Big(\sum_{j=1}^{k+2}g^\ell_{i,j}+\epsilon\Big),
      \label{eq:out_node_convolution} \\
      x^{\beta,\ell}_i&=\sum_{j=1}^{k+2}\left(\rmW^\ell_8 x^{\beta,\ell-1}_j\odot g^{\ell,\scriptscriptstyle \top}_{i,j}\right)\oslash\Big(\sum_{j=1}^{k+2}g^{\ell,\scriptscriptstyle \top}_{i,j}+\epsilon\Big),
      \label{eq:in_node_convolution} \\
      x^{\alpha,\ell}_i&=x^{\alpha,\ell-1}_i+\LN\left(x^{\alpha,\ell}_i\right),
      \label{eq:out_node_refinement} \\
      x^{\beta,\ell}_i&=x^{\beta,\ell-1}_i+\LN\left(x^{\beta,\ell}_i\right),
      \label{eq:in_node_refinement}
    \end{align}
  \end{minipage}
\end{figure}

\FloatBarrier

where $e^\ell_{i,j}$ denotes the edge features; $g^\ell_{i,j}$ denotes the gating scores; $x^{\alpha,\ell}_i$ and $x^{\beta,\ell}_i$ denote the out-node and in-node features, respectively; $\rmW^\ell_{3\sim8} \in \sR^{h \times h}$ are learnable parameter matrices; $\LN$ denotes Layer Normalization~\citep{LN}; $\sigmoid$ denotes the sigmoid function; $\top$ denotes the matrix transpose operation; $\odot$ and $\oslash$ denote element-wise multiplication and division, respectively; $\epsilon$ denotes a small constant added to prevent division by zero. Specifically, dual-node features are first integrated through edge convolution (Eq.~\ref{eq:edge_conv}). The resulting edge features are then projected into gating scores (Eq.~\ref{eq:gating}), where $\rmW_6^\ell$ is used to prevent mean drift from causing gating scores to lose discriminative power. Finally, dual-node convolutions are performed independently with mean aggregation modulated by gating scores (Eqs.~\ref{eq:out_node_convolution} and~\ref{eq:in_node_convolution}). Additionally, the dual-node features are initialized with the same embedding as $x_i^{\alpha,0} = x_i^{\beta,0} = x_i^0$.

\paragraph{Decoding}

The decoding logits are computed based on dual-node features, and the cross-entropy loss is subsequently applied to optimize the model, as formulated in~\cref{eq:logits,eq:loss}:
\begin{align}
  \hat{y}_i &=
  \begin{cases}
    \MLP\left(x^{\alpha,l}_i \parallel x^{\beta,l}_i\right):\sR^{2h} \to \sR^1, &i\notin\{1,2\}\\
    -\boldsymbol{\infty}, &\text{otherwise}
  \end{cases}
  , \label{eq:logits}\\
  \gL &= -\sum_{i=1}^{k+2}y_{i}\log \Softmax\left(\hat{y}\right)_{i},
  \label{eq:loss}
\end{align}
where $\hat{y}_i$ denotes the logit of node $s_i$; $\parallel$ denotes the vector concatenation operation; $\MLP$ denotes a two-layer multilayer perceptron with $\GELU$~\citep{GELU} as the activation function; $y$ denotes a one-hot label vector with exactly one element equal to 1 and all others equal to 0. Further implementation details for CVRP are provided in Appendix~\ref{app:cvrp_implementation}.

\section{Experiment}
\label{sec:experiment}

\subsection{Dataset}
\label{sec:dataset}
\paragraph{Synthetic Datasets} We generate SVRPs under \textbf{uniform}, \textbf{clustered}, \textbf{explosion}, and \textbf{implosion} distributions following~\citet{INViT}, and AVRPs under the \textbf{TMAT} distribution following~\citet{MatNet}.
For SVRPs, the train set contains 200K uniform-distribution instances with $n$ of \textbf{100}. For each distribution, the test set consists of 1K, 100, 20, and 10 instances with $n$ of \textbf{100}, \textbf{1K}, \textbf{5K}, and \textbf{10K}, respectively.
For TMAT-distributed AVRPs, the train set contains 200K instances with $n$ of \textbf{100}, while the test set consists of 200, 100, 20, and 10 instances with $n$ of \textbf{50}, \textbf{100}, \textbf{500}, and \textbf{1K}, respectively. For CVRPs, the maximum vehicle capacity $c$ is set to \textbf{50}, and customer demands are randomly sampled from the integer range [\textbf{1},~\textbf{10}]. Additional details on data generation are presented in Appendix~\ref{app:data_generation}.

\paragraph{Real-World Datasets}
We obtain STSP and ATSP test sets from TSPLIB~\citep{TSPLIB}, and SCVRP test sets from \textbf{Set X}~\citep{CVRPLIB} and \textbf{Set XL}~\citep{CVRPLIB-XL} of CVRPLIB, while publicly available ACVRP test set is still lacking. For STSPs, the test set includes 77 instances with $n$ ranging from 51 to 18,512. For ATSPs, the test set includes 27 instances with $n$ ranging from 17 to 443. For SCVRPs, Set X contains 100 instances with 100--1,000 customers, and Set XL contains 100 instances with 1,047--10,000 customers. We directly use the best known solutions of these instances as the benchmark.

\subsection{Training}
\label{sec:training}
Our hardware setup consists of an \textbf{NVIDIA RTX 4090 (24 GB)} GPU and an \textbf{Intel Xeon Platinum 8358P (2.60 GHz)} CPU. For each task setting, the model is trained for only \textbf{3} epochs using the Adam optimizer~\citep{Adam}. To stabilize training, we apply global gradient clipping with an L2-norm threshold of \textbf{1.0}. The batch size is set to \textbf{100}, and the learning rate is initialized at \textbf{5e-4} and decays to \textbf{0} following a cosine annealing schedule. For AR-GCN, the feature dimension $h$ is set to \textbf{128}, and the number of encoder layers $l$ is set to \textbf{6}. Moreover, each training epoch takes about 3 hours when $k$=50 and 5.5 hours otherwise. The training loss is visualized in Appendix~\ref{app:train_loss}.

In particular, for SVRPs, we apply $k$-NN \textbf{sparsification} to improve generalization and efficiency. However, for TMAT-distributed AVRPs, we preserve a \textbf{full-graph} view, since directed edge lengths exhibit weak inter-edge correlations, resulting in a large discrepancy of patterns between local and global optima. Moreover, when applying MMC to AVRPs, we disable \texttt{Clamp} and \texttt{Reset} and retain only \texttt{Scale}, since the current version~\citep{MatNet} of TMAT is derived from uniform distribution with additional constraints, containing no significant outliers.

\subsection{Testing}
\label{sec:testing}
\begin{wrapfigure}[16]{r}{0.47\linewidth}
  \centering
  \includegraphics[width=\linewidth]{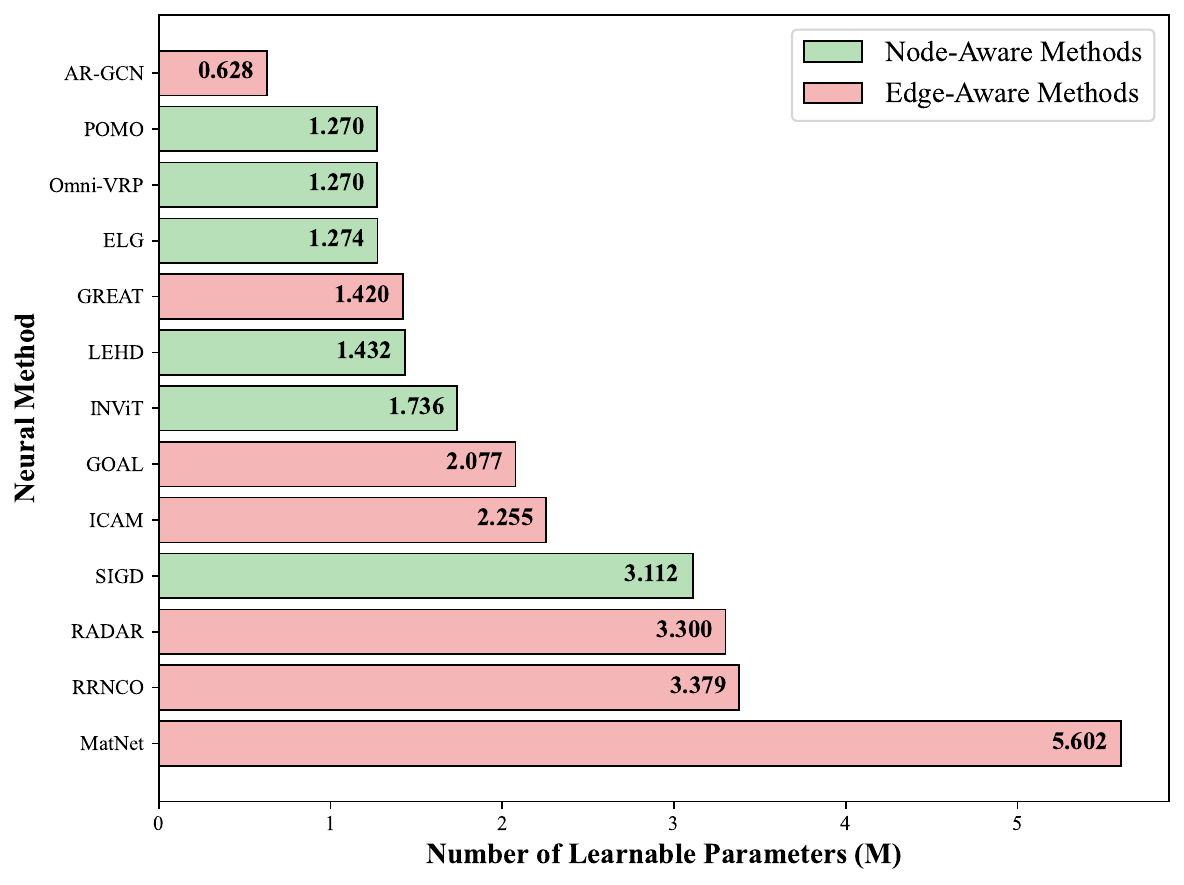}
  \captionsetup{font=small}
  \caption{Learnable parameter comparison.}
  \label{fig:model_parameters}
\end{wrapfigure}

\paragraph{Baselines}
We reproduce and compare against the following baselines: 1) \textbf{Classical Heuristic Solver}: LKH-3~\citep{LKH-3}, HGS~\citep{HGS}; 2) \textbf{Node-Aware Methods}: POMO~\citep{POMO}, Omni-VRP~\citep{Omni-VRP}, LEHD~\citep{LEHD}, ELG~\citep{ELG}, INViT~\citep{INViT}, SIGD~\citep{SIGD}; and 3) \textbf{Edge-Aware Methods}: MatNet~\citep{MatNet}, ICAM~\citep{ICAM}, GREAT~\citep{GREAT}, MatPOENet~\citep{UniCO}, GOAL~\citep{GOAL}, RADAR~\citep{RADAR}, RRNCO~\citep{RRNCO}. All these neural methods are based on AR Attention Models. ``\textbf{Node-Aware}'' indicates that the method can only solve SVRPs, while ``\textbf{Edge-Aware}'' indicates that it can handle SVRPs and AVRPs. The number of learnable parameters of neural methods is shown in \cref{fig:model_parameters}. Note that MatPOENet (11.188M) is not included, as its substantially larger parameter count would compromise the clarity of the visualization. Clearly, AR-GCN is parameter-efficient, with a significantly smaller number of learnable parameters than other neural baselines.

\paragraph{Inference}
For fairness, all neural baselines are tested using officially released checkpoints trained on instances with scales $\geq$ \textbf{100}. This setup ensures a clear evaluation of the generalization performance.
For each instance, we generate \textbf{8} solutions for AR-GCN and all neural baselines (\textbf{6} for ATSP-1K and ACVRP-1K due to GPU memory limitations), except LEHD, for which we follow the original single-solution greedy setting. Subsequently, we select the best solution to compute metrics. For experimental alignment, we fix the inference batch size at \textbf{1}. Considering cost-effectiveness, the maximum runtime of LKH-3 and HGS is limited to $n$ seconds. Moreover, the specific settings of LKH-3 and HGS are provided in Appendix~\ref{app:data_generation}.

\paragraph{Metrics}
We adopt three widely used metrics: 1) \textbf{tour length}, 2) \textbf{optimality gap}, and 3) \textbf{solution time} per instance inference. The optimality gap is calculated as $(L / L^* - 1)$, where $L^*$ denotes the benchmark tour length obtained by LKH-3 for TSPs and HGS for CVRPs. For TSPLIB and CVRPLIB, $L^*$ is the best-known tour length. For each test set, we report the average of these metrics over all instances. Additional analysis of neural forward FLOPs is presented in Appendix~\ref{app:inference_computation}.

\subsection{Main Results}
\label{sec:main_results}

For STSPs, as shown in \cref{tab:main_results_stsp}, AR-GCN achieves the best overall performance, demonstrating strong cross-scale and cross-distribution generalization. For SCVRPs, as shown in \cref{tab:main_results_scvrp}, AR-GCN demonstrates robust competitiveness, particularly on the larger-scale instances of SCVRP-5K and SCVRP-10K. For ATSPs and ACVRPs, as shown in \cref{tab:main_results_avrp}, AR-GCN achieves strong overall performance on ATSPs and ACVRPs, particularly on large-scale instances. Notably, even on ACVRP-500 and ACVRP-1K, it outperforms the state-of-the-art heuristic solver HGS. However, few existing neural baselines can effectively solve ACVRPs.

\begin{table}[htbp]
  \centering
  \captionsetup{font=small}
  \caption{Cross-scale and cross-distribution results on STSPs. (OOM indicates out-of-memory issues. For neural methods, the best and second-best optimality gaps are highlighted in \textbf{BOLD} and with \underline{UNDERLINE}, respectively. \colorbox{cyan!5}{BLUE}, \colorbox{green!7}{GREEN}, and \colorbox{red!5}{RED} shading mark Classical Heuristic Solvers, Node-Aware Methods, and Edge-Aware Methods, respectively. ``AR-GCN$_k$''/``AR-GCN'' denote the variants trained and inferred with/without $k$-NN sparsification, respectively.)}
  \label{tab:main_results_stsp}
  \resizebox{\linewidth}{!}{
    \begin{tabular}{@{}l|cc|cc|cc|cc|cc|cc|cc|cc@{}}
      \toprule
      Distribution &\multicolumn{8}{c|}{\textbf{Uniform}} & \multicolumn{8}{c}{\textbf{Clustered}} \\
      \cmidrule{2-17}
      Task & \multicolumn{2}{c|}{\textbf{STSP-100}} & \multicolumn{2}{c|}{\textbf{STSP-1K}} & \multicolumn{2}{c|}{\textbf{STSP-5K}} & \multicolumn{2}{c|}{\textbf{STSP-10K}} & \multicolumn{2}{c|}{\textbf{STSP-100}} & \multicolumn{2}{c|}{\textbf{STSP-1K}} & \multicolumn{2}{c|}{\textbf{STSP-5K}} & \multicolumn{2}{c}{\textbf{STSP-10K}} \\
      Metrics & Gap(\%) & Time & Gap(\%) & Time & Gap(\%) & Time & Gap(\%) & Time & Gap(\%) & Time & Gap(\%) & Time & Gap(\%) & Time & Gap(\%) & Time \\
      \midrule
      \cellcolor{cyan!5} LKH-3 & 0.00 & 2.54s & 0.00 & 58.47s & 0.00 & 9.81m & 0.00 & 27.95m & 0.00 & 5.65s & 0.00 & 2.73m & 0.00 & 28.62m & 0.00 & 1.06h \\
      \cellcolor{green!7} POMO & 0.35 & 0.05s & 36.48 & 0.50s & \multicolumn{2}{c|}{OOM} & \multicolumn{2}{c|}{OOM} & 4.15 & 0.05s & 45.64 & 0.49s & \multicolumn{2}{c|}{OOM} & \multicolumn{2}{c}{OOM} \\
      \cellcolor{green!7} Omni-VRP & 2.38 & 0.06s & 21.39 & 0.55s & \multicolumn{2}{c|}{OOM} & \multicolumn{2}{c|}{OOM} & \textbf{1.81} & 0.06s & 20.21 & 0.55s & \multicolumn{2}{c|}{OOM} & \multicolumn{2}{c}{OOM} \\
      \cellcolor{green!7} LEHD & 0.56 & 0.21s & 3.15 & 2.41s & 15.97 & 1.68m & 26.07 & 11.35m & 4.31 & 0.21s & 13.84 & 2.42s & 33.55 & 1.66m & 50.84 & 11.25m \\
      \cellcolor{green!7} ELG & 0.63 & 0.18s & 14.49 & 1.79s & 20.18 & 9.18s & \multicolumn{2}{c|}{OOM} & 3.89 & 0.18s & 16.43 & 1.74s & 24.26 & 9.01s & \multicolumn{2}{c}{OOM} \\
      \cellcolor{green!7} INViT & 2.78 & 0.51s & 6.65 & 6.58s & 7.95 & 49.36s & 8.16 & 2.27m & 5.15 & 0.51s & 9.48 & 6.52s & 9.80 & 49.00s & 10.41 & 2.26m \\
      \cellcolor{green!7} SIGD & \textbf{0.04} & 0.46s & \textbf{1.15} & 7.94s & 9.99 & 10.50m & \multicolumn{2}{c|}{OOM} & \underline{2.52} & 0.44s & 15.24 & 7.81s & 106.09 & 10.52m & \multicolumn{2}{c}{OOM} \\
      \cellcolor{red!5} ICAM & 0.29 & 0.06s & 2.67 & 0.49s & 22.38 & 2.60s & 26.00 & 7.82s & 8.20 & 0.06s & 18.31 & 0.50s & 22.77 & 2.67s & 23.20 & 7.86s \\
      \cellcolor{red!5} GREAT & 3.41 & 0.11s & 28.77 & 1.91s & \multicolumn{2}{c|}{OOM} & \multicolumn{2}{c|}{OOM} & 13.99 & 0.10s & 41.15 & 1.90s & \multicolumn{2}{c|}{OOM} & \multicolumn{2}{c}{OOM} \\
      \cellcolor{red!5} AR-GCN$_{50}$ & 0.14 & 0.31s & 2.75 & 3.14s & \underline{5.71} & 14.45s & \textbf{6.12} & 29.21s & 3.04 & 0.31s & \underline{6.48} & 3.15s & \underline{7.13} & 14.48s & \textbf{7.14} & 29.29s \\
      \cellcolor{red!5} AR-GCN$_{100}$ & \underline{0.13} & 0.33s & \underline{2.12} & 5.99s & \textbf{5.54} & 31.07s & \underline{6.28} & 1.04m & 2.63 & 0.32s & \textbf{5.60} & 5.99s & \textbf{6.71} & 31.01s & \underline{7.24} & 1.04m \\
      \bottomrule
      \toprule
      Distribution &\multicolumn{8}{c|}{\textbf{Explosion}} & \multicolumn{8}{c}{\textbf{Implosion}}\\
      \cmidrule{2-17}
      Task & \multicolumn{2}{c|}{\textbf{STSP-100}} & \multicolumn{2}{c|}{\textbf{STSP-1K}} & \multicolumn{2}{c|}{\textbf{STSP-5K}} & \multicolumn{2}{c|}{\textbf{STSP-10K}} & \multicolumn{2}{c|}{\textbf{STSP-100}} & \multicolumn{2}{c|}{\textbf{STSP-1K}} & \multicolumn{2}{c|}{\textbf{STSP-5K}} & \multicolumn{2}{c}{\textbf{STSP-10K}} \\
      Metrics & Gap(\%) & Time & Gap(\%) & Time & Gap(\%) & Time & Gap(\%) & Time & Gap(\%) & Time & Gap(\%) & Time & Gap(\%) & Time & Gap(\%) & Time \\
      \midrule
      \cellcolor{cyan!5} LKH-3 & 0.00 & 2.52s & 0.00 & 1.13m & 0.00 & 9.05m & 0.00 & 29.52m & 0.00 & 3.33s & 0.00 & 2.78m & 0.00 & 25.17m & 0.00 & 1.10h \\
      \cellcolor{green!7} POMO & 0.66 & 0.05s & 42.95 & 0.48s & \multicolumn{2}{c|}{OOM} & \multicolumn{2}{c|}{OOM} & 0.61 & 0.05s & 36.77 & 0.48s & \multicolumn{2}{c|}{OOM} & \multicolumn{2}{c}{OOM} \\
      \cellcolor{green!7} Omni-VRP & 2.42 & 0.06s & 21.97 & 0.53s & \multicolumn{2}{c|}{OOM} & \multicolumn{2}{c|}{OOM} & 2.38 & 0.06s & 21.15 & 0.55s & \multicolumn{2}{c|}{OOM} & \multicolumn{2}{c}{OOM} \\
      \cellcolor{green!7} LEHD & 0.70 & 0.21s & 6.11 & 2.40s & 21.51 & 1.66m & 33.35 & 11.26m & 1.21 & 0.21s & 4.89 & 2.40s & 18.25 & 1.67m & 27.52 & 11.30m \\
      \cellcolor{green!7} ELG & 0.91 & 0.18s & 16.44 & 1.76s & 23.72 & 9.09s & \multicolumn{2}{c|}{OOM} & 0.87 & 0.18s & 14.26 & 1.75s & 20.48 & 9.25s & \multicolumn{2}{c}{OOM} \\
      \cellcolor{green!7} INViT & 2.88 & 0.51s & 9.56 & 6.53s & 10.02 & 49.33s & 10.72 & 2.27m & 3.07 & 0.51s & 7.39 & 6.55s & \underline{8.67} & 49.37s & 8.66 & 2.27m \\
      \cellcolor{green!7} SIGD & \textbf{0.06} & 0.41s & \textbf{2.82} & 7.87s & 45.06 & 10.51m & \multicolumn{2}{c|}{OOM} & \textbf{0.28} & 0.41s & \underline{3.37} & 7.86s & 20.11 & 10.53m & \multicolumn{2}{c}{OOM} \\
      \cellcolor{red!5} ICAM & 1.53 & 0.06s & 12.63 & 0.50s & 20.29 & 2.61s & 21.51 & 7.73s & 0.69 & 0.06s & 5.84 & 0.47s & 22.97 & 2.71s & 25.97 & 7.84s \\
      \cellcolor{red!5} GREAT & 4.38 & 0.11s & 30.33 & 1.90s & \multicolumn{2}{c|}{OOM} & \multicolumn{2}{c|}{OOM} & 4.33 & 0.11s & 28.95 & 1.87s & \multicolumn{2}{c|}{OOM} & \multicolumn{2}{c}{OOM} \\
      \cellcolor{red!5} AR-GCN$_{50}$ & 0.23 & 0.31s & 4.14 & 3.24s & \underline{6.59} & 14.75s & \underline{7.88} & 29.73s & 0.46 & 0.31s & 3.80 & 3.15s & \textbf{5.96} & 14.39s & \textbf{6.32} & 29.13s \\
      \cellcolor{red!5} AR-GCN$_{100}$ & \underline{0.13} & 0.33s & \underline{2.92} & 6.02s & \textbf{6.53} & 31.24s & \textbf{7.64} & 1.04m & \underline{0.34} & 0.33s & \textbf{2.88} & 5.99s & \textbf{5.96} & 31.07s & \underline{6.75} & 1.04m \\
      \bottomrule
    \end{tabular}
  }
\end{table}

\begin{table}[htbp]
  \centering
  \captionsetup{font=small}
  \caption{Cross-scale and cross-distribution results on SCVRPs.}
  \label{tab:main_results_scvrp}
  \resizebox{\linewidth}{!}{
    \begin{tabular}{@{}l|cc|cc|cc|cc|cc|cc|cc|cc@{}}
      \toprule
      Distribution &\multicolumn{8}{c|}{\textbf{Uniform}} & \multicolumn{8}{c}{\textbf{Clustered}}\\
      \cmidrule{2-17}
      Task & \multicolumn{2}{c|}{\textbf{SCVRP-100}} & \multicolumn{2}{c|}{\textbf{SCVRP-1K}} & \multicolumn{2}{c|}{\textbf{SCVRP-5K}} & \multicolumn{2}{c|}{\textbf{SCVRP-10K}} & \multicolumn{2}{c|}{\textbf{SCVRP-100}} & \multicolumn{2}{c|}{\textbf{SCVRP-1K}} & \multicolumn{2}{c|}{\textbf{SCVRP-5K}} & \multicolumn{2}{c}{\textbf{SCVRP-10K}} \\
      Metrics & Gap(\%) & Time & Gap(\%) & Time & Gap(\%) & Time & Gap(\%) & Time & Gap(\%) & Time & Gap(\%) & Time & Gap(\%) & Time & Gap(\%) & Time \\
      \midrule
      \cellcolor{cyan!5} HGS & 0.00 & 1.67m & 0.00 & 16.67m & 0.00 & 1.39h & 0.00 & 2.78h & 0.00 & 1.67m & 0.00 & 16.67m & 0.00 & 1.39h & 0.00 & 2.78h \\
      \cellcolor{cyan!5} LKH-3 & 0.53 & 45.29s & 0.58 & 11.49m & 6.82 & 1.40h & 22.14 & 2.82h & 0.22 & 50.25s & 0.43 & 12.50m & 5.89 & 1.40h & 29.24 & 2.82h \\
      \cellcolor{green!7} POMO & 2.61 & 0.09s & 62.67 & 0.88s & \multicolumn{2}{c|}{OOM} & \multicolumn{2}{c|}{OOM} & \underline{3.30} & 0.09s & 44.53 & 0.91s & \multicolumn{2}{c|}{OOM} & \multicolumn{2}{c}{OOM} \\
      \cellcolor{green!7} Omni-VRP & 4.73 & 0.10s & 8.54 & 0.87s & \multicolumn{2}{c|}{OOM} & \multicolumn{2}{c|}{OOM} & 3.34 & 0.09s & 4.90 & 0.92s & \multicolumn{2}{c|}{OOM} & \multicolumn{2}{c}{OOM} \\
      \cellcolor{green!7} LEHD & 4.36 & 0.27s & 2.98 & 2.94s & 6.79 & 1.71m & 13.30 & 11.37m & 4.93 & 0.27s & 10.10 & 2.95s & 40.46 & 1.70m & 34.68 & 11.36m \\
      \cellcolor{green!7} ELG & 3.37 & 0.32s & 6.43 & 3.59s & 5.17 & 18.11s & \multicolumn{2}{c|}{OOM} & 4.56 & 0.36s & 8.70 & 3.65s & 13.11 & 19.94s & \multicolumn{2}{c}{OOM} \\
      \cellcolor{green!7} INViT & 6.84 & 1.08s & 8.69 & 13.85s & 5.39 & 1.66m & 5.13 & 4.52m & 6.94 & 1.11s & 7.05 & 14.12s & 5.69 & 1.68m & 5.25 & 4.56m \\
      \cellcolor{green!7} SIGD & 2.64 & 0.56s & 5.06 & 14.49s & 4.98 & 1.45m & 6.70 & 2.88m & 3.50 & 0.59s & 9.08 & 14.63s & 9.70 & 1.41m & 9.08 & 2.98m \\
      \cellcolor{red!5} ICAM & 3.39 & 0.10s & \underline{1.29} & 0.88s & 3.68 & 4.80s & 3.12 & 12.54s & 5.01 & 0.10s & 3.30 & 0.90s & 3.71 & 4.73s & 5.01 & 12.60s \\
      \cellcolor{red!5} GREAT & 4.41 & 0.18s & 10.67 & 3.41s & \multicolumn{2}{c|}{OOM} & \multicolumn{2}{c|}{OOM} & 5.03 & 0.17s & 9.48 & 3.53s & \multicolumn{2}{c|}{OOM} & \multicolumn{2}{c}{OOM} \\
      \cellcolor{red!5} GOAL & \textbf{1.54} & 0.85s & \textbf{1.24} & 11.06s & 0.47 & 2.10m & \multicolumn{2}{c|}{OOM} & \textbf{2.57} & 0.85s & 3.46 & 11.06s & 1.48 & 2.10m & \multicolumn{2}{c}{OOM} \\
      \cellcolor{red!5} AR-GCN$_{50}$ & 3.25 & 0.38s & 2.27 & 3.68s & \underline{0.38} & 17.74s & \underline{0.45} & 37.94s & 3.55 & 0.38s & \underline{2.10} & 3.86s & \underline{1.07} & 18.72s & \underline{0.84} & 39.43s \\
      \cellcolor{red!5} AR-GCN$_{100}$ & \underline{2.53} & 0.40s & 2.26 & 6.63s & \textbf{0.22} & 34.02s & \textbf{0.00} & 1.12m & 3.43 & 0.40s & \textbf{2.01} & 6.60s & \textbf{0.64} & 33.62s & \textbf{0.53} & 1.11m \\
      \bottomrule
      \toprule
      Distribution &\multicolumn{8}{c|}{\textbf{Explosion}} & \multicolumn{8}{c}{\textbf{Implosion}}\\
      \cmidrule{2-17}
      Task & \multicolumn{2}{c|}{\textbf{SCVRP-100}} & \multicolumn{2}{c|}{\textbf{SCVRP-1K}} & \multicolumn{2}{c|}{\textbf{SCVRP-5K}} & \multicolumn{2}{c|}{\textbf{SCVRP-10K}} & \multicolumn{2}{c|}{\textbf{SCVRP-100}} & \multicolumn{2}{c|}{\textbf{SCVRP-1K}} & \multicolumn{2}{c|}{\textbf{SCVRP-5K}} & \multicolumn{2}{c}{\textbf{SCVRP-10K}} \\
      Metrics & Gap(\%) & Time & Gap(\%) & Time & Gap(\%) & Time & Gap(\%) & Time & Gap(\%) & Time & Gap(\%) & Time & Gap(\%) & Time & Gap(\%) & Time \\
      \midrule
      \cellcolor{cyan!5} HGS & 0.00 & 1.67m & 0.00 & 16.67m & 0.00 & 1.39h & 0.00 & 2.78h & 0.00 & 1.67m & 0.00 & 16.67m & 0.00 & 1.39h & 0.00 & 2.78h \\
      \cellcolor{cyan!5} LKH-3 & 0.53 & 45.47s & 0.86 & 11.91m & 8.58 & 1.40h & 23.57 & 2.83h & 0.53 & 45.64s & 0.95 & 11.56m & 7.71 & 1.40h & 27.76 & 2.86h \\
      \cellcolor{green!7} POMO & 2.81 & 0.09s & 61.95 & 0.88s & \multicolumn{2}{c|}{OOM} & \multicolumn{2}{c|}{OOM} & \underline{2.80} & 0.09s & 53.96 & 0.88s & \multicolumn{2}{c|}{OOM} & \multicolumn{2}{c}{OOM} \\
      \cellcolor{green!7} Omni-VRP & 4.80 & 0.10s & 9.05 & 0.91s & \multicolumn{2}{c|}{OOM} & \multicolumn{2}{c|}{OOM} & 4.73 & 0.10s & 8.27 & 0.92s & \multicolumn{2}{c|}{OOM} & \multicolumn{2}{c}{OOM} \\
      \cellcolor{green!7} LEHD & 4.39 & 0.27s & 5.26 & 2.97s & 14.10 & 1.70m & 22.26 & 11.35m & 4.48 & 0.27s & 8.34 & 2.98s & 15.54 & 1.71m & 20.21 & 11.37m \\
      \cellcolor{green!7} ELG & 3.68 & 0.36s & 7.18 & 3.55s & 6.62 & 17.90s & \multicolumn{2}{c|}{OOM} & 3.53 & 0.36s & 6.67 & 3.39s & 6.15 & 16.54s & \multicolumn{2}{c}{OOM} \\
      \cellcolor{green!7} INViT & 7.44 & 1.12s & 8.85 & 14.24s & 5.69 & 1.68m & 5.02 & 4.56m & 7.07 & 1.12s & 8.51 & 14.24s & 5.55 & 1.68m & 4.96 & 4.57m \\
      \cellcolor{green!7} SIGD & 3.00 & 0.59s & 6.17 & 13.92s & 8.38 & 1.45m & 11.53 & 3.01m & 2.98 & 0.60s & 6.12 & 14.67s & 6.31 & 1.45m & 6.91 & 2.97m \\
      \cellcolor{red!5} ICAM & 3.88 & 0.10s & 3.66 & 0.89s & 4.56 & 4.91s & 14.93 & 12.88s & 3.69 & 0.10s & \textbf{2.04} & 0.86s & 2.47 & 4.60s & 3.79 & 12.18s \\
      \cellcolor{red!5} GREAT & 4.55 & 0.18s & 14.38 & 3.51s & \multicolumn{2}{c|}{OOM} & \multicolumn{2}{c|}{OOM} & 4.53 & 0.17s & 11.16 & 3.41s & \multicolumn{2}{c|}{OOM} & \multicolumn{2}{c}{OOM} \\
      \cellcolor{red!5} GOAL & \textbf{1.66} & 0.86s & \textbf{1.68} & 11.12s & 0.50 & 2.11m & \multicolumn{2}{c|}{OOM} & \textbf{1.95} & 0.85s & \underline{2.08} & 11.14s & 0.87 & 2.10m & \multicolumn{2}{c}{OOM} \\
      \cellcolor{red!5} AR-GCN$_{50}$ & 3.21 & 0.38s & 2.44 & 3.70s & \underline{0.42} & 17.72s & \underline{0.50} & 37.82s & 3.19 & 0.39s & 2.58 & 3.86s & \underline{0.71} & 18.31s & \underline{0.49} & 39.55s \\
      \cellcolor{red!5} AR-GCN$_{100}$ & \underline{2.71} & 0.41s & \underline{2.36} & 6.62s & \textbf{0.29} & 33.95s & \textbf{-0.03} & 1.12m & 2.83 & 0.41s & 2.57 & 6.61s & \textbf{0.49} & 33.64s & \textbf{0.09} & 1.12m \\
      \bottomrule
    \end{tabular}
  }
\end{table}

The results on real-world datasets for ATSPs, STSPs, and SCVRPs are presented in \cref{tab:benchmark_atsp,tab:benchmark_stsp,tab:benchmark_scvrp_x,tab:benchmark_scvrp_xl}. AR-GCN outperforms competing baselines overall on real-world ATSPs and STSPs, with particularly pronounced gains on ATSPs. Moreover, AR-GCN demonstrates competitive performance on real-world SCVRPs, although there is still room for further improvement. We conjecture that this limitation may be related to experimental settings or the quality of the training data. Overall, the comprehensive performance of AR-GCN sufficiently demonstrates its architectural efficiency, particularly its suitability for AVRPs. The complete results are presented in Appendix~\ref{app:benchmark_results}.

\begin{table}[htbp]
  \centering
  \captionsetup{font=small}
  \caption{Cross-scale results on TMAT-distributed ATSPs and ACVRPs. (--- indicates issues of inapplicability or reproducibility.)}
  \label{tab:main_results_avrp}
  \resizebox{\linewidth}{!}{
    \begin{tabular}{@{}l|cc|cc|cc|cc|cc|cc|cc|cc@{}}
      \toprule
      Distribution &\multicolumn{16}{c}{\textbf{TMAT}} \\
      \cmidrule{2-17}
      Task & \multicolumn{2}{c|}{\textbf{ATSP-50}} & \multicolumn{2}{c|}{\textbf{ATSP-100}} & \multicolumn{2}{c|}{\textbf{ATSP-500}} & \multicolumn{2}{c|}{\textbf{ATSP-1K}} & \multicolumn{2}{c|}{\textbf{ACVRP-50}} & \multicolumn{2}{c|}{\textbf{ACVRP-100}} & \multicolumn{2}{c|}{\textbf{ACVRP-500}} & \multicolumn{2}{c}{\textbf{ACVRP-1K}} \\
      Metrics & Gap(\%) & Time & Gap(\%) & Time & Gap(\%) & Time & Gap(\%) & Time & Gap(\%) & Time & Gap(\%) & Time & Gap(\%) & Time & Gap(\%) & Time \\
      \midrule
      \cellcolor{cyan!5} HGS & \multicolumn{2}{c|}{---} & \multicolumn{2}{c|}{---} & \multicolumn{2}{c|}{---} & \multicolumn{2}{c|}{---} & 0.00 & 50s & 0.00 & 1.67m & 0.00 & 8.33m & 0.00 & 16.67m \\
      \cellcolor{cyan!5} LKH-3 & 0.00 & 1.59s & 0.00 & 5.09s & 0.00 & 34.70s & 0.00 & 1.25m & 0.65 & 49.01s & 2.75 & 1.82m & 10.10 & 11.23m & 9.71 & 26.23m \\
      \cellcolor{red!5} MatNet & \underline{2.54} & 0.03s & 5.06 & 0.05s & \multicolumn{2}{c|}{---} & \multicolumn{2}{c|}{---} & \multicolumn{2}{c|}{---} & \multicolumn{2}{c|}{---} & \multicolumn{2}{c|}{---} & \multicolumn{2}{c}{---} \\
      \cellcolor{red!5} ICAM & 15.44 & 0.03s & 7.51 & 0.06s & 11.59 & 0.26s & 20.68 & 0.50s & \multicolumn{2}{c|}{---} & \multicolumn{2}{c|}{---} & \multicolumn{2}{c|}{---} & \multicolumn{2}{c}{---} \\
      \cellcolor{red!5} GREAT & 6.77 & 0.08s & 10.39 & 0.11s & 28.82 & 0.77s & 63.25 & 2.49s & 8.26 & 0.11s & 9.90 & 0.15s & 215.06 & 1.31s & 269.52 & 3.58s \\
      \cellcolor{red!5} MatPOENet & 12.45 & 0.05s & 29.08 & 0.08s & 173.24 & 0.61s & 263.41 & 1.86s & \multicolumn{2}{c|}{---} & \multicolumn{2}{c|}{---} & \multicolumn{2}{c|}{---} & \multicolumn{2}{c}{---} \\
      \cellcolor{red!5} GOAL & 5.52 & 0.35s & 3.53 & 0.73s & \underline{1.93} & 36.67s & \underline{2.24} & 3.64m & \multicolumn{2}{c|}{---} & \multicolumn{2}{c|}{---} & \multicolumn{2}{c|}{---} & \multicolumn{2}{c}{---} \\
      \cellcolor{red!5} RADAR & 2.84 & 0.04s & \underline{0.90} & 0.07s & 2.82 & 0.28s & 5.76 & 0.57s & \underline{5.78} & 0.07s & \textbf{2.71} & 0.11s & \underline{12.66} & 0.52s & \underline{17.61} & 1.02s \\
      \cellcolor{red!5} RRNCO & 25.88 & 0.08s & 35.15 & 0.14s & 65.33 & 0.67s & 80.24 & 1.44s & 22.75 & 0.10s & 22.96 & 0.18s & 47.10 & 0.87s & 57.25 & 1.77s \\
      \cellcolor{red!5} AR-GCN & \textbf{0.40} & 0.15s & \textbf{0.89} & 0.33s & \textbf{1.31} & 29.35s & \textbf{1.64} & 2.89m & \textbf{1.76} & 0.18s & \underline{2.75} & 0.40s & \textbf{-1.83} & 29.63s & \textbf{-5.29} & 2.90m \\
      \bottomrule
    \end{tabular}
  }
\end{table}

\begin{table}[!htbp]
  \centering
  \begin{minipage}[t]{0.49\linewidth}
    \centering
    \captionsetup{font=footnotesize}
    \caption{Average gaps (\%) across scale ranges on ATSPs from TSPLIB. ($^\dagger$ indicates that there exist unsolved instances in a scale range due to OOM or inapplicability.)}
    \label{tab:benchmark_atsp}
    \resizebox{\linewidth}{!}{
      \begin{tabular}{@{}l|c|c|c|c|c@{}}
        \toprule
        Scale Range & $\leq$50 & (50, 100] & (100, 200] & $>$200 & All \\
        \#Instances & 8 & 7 & 8 & 4 & 27 \\
        \midrule
        \cellcolor{red!5} ICAM & --- & 50.27 & 54.40 & 77.17 & 57.67$^\dagger$ \\
        \cellcolor{red!5} GREAT & \underline{8.25} & 16.28 & 38.60 & 321.65 & 65.75 \\
        \cellcolor{red!5} MatPOENet & 29.57 & 50.86 & 76.10 & 80.41 & 56.41 \\
        \cellcolor{red!5} GOAL & 23.24 & \underline{10.80} & \underline{8.89} & 87.76 & \underline{25.32} \\
        \cellcolor{red!5} RADAR & 19.70 & 25.63 & 50.36 & 72.92 & 38.20 \\
        \cellcolor{red!5} RRNCO & 13.20 & 24.46 & 53.76 & \underline{36.65} & 31.61 \\
        \cellcolor{red!5} AR-GCN & \textbf{2.05} & \textbf{4.13} & \textbf{7.25} & \textbf{28.99} & \textbf{8.12} \\
        \bottomrule
      \end{tabular}
    }
  \end{minipage}
  \hfill
  \begin{minipage}[t]{0.49\linewidth}
    \centering
    \captionsetup{font=footnotesize}
    \caption{Average gaps (\%) across scale ranges on STSPs from TSPLIB.}
    \label{tab:benchmark_stsp}
    \resizebox{\linewidth}{!}{
      \begin{tabular}{@{}l|c|c|c|c|c@{}}
        \toprule
        Scale Range & $\leq$100 & (100, 1K] & (1K, 10K] & $>$10K & All \\
        \#Instances & 12 & 36 & 24 & 5 & 77 \\
        \midrule
        \cellcolor{green!7} POMO & 1.64 & 13.65 & 52.19$^\dagger$ & OOM & 22.43$^\dagger$ \\
        \cellcolor{green!7} Omni-VRP & 3.06 & 6.25 & 32.86$^\dagger$ & OOM & 14.07$^\dagger$ \\
        \cellcolor{green!7} LEHD & 0.61 & 3.41 & 12.46 & 48.74$^\dagger$ & 7.12$^\dagger$ \\
        \cellcolor{green!7} ELG & 1.48 & 6.21 & 15.26$^\dagger$ & OOM & 7.93$^\dagger$ \\
        \cellcolor{green!7} INViT & 2.53 & 5.75 & 8.69 & 8.87 & 6.37 \\
        \cellcolor{green!7} SIGD & 0.25 & \underline{2.96} & 14.03 & OOM & 6.20$^\dagger$ \\
        \cellcolor{red!5} ICAM & 4.19 & 7.86 & 15.82 & 21.38$^\dagger$ & 10.06$^\dagger$ \\
        \cellcolor{red!5} GREAT & 6.78 & 16.17 & 36.28$^\dagger$ & OOM & 19.69$^\dagger$ \\
        \cellcolor{red!5} AR-GCN$_{50}$ & \underline{0.20} & \underline{2.96} & \underline{6.37} & \textbf{6.82} & \underline{3.84} \\
        \cellcolor{red!5} AR-GCN$_{100}$ & \textbf{0.11} & \textbf{2.46} & \textbf{5.77} & \underline{7.94} & \textbf{3.48} \\
        \bottomrule
      \end{tabular}
    }
  \end{minipage}

  \begin{minipage}[t]{0.446\linewidth}
    \centering
    \captionsetup{font=footnotesize}
    \caption{Average gaps (\%) across scale ranges on Set X of CVRPLIB.}
    \label{tab:benchmark_scvrp_x}
    \resizebox{\linewidth}{!}{
      \begin{tabular}{@{}l|c|c|c|c@{}}
        \toprule
        Scale Range & [100, 200] & (200, 500] & (500, 1K] & All \\
        \#Instances & 22 & 46 & 32 & 100 \\
        \midrule
        \cellcolor{green!7} POMO & 9.05 & 18.28 & 46.09 & 25.15 \\
        \cellcolor{green!7} Omni-VRP & 7.22 & 7.08 & 9.09 & 7.76 \\
        \cellcolor{green!7} LEHD & 11.75 & 9.45 & 17.59 & 12.56 \\
        \cellcolor{green!7} ELG & 7.06 & 7.33 & 9.55 & 7.98 \\
        \cellcolor{green!7} INViT & 8.24 & 11.67 & 11.41 & 10.83 \\
        \cellcolor{green!7} SIGD & 26.40 & 13.35 & 19.15 & 18.08 \\
        \cellcolor{red!5} ICAM & 6.08 & \underline{5.08} & \underline{5.63} & \underline{5.47} \\
        \cellcolor{red!5} GREAT & 14.64 & 13.26 & 37.29 & 21.25 \\
        \cellcolor{red!5} GOAL & 6.04 & \textbf{4.44} & \textbf{5.38} & \textbf{5.09} \\
        \cellcolor{red!5} AR-GCN$_{50}$ & \textbf{5.73} & 5.43 & 6.38 & 5.80 \\
        \cellcolor{red!5} AR-GCN$_{100}$ & \underline{5.78} & 6.41 & 7.13 & 6.50 \\
        \bottomrule
      \end{tabular}
    }
  \end{minipage}
  \hfill
  \begin{minipage}[t]{0.534\linewidth}
    \centering
    \captionsetup{font=footnotesize}
    \caption{Average gaps (\%) across scale ranges on Set XL of CVRPLIB.}
    \label{tab:benchmark_scvrp_xl}
    \resizebox{\linewidth}{!}{
      \begin{tabular}{@{}l|c|c|c|c|c@{}}
        \toprule
        Scale Range & (1K, 2.5K] & (2.5K, 5K] & (5K, 7.5K] & $>$7.5K & All \\
        \#Instances & 32 & 36 & 18 & 14 & 100 \\
        \midrule
        \cellcolor{green!7} POMO & 167.77 & 253.22 & 331.76$^\dagger$ & OOM & 221.14$^\dagger$ \\
        \cellcolor{green!7} Omni-VRP & 16.77 & 22.43 & 32.92$^\dagger$ & OOM & 20.50$^\dagger$ \\
        \cellcolor{green!7} LEHD & 24.11 & 29.72 & 34.95 & 33.28 & 29.37 \\
        \cellcolor{green!7} ELG & 14.09 & 14.33$^\dagger$ & OOM & OOM & 14.21$^\dagger$ \\
        \cellcolor{green!7} INViT & 12.89 & 13.76 & 13.77 & 11.63 & 13.19 \\
        \cellcolor{green!7} SIGD & 17.09 & 18.22 & 18.43 & 20.18 & 18.17 \\
        \cellcolor{red!5} ICAM & 7.83 & 8.64 & 9.03 & 12.02 & 8.93 \\
        \cellcolor{red!5} GREAT & 43.86$^\dagger$ & OOM & OOM & OOM & 43.86$^\dagger$ \\
        \cellcolor{red!5} GOAL & \textbf{6.46} & \textbf{6.21} & \textbf{6.58} & OOM & \textbf{6.38}$^\dagger$ \\
        \cellcolor{red!5} AR-GCN$_{50}$ & \underline{7.48} & \underline{7.08} & \underline{6.74} & \underline{6.61} & \underline{7.08} \\
        \cellcolor{red!5} AR-GCN$_{100}$ & 8.79 & 7.58 & 8.86 & \textbf{6.49} & 8.05 \\
        \bottomrule
      \end{tabular}
    }
  \end{minipage}
\end{table}

\subsection{Ablation Study}
\label{sec:ablation_study}
\paragraph{AR-GCN vs. NAR GCNs}
To verify that AR-GCN exhibits stronger dynamic decision-making capability than NAR GCNs, we evaluate both methods without employing any hand-crafted post-search algorithms. We compare against two competitive NAR GCNs equipped with generative decoders, Fast~T2T~\citep{FastT2T} and MatDIFFNet~\citep{UniCO}. In addition, we allow Fast T2T to enable gradient search, while MatDIFFNet employs 2-Opt~\citep{2-Opt} to further improve greedy solutions. The ablation results are reported in Table~\ref{tab:ablation_ar_vs_nar}.
Evidently, AR-GCN achieves stronger generalization on both STSPs and ATSPs with substantially lower GPU memory consumption, with the advantage becoming more pronounced as the problem scale increases. However, even when Fast~T2T is equipped with gradient search and further fine-tuned, its cross-distribution generalization remains poor. Moreover, gradient search significantly increases memory usage, and post-training fine-tuning is also computationally expensive for NAR GCNs. Meanwhile, MatDIFFNet exhibits poor cross-scale generalization on ATSPs, and even with 2-Opt enabled, the resulting improvement is limited. Furthermore, AR-GCN is highly parameter-efficient with only 0.628M learnable parameters, which is approximately one-tenth of Fast~T2T (5.334M) and MatDIFFNet (6.986M).

Furthermore, to isolate the effect of different model backbones, we derive NAR-GCN from AR-GCN by modifying only its decoding and training paradigms, while keeping the model parameters and datasets identical. Both AR-GCN and NAR-GCN use a receptive field $k$ of 50 and a solution count of 8. Since NAR-GCN relies on static heatmaps for search, it struggles to accommodate dynamic capacity constraints and depot-return decisions, making it unsuitable for CVRPs. As shown in \cref{tab:ablation_gcn_decoder}, AR-GCN significantly outperforms NAR-GCN on STSPs across distributions and scales.

\paragraph{Single-Node vs. Dual-Node Representation}
Dual-node representation effectively captures asymmetric features and plays a crucial role in solving AVRPs. To validate its effectiveness, we evaluate AR-GCN with single-node and dual-node representations, while keeping all other settings consistent with the main experiments. As shown in \cref{tab:ablation_node_representation}, dual-node representation achieves lower optimality gaps than single-node representation on both ATSPs and ACVRPs across all scales.

\begin{table}[htbp]
  \centering
  \captionsetup{font=small}
  \caption{Ablation results of AR-GCN vs. NAR GCNs. (``Mem'' denotes the maximum GPU memory usage; T$_{\text{s}}$ denotes the number of inference steps; T$_{\text{g}}$ denotes the number of gradient search steps; N$_{\text{g}}$ denotes the number of greedy-search solutions; ``+ 2-Opt'' indicates that 2-Opt is enabled for post-optimization. Fast T2T adopts $k$-NN sparsification, with $k$ set to 100 following the default setting. Notably, the plain ``Fast~T2T'' denotes the weights trained only on STSP-100 with uniform distribution, whereas ``Fast~T2T$^*$'' denotes the weights fine-tuned on STSP-1K and STSP-10K. For MatDIFFNet, we use the weights trained on TMAT-distributed ATSP-100.)}
  \label{tab:ablation_ar_vs_nar}
  \resizebox{\linewidth}{!}{
    \begin{tabular}{@{}l|ccc|ccc|ccc|ccc@{}}
      \toprule
      Distribution &\multicolumn{6}{c|}{\textbf{Uniform}} & \multicolumn{6}{c}{\textbf{Clustered}} \\
      \cmidrule{2-13}
      Task & \multicolumn{3}{c|}{\textbf{STSP-1K}} & \multicolumn{3}{c|}{\textbf{STSP-10K}} & \multicolumn{3}{c|}{\textbf{STSP-1K}} & \multicolumn{3}{c}{\textbf{STSP-10K}} \\
      Metrics & Gap(\%) & Mem(GB) & Time & Gap(\%) & Mem(GB) & Time & Gap(\%) & Mem(GB) & Time & Gap(\%) & Mem(GB) & Time \\
      \midrule
      Fast~T2T (T$_\text{s}$=5, T$_\text{g}$=0) & 27.74 & 0.80 & 0.77s & 101.75 & 7.81 & 62.48s & 62.68 & 0.80 & 0.80s & 123.19 & 7.81 & 61.52s  \\
      Fast~T2T$^*$ (T$_\text{s}$=5, T$_\text{g}$=0) & 6.41 & 0.80 & 0.73s & 26.67 & 7.81 & 61.25s & 21.20 & 0.80 & 0.78s & 51.20 & 7.81 & 64.16s \\
      AR-GCN$_{50}$ (N$_{\text{g}}$=1) & 5.48 & \textbf{0.02} & 3.08s & \textbf{7.40} & \textbf{0.76} & 30.46s & 10.29 & \textbf{0.02} & 3.24s & \textbf{8.64} & \textbf{0.76} & 32.96s  \\
      AR-GCN$_{100}$ (N$_{\text{g}}$=1) & \textbf{4.31} & 0.05 & 3.08s & 8.03 & \textbf{0.76} & 30.64s & \textbf{8.28} & 0.05 & 3.11s & 8.71 & \textbf{0.76} & 31.23s \\
      \midrule
      Fast~T2T (T$_\text{s}$=5, T$_\text{g}$=5) & 22.66 & 11.12 & 5.17s & \multicolumn{3}{c|}{OOM} & 53.92 & 11.12 & 5.54s & \multicolumn{3}{c}{OOM} \\
      Fast~T2T$^*$ (T$_\text{s}$=5, T$_\text{g}$=5) & 3.62 & 11.12 & 4.75s & \multicolumn{3}{c|}{OOM} & 15.54 & 11.12 & 5.54s & \multicolumn{3}{c}{OOM} \\
      AR-GCN$_{50}$ (N$_{\text{g}}$=5) & 3.17 & \textbf{0.07} & 3.24s & \textbf{6.30} & \textbf{2.25} & 32.40s & 7.00 & \textbf{0.07} & 3.25s & 7.38 & \textbf{2.25} & 32.33s \\
      AR-GCN$_{100}$ (N$_{\text{g}}$=5) & \textbf{2.41} & 0.19 & 3.87s & 6.85 & \textbf{2.25} & 39.52s & \textbf{5.99} & 0.19 & 3.89s & \textbf{7.30} & \textbf{2.25} & 39.51s \\
      \bottomrule
      \toprule
      Distribution &\multicolumn{12}{c}{\textbf{TMAT}} \\
      \cmidrule{2-13}
      Task & \multicolumn{3}{c|}{\textbf{ATSP-50}} & \multicolumn{3}{c|}{\textbf{ATSP-100}} & \multicolumn{3}{c|}{\textbf{ATSP-500}} & \multicolumn{3}{c}{\textbf{ATSP-1K}} \\
      Metrics & Gap(\%) & Mem(GB) & Time & Gap(\%) & Mem(GB) & Time & Gap(\%) & Mem(GB) & Time & Gap(\%) & Mem(GB) & Time \\
      \midrule
      MatDIFFNet & 68.75 & 0.06 & 0.51s & 20.04 & 0.13 & 0.47s & 171.02 & 2.44 & 7.27s & 177.54 & 9.63 & 29.92s \\
      MatDIFFNet (+ 2-Opt) & 14.43 & 0.06 & 0.51s & 7.40 & 0.13 & 0.49s & 44.68 & 2.44 & 9.05s & 59.42 & 9.63 & 46.31s \\
      AR-GCN (N$_{\text{g}}$=1) & \textbf{2.55} & \textbf{0.02} & 0.15s & \textbf{3.26} & \textbf{0.04} & 0.31s & \textbf{2.04} & \textbf{0.73} & 4.43s & \textbf{2.20} & \textbf{2.89} & 33.99s \\
      \bottomrule
    \end{tabular}
  }
\end{table}

\vspace{-8pt}

\begin{table}[htbp]
  \caption{Ablation results (gap, \%) of AR and NAR paradigms based on the same model backbone.}
  \label{tab:ablation_gcn_decoder}
  \resizebox{\linewidth}{!}{
    \begin{tabular}{@{}l|cccc|cccc@{}}
      \toprule
      Distribution & \multicolumn{4}{c|}{\textbf{Uniform}} & \multicolumn{4}{c}{\textbf{Clustered}} \\
      \cmidrule{2-9}
      Task & \textbf{STSP-100} & \textbf{STSP-1K} & \textbf{STSP-5K} & \textbf{STSP-10K} & \textbf{STSP-100} & \textbf{STSP-1K} & \textbf{STSP-5K} & \textbf{STSP-10K} \\
      \midrule
      NAR-GCN & 9.85 & 18.18 & 19.01 & 19.46 & 13.78 & 16.33 & 18.31 & 18.84 \\
      AR-GCN & \textbf{0.14} & \textbf{2.75} & \textbf{5.71} & \textbf{6.12} & \textbf{3.04} & \textbf{6.48} & \textbf{7.13} & \textbf{7.14} \\
      \midrule
      Distribution & \multicolumn{4}{c|}{\textbf{Explosion}} & \multicolumn{4}{c}{\textbf{Implosion}} \\
      \cmidrule{2-9}
      Task & \textbf{STSP-100} & \textbf{STSP-1K} & \textbf{STSP-5K} & \textbf{STSP-10K} & \textbf{STSP-100} & \textbf{STSP-1K} & \textbf{STSP-5K} & \textbf{STSP-10K} \\
      \midrule
      NAR-GCN & 11.32 & 19.06 & 19.74 & 19.33 & 11.31 & 18.40 & 19.27 & 19.42 \\
      AR-GCN & \textbf{0.23} & \textbf{4.14} & \textbf{6.59} & \textbf{7.88} & \textbf{0.46} & \textbf{3.80} & \textbf{5.96} & \textbf{6.32} \\
      \bottomrule
    \end{tabular}
  }
\end{table}

\vspace{-8pt}

\begin{table}[htbp]
  \caption{Ablation results (gap, \%) of node representations on ATSPs and ACVRPs.}
  \label{tab:ablation_node_representation}
  \resizebox{\linewidth}{!}{
    \begin{tabular}{@{}l|cccc|cccc@{}}
      \toprule
      TMAT & \textbf{ATSP-50} & \textbf{ATSP-100} & \textbf{ATSP-500} & \textbf{ATSP-1K} & \textbf{ACVRP-50} & \textbf{ACVRP-100} & \textbf{ACVRP-500} & \textbf{ACVRP-1K} \\
      \midrule
      Single & 1.05 & 1.56 & 3.31 & 6.75 & 4.00 & 5.59 & 1.84 & -0.86 \\
      Dual & \textbf{0.40} & \textbf{0.89} & \textbf{1.31} & \textbf{1.64} & \textbf{1.76} & \textbf{2.75} & \textbf{-1.83} & \textbf{-5.29} \\
      \bottomrule
    \end{tabular}
  }
\end{table}

\paragraph{Effect of Model Backbones}
To investigate the impact of different model backbones within our framework, we replace the Gated GCN backbone of AR-GCN with the edge-aware Transformer backbones of MatNet~\citep{MatNet} and ICAM~\citep{ICAM}, while keeping the AR pipeline, rollout strategy, MMC configuration, graph sparsification settings, datasets, and training procedure consistent. In detail, all models use a hidden dimension of 128, 6 encoder layers, and 3 training epochs. The Transformer backbones employ 8 attention heads and a feed-forward dimension of 512. As shown in \cref{tab:ablation_backbone}, AR-GCN achieves the lowest optimality gaps across all evaluated scales on both TMAT-distributed ATSPs and ACVRPs, further demonstrating the effectiveness of the Gated GCN with dual-node representation in solving AVRPs.

\paragraph{Effect of $\boldsymbol{k}$-NN on TMAT AVRPs}
As discussed in \cref{sec:training}, under the TMAT distribution, directed edge lengths exhibit weak inter-edge correlations, which leads to a substantial discrepancy of patterns between local and global optima. Accordingly, we retain a full-graph view for TMAT AVRPs to achieve better performance. Here, we adopt $k$-NN sparsification to investigate the impact of incomplete graph visibility on solving TMAT AVRPs. Specifically, we set $k\in\{50,100,200\}$, and re-run inference on ATSPs and ACVRPs.
As shown in \cref{tab:ablation_sparsification}, when the graph view does not cover the full graph, the optimality gap increases as the visibility is reduced. This demonstrates that TMAT AVRPs exhibit a substantial discrepancy between local and global optima, and that incomplete visibility degrades solution quality. However, full-graph inference inevitably incurs higher computational costs; therefore, developing low-loss graph sparsification for TMAT AVRPs is a promising direction for future work. In addition, the sensitivity to the training and inference choices of $k$-NN on SVRPs is reported in Appendix~\ref{app:k_sensitivity}.

\vspace{-8pt}
\begin{table}[htbp]
  \centering
  \begin{minipage}{0.525\linewidth}
    \centering
    \captionsetup{font=footnotesize}
    \caption{Ablation results (gap, \%) of different model backbones based on our framework on ATSPs and ACVRPs.}
    \label{tab:ablation_backbone}
    \resizebox{\linewidth}{!}{
      \begin{tabular}{@{}l|c|c|c|c@{}}
        \toprule
        TMAT & \textbf{ATSP-50} & \textbf{ATSP-100} & \textbf{ATSP-500} & \textbf{ATSP-1K} \\
        \midrule
        MatNet & 2.83 & 3.52 & 12.52 & 30.82 \\
        ICAM & 1.32 & 1.98 & 12.72 & 50.28 \\
        AR-GCN & \textbf{0.40} & \textbf{0.89} & \textbf{1.31} & \textbf{1.64} \\
        \midrule
        TMAT & \textbf{ACVRP-50} & \textbf{ACVRP-100} & \textbf{ACVRP-500} & \textbf{ACVRP-1K} \\
        \midrule
        MatNet & 7.40 & 8.49 & 6.02 & 6.50 \\
        ICAM & 4.79 & 5.68 & 0.78 & -2.63 \\
        AR-GCN & \textbf{1.76} & \textbf{2.75} & \textbf{-1.83} & \textbf{-5.29} \\
        \bottomrule
      \end{tabular}
    }
  \end{minipage}
  \hfill
  \begin{minipage}{0.455\linewidth}
    \centering
    \captionsetup{font=footnotesize}
    \caption{Ablation results (gap, \%) of $k$-NN sparsification on ATSPs and ACVRPs}
    \label{tab:ablation_sparsification}
    \resizebox{\linewidth}{!}{
      \begin{tabular}{@{}l|c|c|c|c@{}}
        \toprule
        TMAT & \textbf{ATSP-50} & \textbf{ATSP-100} & \textbf{ATSP-500} & \textbf{ATSP-1K} \\
        \midrule
        AR-GCN & 0.40 & 0.89 & 1.31 & 1.64 \\
        AR-GCN$_{200}$ & 0.40 & 0.89 & 9.12 & 16.68 \\
        AR-GCN$_{100}$ & 0.40 & 0.89 & 15.99 & 21.94 \\
        AR-GCN$_{50}$ & 0.40 & 5.43 & 21.67 & 26.93 \\
        \midrule
        TMAT & \textbf{ACVRP-50} & \textbf{ACVRP-100} & \textbf{ACVRP-500} & \textbf{ACVRP-1K} \\
        \midrule
        AR-GCN & 1.76 & 2.75 & -1.83 & -5.29 \\
        AR-GCN$_{200}$ & 1.76 & 2.75 & 0.89 & -0.31 \\
        AR-GCN$_{100}$ & 1.76 & 2.75 & 5.25 & 4.33 \\
        AR-GCN$_{50}$ & 1.76 & 5.21 & 10.30 & 8.67 \\
        \bottomrule
      \end{tabular}
    }
  \end{minipage}
\end{table}

\begin{wraptable}[14]{r}{0.48\linewidth}
  \vspace{-8pt}
  \centering
  \captionsetup{font=footnotesize, skip=0pt}
  \caption{Ablation results (gap, \%) of MMC. (C, R, and S denote \texttt{Clamp}, \texttt{Reset}, and \texttt{Scale}, respectively.)}
  \label{tab:ablation_mmc}
  \resizebox{\linewidth}{!}{
    \begin{tabular}{@{}l|c|c|c@{}}
      \toprule
      \textbf{Uniform} & \textbf{STSP-100} & \textbf{STSP-1K} & \textbf{STSP-10K} \\
      \midrule
      AR-GCN$_{50}$ w/ C-R-S & 0.14 & 2.75 & 6.12 \\
      AR-GCN$_{50}$ w/ C-S & 0.15 & 3.03 & 11.13 \\
      AR-GCN$_{50}$ w/ S & 0.14 & 3.22 & 14.19 \\
      \midrule
      \textbf{Clustered} & \textbf{STSP-100} & \textbf{STSP-1K} & \textbf{STSP-10K} \\
      \midrule
      AR-GCN$_{50}$ w/ C-R-S & 3.04 & 6.48 & 7.14 \\
      AR-GCN$_{50}$ w/ C-S & 2.73 & 9.69 & 70.24 \\
      AR-GCN$_{50}$ w/ S & 2.91 & 8.48 & 15.57 \\
      \midrule
      \textbf{TMAT} & \textbf{ATSP-50} & \textbf{ATSP-100} & \textbf{ATSP-1K} \\
      \midrule
      AR-GCN w/ C-R-S & 0.48 & 0.82 & 1.70 \\
      AR-GCN w/ S & 0.40 & 0.89 & 1.64 \\
      \bottomrule
    \end{tabular}
  }
\end{wraptable}

\paragraph{Effect of MMC on Generalization}
\label{sec:ablation_mmc}
In this study, we investigate the impact of individual MMC operations on generalization. As presented in \cref{tab:ablation_mmc}, for STSPs, \texttt{Clamp} and \texttt{Reset} both play an important role in cross-scale and cross-distribution generalization. In contrast, for ATSPs, as discussed in \cref{sec:training}, \texttt{Clamp} and \texttt{Reset} have a limited impact on cross-scale generalization for TMAT-distributed AVRPs.
In future work, it would be valuable to investigate additional distributions for AVRPs, particularly those in which 1) local graph patterns generalize well to the global structure, and 2) significant outliers are present.

\section{Conclusion}
\label{sec:conclusion}
Anisotropic GCNs naturally possess edge awareness, making them particularly suitable for AVRPs. Compared to NAR decoding, AR decoding better enhances the dynamic decision-making capability of GCNs and mitigates suboptimal solutions induced by static heatmap-guided paradigms. Motivated by these findings, we propose AR-GCN by integrating Gated GCNs with AR decoding. Extensive evaluations demonstrate the efficiency and generalization capability of AR-GCN. In particular, AR-GCN achieves state-of-the-art overall performance, significantly outperforming existing neural baselines across various AVRPs. Overall, our work largely explores the capability of Gated GCNs for solving AVRPs, providing new insights into the design of edge-aware solvers for general VRPs.

\begin{ack}
\paragraph{Funding}
This work was supported in part by the National Natural Science Foundation of China under Grant 62206100, in part by the Guangdong Basic and Applied Basic Research Foundation under Grant 2024A1515011708, in part by the Guangzhou Basic and Applied Basic Research Foundation under Grant 2023A04J0319, and in part by the Youth S\&T Talent Support Programme of Guangdong Provincial Association for Science and Technology under Grant SKXRC2026760.
\paragraph{Competing Interests}
The authors declare no competing interests.
\end{ack}

\clearpage
\nocite{Concorde,JVT,Attn-Reshape,Sparsification,Generative,LocalEscaper,GFAnt,GCN-NPEC,DeepACO,GAT,DivTSP,Sym-NCO,ATSP,SAG,Xavier,ACS-CLS,GCN-1,ML4TSP,GCN-2,Active-Search,Rethink,HAC,Transformer,DIMES,Guided,Powerful,DropEdge,T2T,NeuroLKH,DualOpt,Position,SGDR,DiffBase,Pointerformer,GNARKD,SHIELD}
\nocite{*}
\bibliography{references}

@article{2-Opt,
    author = {G. A. Croes},
    journal = {Operations Research},
    pages = {791--812},
    title = {A Method for Solving Traveling-Salesman Problems},
    volume = {6},
    year = {1958}
}

@article{JVT,
    title = {Transforming asymmetric into symmetric traveling salesman problems},
    journal = {Operations Research Letters},
    volume = {2},
    number = {4},
    pages = {161--163},
    year = {1983},
    author = {Roy Jonker and Ton Volgenant},
}

@article{TSPLIB,
    author = {Gerhard Reinelt},
    journal = {ORSA Journal on Computing},
    pages = {376--384},
    title = {{TSPLIB}—{A} Traveling Salesman Problem Library},
    volume = {3},
    number = {4},
    year = {1991}
}

@article{LKH,
    author = {Keld Helsgaun},
    title = {An effective implementation of the {Lin–Kernighan} traveling salesman heuristic},
    journal = {European Journal of Operational Research},
    volume = {126},
    number = {1},
    pages = {106--130},
    year = {2000},
}

@inproceedings{ATSP,
    author={Cirasella, Jill and Johnson, David S. and McGeoch, Lyle A. and Zhang, Weixiong},
    title={The Asymmetric Traveling Salesman Problem: Algorithms, Instance Generators, and Tests},
    booktitle={Algorithm Engineering and Experimentation},
    year={2001},
    pages={32--59},
    volume={2153},
}

@misc{Concorde,
    author = {Applegate, David and Bixby, Robert and Chvatal, Vasek and Cook, William},
    title = {Concorde {TSP} solver},
    howpublished = {\url{https://math.uwaterloo.ca/tsp/concorde}},
    year = {2006},
}

@inproceedings{Xavier,
  title={Understanding the difficulty of training deep feedforward neural networks},
  author={Xavier Glorot and Yoshua Bengio},
  booktitle={International Conference on Artificial Intelligence and Statistics},
  year={2010},
  pages={249--256}
}

@inproceedings{GCN-1,
    title={Spectral Networks and Locally Connected Networks on Graphs},
    author={Joan Bruna and Wojciech Zaremba and Arthur Szlam and Yann LeCun},
    booktitle={International Conference on Learning Representations},
    year={2014},
    url={https://openreview.net/forum?id=DQNsQf-UsoDBa}
}

@inproceedings{Adam,
    title={Adam: A Method for Stochastic Optimization},
    author={Diederik P. Kingma and Jimmy Ba},
    booktitle={International Conference on Learning Representations},
    year={2015}
}

@article{GELU,
  title={Gaussian Error Linear Units ({GELUs})},
  author={Dan Hendrycks and Kevin Gimpel},
  journal={arXiv preprint arXiv:1606.08415},
  year={2016},
}

@article{LN,
    title={Layer Normalization},
    author={Jimmy Lei Ba and Jamie Ryan Kiros and Geoffrey E. Hinton},
    journal={arXiv preprint arXiv:1607.06450},
    year={2016}
}

@inproceedings{Transformer,
    author = {Vaswani, Ashish and Shazeer, Noam and Parmar, Niki and Uszkoreit, Jakob and Jones, Llion and Gomez, Aidan N. and Kaiser, Lukasz and Polosukhin, Illia},
    booktitle = {Advances in Neural Information Processing Systems},
    pages = {},
    title = {Attention is All you Need},
    volume = {30},
    year = {2017}
}

@article{ResGatedGCN,
    title={Residual Gated Graph ConvNets},
    author={Xavier Bresson and Thomas Laurent},
    journal={arXiv preprint arXiv:1711.07553},
    year={2017}
}

@article{CVRPLIB,
    title = {New benchmark instances for the Capacitated Vehicle Routing Problem},
    journal = {European Journal of Operational Research},
    volume = {257},
    pages = {845--858},
    year = {2017},
    number = {3},
    author = {Eduardo Uchoa and Diego Pecin and Artur Pessoa and Marcus Poggi and Thibaut Vidal and Anand Subramanian},
}

@inproceedings{GCN-2,
    title={Semi-Supervised Classification with Graph Convolutional Networks},
    author={Thomas N. Kipf and Max Welling},
    booktitle={International Conference on Learning Representations},
    year={2017},
    url={https://openreview.net/forum?id=SJU4ayYgl}
}

@inproceedings{SGDR,
    title={{SGDR}: Stochastic Gradient Descent with Warm Restarts},
    author={Ilya Loshchilov and Frank Hutter},
    booktitle={International Conference on Learning Representations},
    year={2017},
    url={https://openreview.net/forum?id=Skq89Scxx}
}

@techreport{LKH-3,
    author = {Keld Helsgaun},
    title = {An extension of the {Lin-Kernighan-Helsgaun} {TSP} solver for constrained traveling salesman and vehicle routing problems},
    institution = {Roskilde University},
    year = {2017},
    type = {Technical report},
}

@inproceedings{GAT,
  title={Graph Attention Networks},
  author={Veli{\v{c}}kovi{\'c}, Petar and Cucurull, Guillem and Casanova, Arantxa and Romero, Adriana and Li{\`o}, Pietro and Bengio, Yoshua},
  booktitle={International Conference on Learning Representations},
  year={2018},
  url={https://openreview.net/forum?id=rJXMpikCZ}
}

@inproceedings{DivTSP,
    author = {Bossek, Jakob and Kerschke, Pascal and Neumann, Aneta and Wagner, Markus and Neumann, Frank and Trautmann, Heike},
    title = {Evolving diverse {TSP} instances by means of novel and creative mutation operators},
    year = {2019},
    booktitle = {Proceedings of the 15th ACM/SIGEVO Conference on Foundations of Genetic Algorithms},
    pages = {58--71},
    numpages = {14},
}

@article{GatedGCN,
    title={An Efficient Graph Convolutional Network Technique for the Travelling Salesman Problem},
    author={Chaitanya K. Joshi and Thomas Laurent and Xavier Bresson},
    journal={arXiv preprint arXiv:1906.01227},
    year={2019}
}

@inproceedings{Attention,
    title={Attention, Learn to Solve Routing Problems!},
    author={Wouter Kool and Herke van Hoof and Max Welling},
    booktitle={International Conference on Learning Representations},
    year={2019},
    url={https://openreview.net/forum?id=ByxBFsRqYm}
}

@inproceedings{Powerful,
    title={How Powerful are Graph Neural Networks?},
    author={Keyulu Xu and Weihua Hu and Jure Leskovec and Stefanie Jegelka},
    booktitle={International Conference on Learning Representations},
    year={2019},
    url={https://openreview.net/forum?id=ryGs6iA5Km}
}

@inproceedings{GCN-NPEC,
    author = {Duan, Lu and Zhan, Yang and Hu, Haoyuan and Gong, Yu and Wei, Jiangwen and Zhang, Xiaodong and Xu, Yinghui},
    title = {Efficiently Solving the Practical Vehicle Routing Problem: A Novel Joint Learning Approach},
    year = {2020},
    booktitle = {Proceedings of the 26th ACM SIGKDD International Conference on Knowledge Discovery \& Data Mining},
    pages = {3054--3063}
}

@inproceedings{POMO,
    author = {Kwon, Yeong-Dae and Choo, Jinho and Kim, Byoungjip and Yoon, Iljoo and Gwon, Youngjune and Min, Seungjai},
    booktitle = {Advances in Neural Information Processing Systems},
    pages = {21188--21198},
    title = {{POMO}: Policy Optimization with Multiple Optima for Reinforcement Learning},
    volume = {33},
    year = {2020}
}

@inproceedings{DropEdge,
    title={{DropEdge}: Towards Deep Graph Convolutional Networks on Node Classification},
    author={Rong, Yu and Huang, Wenbing and Xu, Tingyang and Huang, Junzhou},
    booktitle={International Conference on Learning Representations},
    year={2020},
    url={https://openreview.net/forum?id=Hkx1qkrKPr}
}

@inproceedings{Att-GCN,
    title = {Generalize a Small Pre-trained Model to Arbitrarily Large {TSP} Instances},
    author = {Zhanghua Fu and Kaibin Qiu and Hongyuan Zha},
    booktitle = {Proceedings of the AAAI Conference on Artificial Intelligence},
    volume = {35},
    pages = {7474--7482},
    year = {2021}
}

@inproceedings{MatNet,
    author = {Kwon, Yeong-Dae and Choo, Jinho and Yoon, Iljoo and Park, Minah and Park, Duwon and Gwon, Youngjune},
    booktitle = {Advances in Neural Information Processing Systems},
    pages = {5138--5149},
    title = {Matrix encoding networks for neural combinatorial optimization},
    volume = {34},
    year = {2021}
}

@inproceedings{NeuroLKH,
    author = {Xin, Liang and Song, Wen and Cao, Zhiguang and Zhang, Jie},
    booktitle = {Advances in Neural Information Processing Systems},
    pages = {7472--7483},
    title = {{NeuroLKH}: Combining Deep Learning Model with {Lin-Kernighan-Helsgaun} Heuristic for Solving the Traveling Salesman Problem},
    volume = {34},
    year = {2021}
}

@Inproceedings{Rethink,
    author={Joshi, Chaitanya K. and Cappart, Quentin and Rousseau, Louis-Martin and Laurent, Thomas},
    title={Learning {TSP} Requires Rethinking Generalization},
    booktitle={International Conference on Principles and Practice of Constraint Programming},
    pages={33:1--33:21},
    year={2021},
    volume={210},
}

@inproceedings{HAC,
    title = {Learning to Solve Travelling Salesman Problem with Hardness-Adaptive Curriculum},
    author = {Zhang, Zeyang and Zhang, Ziwei and Wang, Xin and Zhu, Wenwu},
    booktitle = {Proceedings of the AAAI Conference on Artificial Intelligence},
    volume = {36},
    pages = {9136--9144},
    year = {2022}
}

@inproceedings{DIMES,
    author = {Qiu, Ruizhong and Sun, Zhiqing and Yang, Yiming},
    booktitle = {Advances in Neural Information Processing Systems},
    pages = {25531--25546},
    title = {{DIMES}: A Differentiable Meta Solver for Combinatorial Optimization Problems},
    volume = {35},
    year = {2022}
}

@inproceedings{Sym-NCO,
    author = {Kim, Minsu and Park, Junyoung and Park, Jinkyoo},
    booktitle = {Advances in Neural Information Processing Systems},
    pages = {1936--1949},
    title = {{Sym-NCO}: Leveraging Symmetricity for Neural Combinatorial Optimization},
    volume = {35},
    year = {2022}
}

@article{HGS,
    title = {Hybrid genetic search for the {CVRP}: Open-source implementation and {SWAP}* neighborhood},
    journal = {Computers \& Operations Research},
    volume = {140},
    pages = {105643},
    year = {2022},
    author = {Thibaut Vidal},
}

@inproceedings{Active-Search,
    title={Efficient Active Search for Combinatorial Optimization Problems},
    author={André Hottung and Yeong-Dae Kwon and Kevin Tierney},
    booktitle={International Conference on Learning Representations},
    year={2022},
    url={https://openreview.net/forum?id=nO5caZwFwYu}
}

@inproceedings{Guided,
    title={Graph Neural Network Guided Local Search for the Traveling Salesperson Problem},
    author={Benjamin Hudson and Qingbiao Li and Matthew Malencia and Amanda Prorok},
    booktitle={International Conference on Learning Representations},
    year={2022},
    url={https://openreview.net/forum?id=ar92oEosBIg}
}

@inproceedings{H-TSP,
    author = {Pan, Xuanhao and Jin, Yan and Ding, Yuandong and Feng, Mingxiao and Zhao, Li and Song, Lei and Bian, Jiang},
    title = {{H-TSP}: Hierarchically Solving the Large-Scale Traveling Salesman Problem},
    booktitle = {Proceedings of the AAAI Conference on Artificial Intelligence},
    volume = {37},
    pages = {9345--9353},
    year = {2023},
}

@inproceedings{Pointerformer,
    title={Pointerformer: Deep Reinforced Multi-Pointer Transformer for the Traveling Salesman Problem},
    author={Yan Jin and Yuandong Ding and Xuanhao Pan and Kun He and Li Zhao and Tao Qin and Lei Song and Jiang Bian},
    booktitle={Proceedings of the AAAI Conference on Artificial Intelligence},
    volume={37},
    pages={8132--8140},
    year={2023}
}

@inproceedings{BQ-NCO,
    author = {Drakulic, Darko and Michel, Sofia and Mai, Florian and Sors, Arnaud and Andreoli, Jean-Marc},
    booktitle = {Advances in Neural Information Processing Systems},
    pages = {77416--77429},
    title = {{BQ-NCO}: Bisimulation Quotienting for Efficient Neural Combinatorial Optimization},
    volume = {36},
    year = {2023}
}

@inproceedings{DeepACO,
    author = {Ye, Haoran and Wang, Jiarui and Cao, Zhiguang and Liang, Helan and Li, Yong},
    booktitle = {Advances in Neural Information Processing Systems},
    pages = {43706--43728},
    title = {{DeepACO}: Neural-enhanced Ant Systems for Combinatorial Optimization},
    volume = {36},
    year = {2023}
}

@inproceedings{DIFUSCO,
    author={Sun, Zhiqing and Yang, Yiming},
    booktitle={Advances in Neural Information Processing Systems},
    pages={3706--3731},
    title={{DIFUSCO}: Graph-based Diffusion Solvers for Combinatorial Optimization},
    volume={36},
    year={2023}
}

@inproceedings{LEHD,
    author={Luo, Fu and Lin, Xi and Liu, Fei and Zhang, Qingfu and Wang, Zhenkun},
    booktitle={Advances in Neural Information Processing Systems},
    pages={8845--8864},
    title={Neural Combinatorial Optimization with Heavy Decoder: Toward Large Scale Generalization},
    volume={36},
    year={2023}
}

@inproceedings{T2T,
    author = {Li, Yang and Guo, Jinpei and Wang, Runzhong and Yan, Junchi},
    booktitle = {Advances in Neural Information Processing Systems},
    pages = {50020--50040},
    title = {{T2T}: From Distribution Learning in Training to Gradient Search in Testing for Combinatorial Optimization},
    volume = {36},
    year = {2023}
}

@inproceedings{SAG,
    author = {Min, Yimeng and Bai, Yiwei and Gomes, Carla P},
    booktitle = {Advances in Neural Information Processing Systems},
    pages = {47264--47278},
    title = {Unsupervised Learning for Solving the Travelling Salesman Problem},
    volume = {36},
    year = {2023}
}

@inproceedings{Omni-VRP,
    title={Towards Omni-Generalizable Neural Methods for Vehicle Routing Problems},
    author={Zhou, Jianan and Wu, Yaoxin and Song, Wen and Cao, Zhiguang and Zhang, Jie},
    booktitle={Proceedings of the 40th International Conference on Machine Learning},
    pages={42769--42789},
    volume={202},
    year={2023},
}

@inproceedings{GNARKD,
    title={Distilling Autoregressive Models to Obtain High-Performance Non-autoregressive Solvers for Vehicle Routing Problems with Faster Inference Speed},
    author={Yubin Xiao and Di Wang and Boyang Li and Mingzhao Wang and Xuan Wu and Changliang Zhou and You Zhou},
    booktitle={Proceedings of the AAAI Conference on Artificial Intelligence},
    volume={38},
    pages={20274--20283},
    year={2024}
}

@inproceedings{GLOP,
    title = {{GLOP}: Learning Global Partition and Local Construction for Solving Large-Scale Routing Problems in Real-Time},
    author = {Haoran Ye and Jiarui Wang and Helan Liang and Zhiguang Cao and Yong Li and Fanzhang Li},
    booktitle = {Proceedings of the AAAI Conference on Artificial Intelligence},
    volume = {38},
    pages = {20284--20292},
    year = {2024}
}

@inproceedings{FastT2T,
    author = {Li, Yang and Guo, Jinpei and Wang, Runzhong and Zha, Hongyuan and Yan, Junchi},
    booktitle = {Advances in Neural Information Processing Systems},
    pages = {30179--30206},
    title = {{Fast T2T}: Optimization Consistency Speeds Up Diffusion-Based Training-to-Testing Solving for Combinatorial Optimization},
    volume = {37},
    year = {2024}
}

@article{GREAT,
    title={A {GREAT} Architecture for Edge-Based Graph Problems Like {TSP}},
    author={Attila Lischka and Filip Rydin and Jiaming Wu and Morteza Haghir Chehreghani and Balázs Kulcsár},
    journal={arXiv preprint arXiv:2408.16717},
    year={2024}
}

@article{ICAM,
    title={Instance-Conditioned Adaptation for Large-scale Generalization of Neural Routing Solver},
    author={Changliang Zhou and Xi Lin and Zhenkun Wang and Xialiang Tong and Mingxuan Yuan and Qingfu Zhang},
    journal={arXiv preprint arXiv:2405.01906},
    year={2024}
}

@article{Sparsification,
    title={Less Is More - On the Importance of Sparsification for Transformers and Graph Neural Networks for {TSP}},
    author={Attila Lischka and Jiaming Wu and Rafael Basso and Morteza Haghir Chehreghani and Balázs Kulcsár},
    journal={arXiv preprint arXiv:2403.17159},
    year={2024}
}

@inproceedings{ACS-CLS,
  author={Huang, Jun-Quan and Liang, Zhen-An and Chen, Zong-Gan and Li, Jian-Yu and Zhao, Hong and Jiang, Yuncheng and Zhan, Zhi-Hui and Zhang, Jun},
  booktitle={2024 11th International Conference on Machine Intelligence Theory and Applications (MiTA)},
  title={Crowdsourcing Logistics Scheduling Based on An Ant Colony System Approach},
  year={2024},
  pages={1--8},
}

@inproceedings{INViT,
    title={{INViT}: A Generalizable Routing Problem Solver with Invariant Nested View Transformer},
    author={Han Fang and Zhihao Song and Paul Weng and Yutong Ban},
    booktitle={Proceedings of the 41st International Conference on Machine Learning},
    pages={12973--12992},
    volume={235},
    year={2024},
}

@inproceedings{Position,
    title={Position: Rethinking Post-Hoc Search-Based Neural Approaches for Solving Large-Scale Traveling Salesman Problems},
    author={Yifan Xia and Xianliang Yang and Zichuan Liu and Zhihao Liu and Lei Song and Jiang Bian},
    booktitle={Proceedings of the 41st International Conference on Machine Learning},
    pages={54178--54190},
    volume={235},
    year={2024}
}

@inproceedings{ELG,
    author = {Gao, Chengrui and Shang, Haopu and Xue, Ke and Li, Dong and Qian, Chao},
    title = {Towards Generalizable Neural Solvers for Vehicle Routing Problems via Ensemble with Transferrable Local Policy},
    year = {2024},
    booktitle = {Proceedings of the Thirty-Third International Joint Conference on Artificial Intelligence (IJCAI-24)},
    pages = {6914--6922}
}

@inproceedings{SIGD,
    title={Self-Improvement for Neural Combinatorial Optimization: Sample without Replacement, but Improvement},
    author={Jonathan Pirnay and Dominik G. Grimm},
    booktitle={Transactions on Machine Learning Research},
    year={2024},
    url={https://openreview.net/forum?id=agT8ojoH0X}
}

@inproceedings{DRHG,
    title={Destroy and Repair Using Hyper Graphs for Routing},
    author={Ke Li and Fei Liu and Zhengkun Wang and Qingfu Zhang},
    booktitle={Proceedings of the AAAI Conference on Artificial Intelligence},
    volume={39},
    pages={18341--18349},
    year={2025}
}

@inproceedings{DualOpt,
    title={{DualOpt}: A Dual Divide-and-Optimize Algorithm for the Large-scale Traveling Salesman Problem},
    author={Shipei Zhou and Yuandong Ding and Chi Zhang and Zhiguang Cao and Yan Jin},
    booktitle={Proceedings of the AAAI Conference on Artificial Intelligence},
    volume={39},
    pages={27178--27186},
    year={2025}
}

@inproceedings{DiffBase,
    title={An Efficient Diffusion-based Non-Autoregressive Solver for Traveling Salesman Problem},
    author={Wang, Mingzhao and Zhou, You and Cao, Zhiguang and Xiao, Yubin and Wu, Xuan and Pang, Wei and Jiang, Yuan and Yang, Hui and Zhao, Peng and Li, Yuanshu},
    booktitle={Proceedings of the 31st ACM SIGKDD Conference on Knowledge Discovery and Data Mining},
    year={2025}
}

@article{Generative,
    title={Generative Modeling for Robust Deep Reinforcement Learning on the Traveling Salesman Problem},
    author={Michael Li and Eric Bae and Christopher Haberland and Natasha Jaques},
    journal={arXiv preprint arXiv:2508.08718},
    year={2025}
}

@article{LocalEscaper,
    title={{LocalEscaper}: A Weakly-supervised Framework with Regional Reconstruction for Scalable Neural {TSP} Solvers},
    author={Junrui Wen and Yifei Li and Bart Selman and Kun He},
    journal={arXiv preprint arXiv:2502.12484},
    year={2025}
}

@article{RsGCN,
    title={{RsGCN}: Subgraph-Based Rescaling Enhances Generalization of {GCNs} for Solving Traveling Salesman Problems},
    author={Huang, Junquan and Chen, Zong-Gan and Jiang, Yuncheng and Zhan, Zhi-Hui},
    journal={arXiv preprint arXiv:2506.00533},
    year={2025}
}

@article{Attn-Reshape,
  author={Wang, Yang and Jia, Ya-Hui and Chen, Wei-Neng and Mei, Yi},
  journal={IEEE Transactions on Neural Networks and Learning Systems},
  title={Distance-Aware Attention Reshaping for Enhancing Generalization of Neural Solvers},
  year={2025},
  pages={1--15}
}

@inproceedings{GFAnt,
    title={Ant Colony Sampling with {GFlowNets} for Combinatorial Optimization},
    author={Kim, Minsu and Choi, Sanghyeok and Son, Jiwoo and Kim, Hyeonah and Park, Jinkyoo and Bengio, Yoshua},
    booktitle={Proceedings of The 28th International Conference on Artificial Intelligence and Statistics},
    year={2025},
    pages={469--477},
    volume={258}
}

@inproceedings{SIL,
    title={Boosting Neural Combinatorial Optimization for Large-Scale Vehicle Routing Problems},
    author={Fu Luo and Xi Lin and Yaoxin Wu and Zhenkun Wang and Xialiang Tong and Mingxuan Yuan and Qingfu Zhang},
    booktitle={International Conference on Learning Representations},
    year={2025},
    url={https://openreview.net/forum?id=TbTJJNjumY}
}

@inproceedings{GOAL,
   title={{GOAL}: A Generalist Combinatorial Optimization Agent Learner},
   author={Darko Drakulic and Sofia Michel and Jean-Marc Andreoli},
   booktitle={International Conference on Learning Representations},
   year={2025},
   url={https://openreview.net/forum?id=z2z9suDRjw}
}

@inproceedings{UniCO,
    title={{UniCO}: On Unified Combinatorial Optimization via Problem Reduction to Matrix-Encoded General {TSP}},
    author={Pan, Wenzheng and Xiong, Hao and Ma, Jiale and Zhao, Wentao and Li, Yang and Yan, Junchi},
    booktitle={International Conference on Learning Representations},
    year={2025},
    url={https://openreview.net/forum?id=yEwakMNIex}
}

@inproceedings{ML4TSP,
    title={{Unify ML4TSP}: Drawing Methodological Principles for {TSP} and Beyond from Streamlined Design Space of Learning and Search},
    author={Li, Yang and Ma, Jiale and Pan, Wenzheng and Wang, Runzhong and Geng, Haoyu and Yang, Nianzu and Yan, Junchi},
    booktitle={International Conference on Learning Representations},
    year={2025},
    url={https://openreview.net/forum?id=grU1VKEOLi}
}

@inproceedings{SHIELD,
    title={{SHIELD}: Multi-task Multi-distribution Vehicle Routing Solver with Sparsity and Hierarchy},
    author={Yong Liang Goh and Zhiguang Cao and Yining Ma and Jianan Zhou and Mohammed Haroon Dupty and Wee Sun Lee},
    booktitle={Proceedings of the 42nd International Conference on Machine Learning},
    pages={19679--19711},
    volume={267},
    year={2025},
}

@article{CVRPLIB-XL,
  title={The {XL} Instances for the Capacitated Vehicle Routing Problem},
  author={Eduardo Queiroga and Rafael Martinelli and Anand Subramanian and Eduardo Uchoa and Thibaut Vidal},
  journal={arXiv preprint arXiv:2601.11467},
  year={2026},
}

@inproceedings{RADAR,
  title={{RADAR}: Learning to Route with Asymmetry-aware Distance Representations},
  author={Hang Yi and Ziwei Huang and Yining Ma and Zhiguang Cao},
  booktitle={International Conference on Learning Representations},
  year={2026},
  url={https://openreview.net/forum?id=lWdxX5s9T1}
}

@inproceedings{RRNCO,
  title={{RRNCO}: Towards Real-World Routing with Neural Combinatorial Optimization},
  author={Jiwoo Son and Zhikai Zhao and Federico Berto and Chuanbo Hua and Zhiguang Cao and Changhyun Kwon and Jinkyoo Park},
  booktitle={International Conference on Learning Representations},
  year={2026},
  url={https://openreview.net/forum?id=sKvo9ZZfpe}
}
\bibliographystyle{unsrtnat}

\clearpage
\appendix
\section{Implementation Details for CVRP}
\label{app:cvrp_implementation}
Following the implementation of \citet{LEHD}, we represent a tour of CVRP-$n$ as a 2D matrix $\gT \in \sR^{\left(n+1\right)\times 2}$. $\gT_{i,0}$ denotes the index of the node to be visited at step $i$, while $\gT_{i,1}$ is a binary indicator specifying whether the vehicle returns to the depot after visiting $\gT_{i,0}$. Specifically, $\gT_{i,1}=1$ indicates that the vehicle immediately returns to the depot (indexed by 0) after visiting $\gT_{i,0}$, whereas $\gT_{i,1}=0$ means that no return to the depot is required. An example of a 2D tour and its flattened representation for CVRP-5 is shown in \cref{eq:cvrp_tour}.
\begin{equation}
  \begin{bmatrix}
    0 & 2 & 1 & 3 & 5 & 4 \\
    0 & 1 & 0 & 0 & 1 & 1
  \end{bmatrix}
  \;\xrightarrow{\text{flatten}}\;
  \left[\ 0\ \ 2\ \ 0\ \ 1\ \ 3\ \ 5\ \ 0\ \ 4\ \ 0\ \right].
  \label{eq:cvrp_tour}
\end{equation}
This design facilitates structure alignment and enables efficient batch operations during both training and inference.

\section{Details of Data and Solution Generation}
\label{app:data_generation}
\subsection{Data Generation}
The generation of SVRPs with diverse distributions (uniform, clustered, explosion, and implosion) involves multiple parameter settings. We adopt the code released by \citet{INViT} and follow their configurations. Detailed descriptions can be found in their publication and are omitted here for brevity.
\subsection{Solution Generation}
Our training sets are solved using LKH-3. For consistency, we set the \texttt{RUNS} parameter of LKH-3 to 1 and \texttt{MAX\_TRIALS} to 10K. Specifically, \texttt{MAX\_CANDIDATES} is set to 5 for SVRPs and 6 for AVRPs, respectively. In addition, following the official examples, we enable the \texttt{SPECIAL} option for CVRPs. To avoid excessive time consumption, we set \texttt{TIME\_LIMIT} to $n$ seconds, where $n$ denotes the problem scale. Despite allowing several hours of solution time, infeasible solutions (i.e., customer demands exceeding the remaining vehicle capacity) may still occur for SCVRP-5K and SCVRP-10K. In such cases, we apply an additional correction by inserting a return-to-depot action before any delivery that would exceed the remaining vehicle capacity. For HGS, we adopt its Python wrapper, PyHygese, to generate benchmark results for the SCVRP and ACVRP test sets. All hyperparameters are kept at their default settings, with only the maximum runtime constrained to $n$ seconds. In addition, HGS does not fully support asymmetric distance matrices. The generated tour lengths may be computed based on symmetric distances, and therefore require manual recalculation for correction. Specifically, the average tour lengths before and after correction, as well as the average correction ratios, are reported in~\cref{tab:correction}.

In AR-GCN, we adopt different rollout strategies for TSPs and CVRPs when generating multiple solutions. Specifically, when rolling out 8 solutions for TSPs, we randomly select 8 distinct nodes as starting nodes and perform greedy search from each of them. In contrast, for CVRPs, the starting node is fixed to the depot. Therefore, we initiate a beam search with width 8 from the depot, where the 8 beam nodes are selected from the candidate nodes with the highest probabilities. Subsequently, greedy search is performed independently from each of these beam nodes.

\begin{table}[htbp]
  \centering
  \captionsetup{font=small}
  \caption{Correction details for the tours generated by HGS and LKH-3. The result format is ``pre-correction length $\rightarrow$ post-correction length (correction ratio)'', where the correction ratio is computed as $(L_\text{post} / L_\text{pre} - 1)$.}
  \label{tab:correction}
  \resizebox{\linewidth}{!}{
    \begin{tabular}{@{}l|c|c|c|c@{}}
      \toprule
      Task & \textbf{ACVRP-50} & \textbf{ACVRP-100} & \textbf{ACVRP-500} & \textbf{ACVRP-1K} \\
      \midrule
      HGS (TMAT) & 2.0218 $\rightarrow$ 2.0247 (0.14\%) & 2.1517 $\rightarrow$ 2.1575 (0.27\%) & 2.6416 $\rightarrow$ 2.6723 (1.16\%) & 2.9446 $\rightarrow$ 3.0084 (2.17\%) \\
      \bottomrule
      \toprule
      Task & \textbf{SCVRP-100} & \textbf{SCVRP-1K} & \textbf{SCVRP-5K} & \textbf{SCVRP-10K} \\
      \midrule
      LKH-3 (Uniform) & 16.77 $\rightarrow$ 16.77 (0.00\%) & 130.62 $\rightarrow$ 130.62 (0.00\%) & 685.44 $\rightarrow$ 685.44 (0.00\%) & 1383.11 $\rightarrow$ 1407.55 (1.77\%) \\
      LKH-3 (Clustered) & 14.71 $\rightarrow$ 14.71 (0.00\%) & 115.42 $\rightarrow$ 115.42 (0.00\%) & 518.47 $\rightarrow$ 519.23 (0.15\%) & 1215.12 $\rightarrow$ 1267.29 (4.29\%) \\
      LKH-3 (Explosion) & 14.25 $\rightarrow$ 14.25 (0.00\%) & 89.37 $\rightarrow$ 89.37 (0.00\%) & 396.34 $\rightarrow$ 396.68 (0.09\%) & 796.90 $\rightarrow$ 806.86 (1.25\%) \\
      LKH-3 (Implosion) & 16.04 $\rightarrow$ 16.04 (0.00\%) & 122.07 $\rightarrow$ 122.07 (0.00\%) & 649.79 $\rightarrow$ 649.79 (0.00\%) & 1452.57 $\rightarrow$ 1492.34 (2.74\%)\\
      \bottomrule
    \end{tabular}
  }
\end{table}

\section{Visualization of Training Loss}
\label{app:train_loss}
\begin{figure}[htbp]
  \centering
  \hfill
  \begin{subfigure}{0.45\linewidth}
    \centering
    \includegraphics[width=\linewidth]{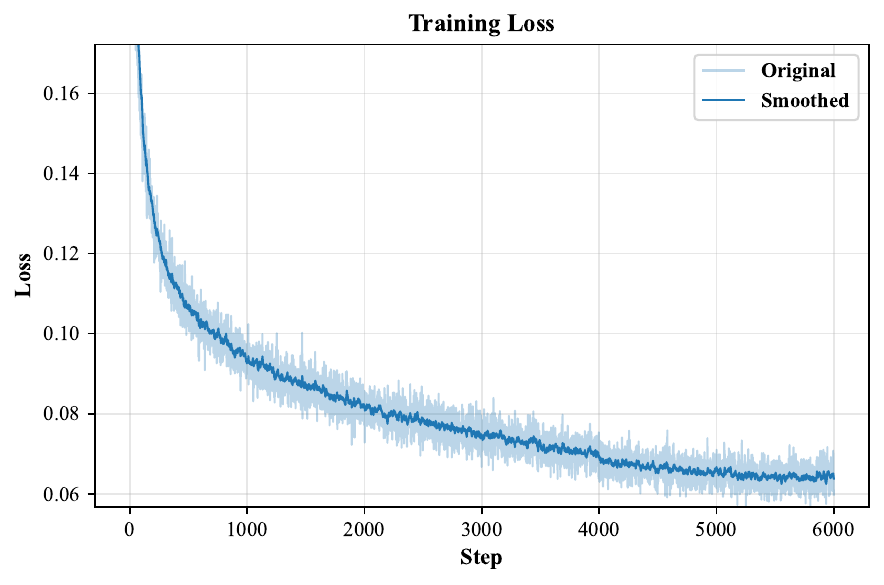}
    \caption{AR-GCN$_{50}$ on STSP-100.}
  \end{subfigure}
  \hfill
  \begin{subfigure}{0.45\linewidth}
    \centering
    \includegraphics[width=\linewidth]{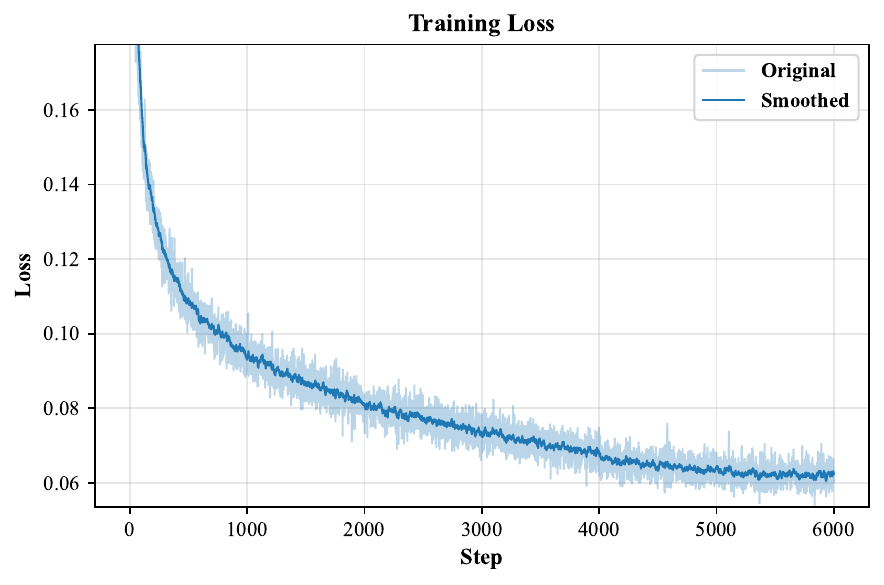}
    \caption{AR-GCN$_{100}$ on STSP-100.}
  \end{subfigure}
  \hfill

  \medskip

  \hfill
  \begin{subfigure}{0.45\linewidth}
    \centering
    \includegraphics[width=\linewidth]{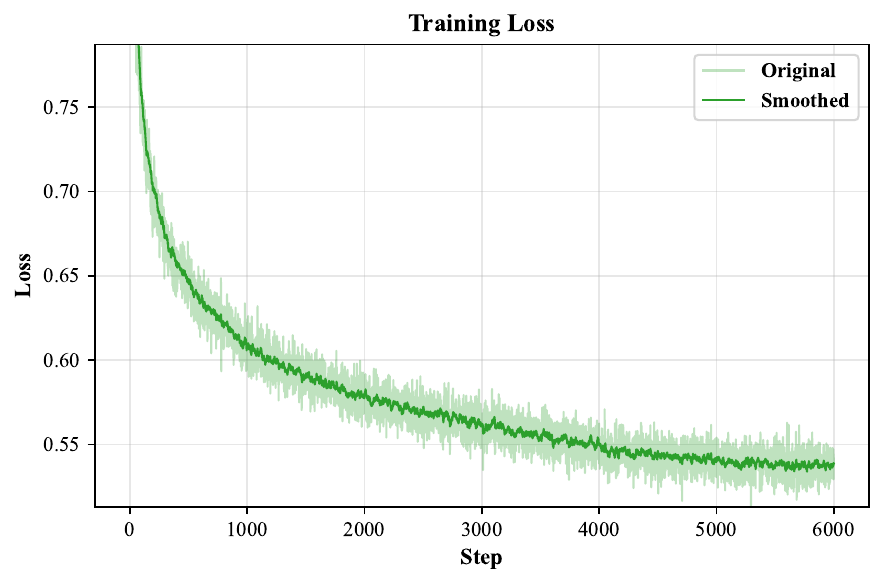}
    \caption{AR-GCN$_{50}$ on SCVRP-100.}
  \end{subfigure}
  \hfill
  \begin{subfigure}{0.45\linewidth}
    \centering
    \includegraphics[width=\linewidth]{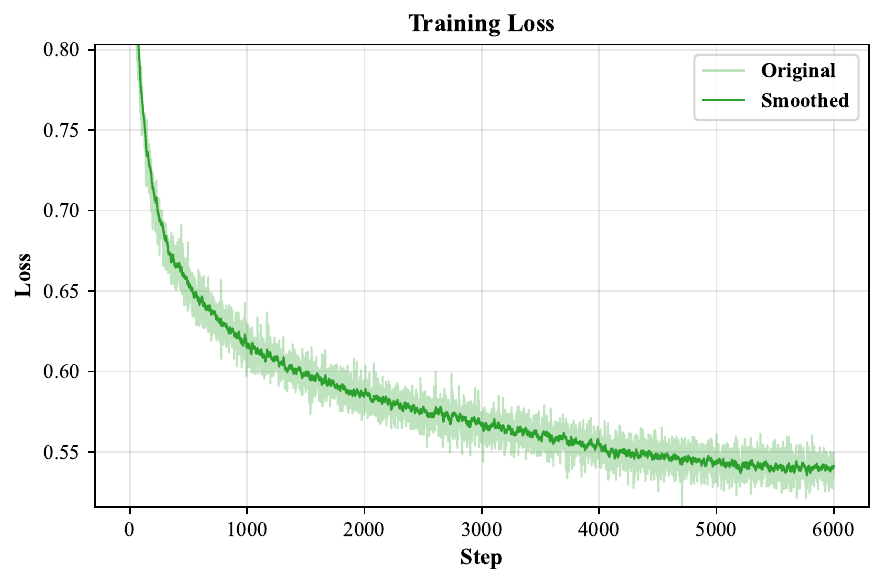}
    \caption{AR-GCN$_{100}$ on SCVRP-100.}
  \end{subfigure}
  \hfill

  \medskip

  \hfill
  \begin{subfigure}{0.45\linewidth}
    \centering
    \includegraphics[width=\linewidth]{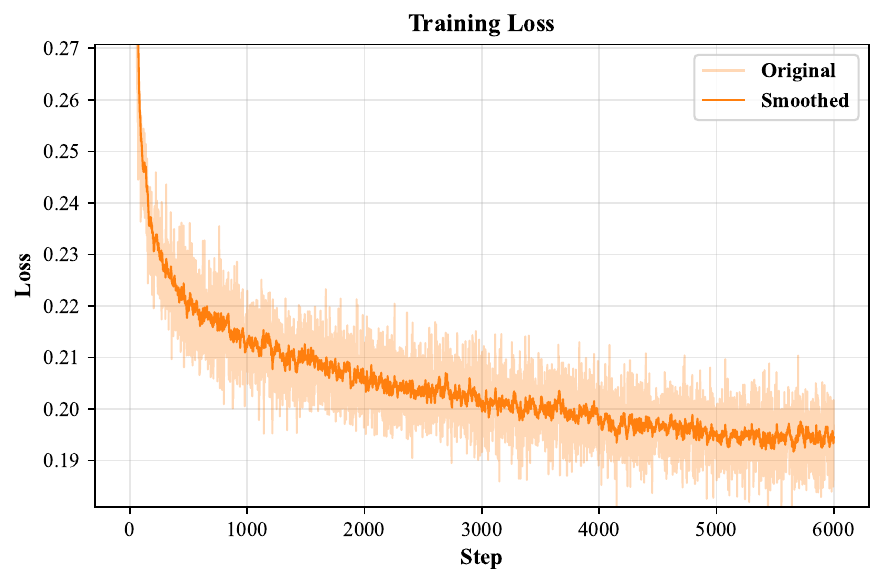}
    \caption{AR-GCN on ATSP-100.}
  \end{subfigure}
  \hfill
  \begin{subfigure}{0.45\linewidth}
    \centering
    \includegraphics[width=\linewidth]{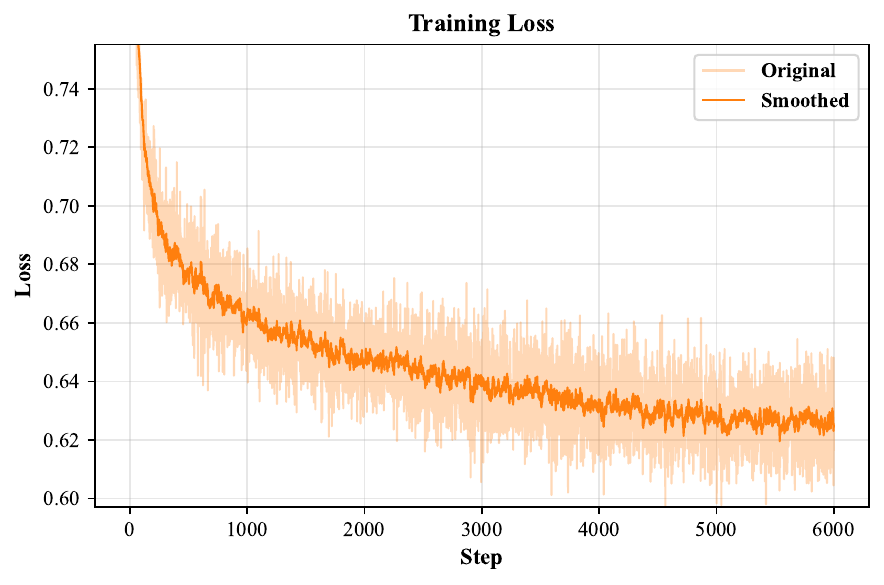}
    \caption{AR-GCN on ACVRP-100.}
  \end{subfigure}
  \hfill

  \caption{Training losses of AR-GCN under different settings.}
  \label{fig:training_loss}
\end{figure}

The training loss of AR-GCN on different tasks is shown in \cref{fig:training_loss}. It can be observed that the training loss on AVRPs is higher than that on SVRPs. This can be attributed to the increased complexity of asymmetric features, which makes learning more challenging for the model.

\section{Sensitivity to Receptive Field Size}
\label{app:k_sensitivity}

\paragraph{Training time}
We train separate models with $k\in\{10,25,30,50,75,100\}$ on uniform-distribution STSPs, and evaluate each model on STSPLIB using the same $k$ as during training. As shown in \cref{tab:k_train}, larger receptive fields generally lead to more robust performance on STSPs. However, on very large-scale instances (>10K), excessively large receptive fields do not necessarily provide further benefits and may even degrade performance.

\paragraph{Inference time}
We train the model with $k$=50 on uniformly distributed SCVRP instances, and evaluate it on both uniform- and clustered-distribution SCVRPs using $k\in\{30,40,50,60,70\}$. As shown in \cref{tab:k_test}, when the inference-time $k$ differs from the training setting, larger receptive fields yield lower relative gaps on smaller-scale SCVRPs, whereas smaller receptive fields tend to perform better as the problem scale increases. On clustered distributions, which present more challenging spatial structures, smaller receptive fields can leverage spatial proximity to filter out low-quality candidate nodes, thereby reducing suboptimal decisions.

\begin{table}[htbp]
  \centering
  \begin{minipage}{0.508\linewidth}
    \centering
    \captionsetup{font=footnotesize}
    \caption{Optimality gaps (\%) on STSPLIB with matched training and inference $k$ values.}
    \label{tab:k_train}
    \resizebox{\linewidth}{!}{
      \begin{tabular}{@{}r|ccccc@{}}
        \toprule
        $k$ & $\leq$100 & (100, 1K] & (1K, 10K] & $>$10K & All \\
        \midrule
        10  & 5.34 & 6.58 & 11.26 & 12.33 & 8.22 \\
        25  & 0.67 & 3.11 & 7.44 & 7.68 & 4.38 \\
        30  & 0.55 & \textbf{2.40} & 7.00 & 7.77 & 3.89 \\
        50  & 0.20 & 2.96 & 6.37 & \textbf{6.82} & 3.84 \\
        75  & \textbf{0.08} & \textbf{2.40} & 6.04 & 7.83 & 3.53 \\
        100 & 0.11 & 2.46 & \textbf{5.77} & 7.94 & \textbf{3.48} \\
        \bottomrule
      \end{tabular}
    }
  \end{minipage}
  \hfill
  \begin{minipage}{0.472\linewidth}
    \centering
    \captionsetup{font=footnotesize}
    \caption{Optimality gaps (\%) on SCVRPs with varying inference $k$ values ($k$=50 as the reference).}
    \label{tab:k_test}
    \resizebox{\linewidth}{!}{
      \begin{tabular}{@{}r|ccc|ccc@{}}
        \toprule
        \multirow{2}{*}{$k$} & \multicolumn{3}{c|}{\textbf{Uniform}} & \multicolumn{3}{c}{\textbf{Clustered}} \\
        & 100 & 1K & 5K & 100 & 1K & 5K \\
        \midrule
        30 & 0.29 & 0.28 & \textbf{-0.21} &  0.23 & -0.01 & \textbf{-0.39} \\
        40 & 0.02 & 0.02 & -0.20 &  0.03 & \textbf{-0.11} & -0.20 \\
        50 & 0.00 & \textbf{0.00} &  0.00 &  0.00 &  0.00 &  0.00 \\
        60 & -0.11 & 0.14 &  0.23 & -0.10 &  0.12 &  0.24 \\
        70 & \textbf{-0.17} & 0.18 &  0.47 & \textbf{-0.10} &  0.24 &  0.56 \\
        \bottomrule
      \end{tabular}
    }
  \end{minipage}
\end{table}

\section{Inference Computation}
\label{app:inference_computation}

The main results show that AR-GCN achieves lower optimality gaps than several faster baselines. Node-aware models typically take $O(n)$ node features as input, whereas AR-GCN explicitly encodes pairwise relationships from an $O(n^2)$ distance matrix. Explicit edge encoding introduces additional neural computation, while solution time also reflects memory access and neighborhood selection. We therefore analyze FLOPs to quantify the computation involved in feature processing.

Following SHIELD~\citep{SHIELD}, we report neural forward GFLOPs per instance in \cref{tab:flops_overview}, complementing parameter counts and solution time. All methods use one rollout per instance. We count all neural forward operations in FP32, with one multiply--accumulate counted as two FLOPs. Input preparation and search bookkeeping are excluded.

For uniform STSP-10K, AR-GCN$_{50}$ requires 11.6\,K GFLOPs per solution, compared with 502.0 for INViT. However, as shown in \cref{tab:main_results_stsp}, AR-GCN$_{50}$ reduces solution time from 2.27m to 29.21s (about $4.7\times$ faster), while achieving a 25.0\% lower optimality gap (6.12\% vs. 8.16\%). INViT's low neural FLOPs reflect its use of small local views. Constructing these views requires neighborhood selection and data indexing, which contribute to solution time but are excluded from the neural FLOPs count.

On ATSP-1K, AR-GCN requires 138.7\,K GFLOPs per solution, 33.2\% fewer than GOAL's 207.6\,K. The main results also show a 26.8\% reduction in optimality gap (2.24\% to 1.64\%) and a 20.6\% reduction in solution time (3.64m to 2.89m) compared with GOAL (\cref{tab:main_results_avrp}). AR-GCN achieves these results with only 0.628M learnable parameters.

\begin{table}[htbp]
  \centering
  \caption{Neural forward computation per instance (GFLOPs) for one solution. OOM denotes out-of-memory on the 24 GB profiling device, and --- denotes an unsupported setting or one absent from the main comparison.}
  \label{tab:flops_overview}
  \setlength{\tabcolsep}{10pt}
  \resizebox{\linewidth}{!}{%
    \begin{tabular}{@{}l|cccc|cccc@{}}
      \toprule
      Task & \multicolumn{4}{c|}{\textbf{STSP}} & \multicolumn{4}{c}{\textbf{SCVRP}} \\
      \cmidrule{2-9}
      Scale & 100 & 1K & 5K & 10K & 100 & 1K & 5K & 10K \\
      \midrule
      \cellcolor{green!7} POMO & 0.3 & 6.6 & 116.0 & 439.1 & 0.3 & 6.8 & 118.9 & 450.4 \\
      \cellcolor{green!7} Omni-VRP & 0.3 & 6.6 & 116.0 & 439.1 & 0.3 & 6.8 & 119.2 & 454.2 \\
      \cellcolor{green!7} LEHD & 13.4 & 2.3\,K & 167.7\,K & 1222.9\,K & 13.7 & 2.3\,K & 167.8\,K & 1223.3\,K \\
      \cellcolor{green!7} ELG & 0.3 & 6.8 & 116.9 & 441.0 & 0.3 & 7.0 & 119.7 & 452.3 \\
      \cellcolor{green!7} INViT & 4.3 & 49.6 & 250.6 & 502.0 & 11.0 & 110.5 & 551.7 & 1.1\,K \\
      \cellcolor{green!7} SIGD & 20.1 & 3.5\,K & 251.9\,K & 1835.7\,K & 35.4 & 1.8\,K & 10.0\,K & 20.2\,K \\
      \cellcolor{red!5} ICAM & 0.5 & 11.7 & 202.6 & 765.7 & 0.5 & 12.0 & 209.5 & 793.8 \\
      \cellcolor{red!5} GREAT & 13.5 & 1.4\,K & OOM & OOM & 18.8 & 1.9\,K & OOM & OOM \\
      \cellcolor{red!5} GOAL & --- & --- & --- & --- & 239.4 & 6.1\,K & 32.1\,K & 64.6\,K \\
      \cellcolor{red!5} AR-GCN$_{50}$ & 78.0 & 1.1\,K & 5.8\,K & 11.6\,K & 79.2 & 1.1\,K & 5.8\,K & 11.6\,K \\
      \cellcolor{red!5} AR-GCN$_{100}$ & 148.3 & 4.1\,K & 21.6\,K & 43.5\,K & 152.7 & 4.1\,K & 21.6\,K & 43.5\,K \\
      \bottomrule
      \toprule
      Task & \multicolumn{4}{c|}{\textbf{ATSP}} & \multicolumn{4}{c}{\textbf{ACVRP}} \\
      \cmidrule{2-9}
      Scale & 50 & 100 & 500 & 1K & 50 & 100 & 500 & 1K \\
      \midrule
      \cellcolor{red!5} MatNet & 0.6 & 1.4 & --- & --- & --- & --- & --- & --- \\
      \cellcolor{red!5} ICAM & 0.2 & 0.5 & 4.1 & 11.8 & --- & --- & --- & --- \\
      \cellcolor{red!5} GREAT & 4.6 & 18.5 & 463.2 & 1.9\,K & 4.8 & 18.8 & 465.3 & 1.9\,K \\
      \cellcolor{red!5} MatPOENet & 1.2 & 2.5 & 18.9 & 53.4 & --- & --- & --- & --- \\
      \cellcolor{red!5} GOAL & 32.7 & 232.6 & 26.3\,K & 207.6\,K & --- & --- & --- & --- \\
      \cellcolor{red!5} RADAR & 0.3 & 0.7 & 6.9 & 21.6 & 0.3 & 0.8 & 7.0 & 21.9 \\
      \cellcolor{red!5} RRNCO & 2.3 & 8.8 & 208.0 & 826.1 & 2.4 & 9.0 & 208.9 & 828.1 \\
      \cellcolor{red!5} AR-GCN & 19.9 & 148.3 & 17.5\,K & 138.7\,K & 21.1 & 152.7 & 17.6\,K & 139.1\,K \\
      \bottomrule
    \end{tabular}%
  }
\end{table}

\section{Complete Results on TSPLIB and CVRPLIB}
\label{app:benchmark_results}
The complete results on TSPLIB and CVRPLIB are reported in \cref{tab:app_stsp_benchmark_1,tab:app_stsp_benchmark_2,tab:app_atsp_benchmark,tab:app_scvrp_xl_1,tab:app_scvrp_xl_2,tab:app_scvrp_x_1,tab:app_scvrp_x_2}, where the per-instance optimality gaps (\%) of all neural methods are listed in detail. Overall, AR-GCN excels on STSPs and ATSPs, while remaining highly competitive on SCVRPs, where further improvements are still possible. Moreover, GOAL~\citep{GOAL} delivers more consistent and generally better results on SCVRPs, but requires over 3 times as many parameters as AR-GCN and higher GPU memory demands.

\section{Limitations and Future Work}
\label{app:limitations}
The current Min-Max Clamp still requires further validation and improvement of its robustness across a broader range of AVRP distributions, particularly those with pronounced outliers. In future work, it is also necessary to investigate low-loss graph sparsification strategies for large-scale AVRPs to reduce the computational cost. Moreover, AR-GCN is expected to be extended to a wider spectrum of combinatorial optimization problems, such as Open Vehicle Routing Problems (OVRP), Job Shop Scheduling Problems (JSSP), and Maximum Independent Set Problems (MIS). Furthermore, hybrid architectures that combine Gating Mechanism with Attention Mechanism are promising, as they can leverage the complementary strengths of both paradigms to achieve more efficient performance.

\begin{table}[p]
  \centering
  \setlength\tabcolsep{8pt}
  \caption{Optimality gaps (\%) for each ATSP instance in TSPLIB. (ERR indicates runtime errors.)}
  \label{tab:app_atsp_benchmark}
  \resizebox{\linewidth}{!}{
    \begin{tabular}{@{}l|ccccccc@{}}
      \toprule
      Instance & \cellcolor{red!5} ICAM & \cellcolor{red!5} GREAT & \cellcolor{red!5} MatPOENet & \cellcolor{red!5} GOAL & \cellcolor{red!5} RADAR & \cellcolor{red!5} RRNCO & \cellcolor{red!5} AR-GCN \\
      \midrule
      br17 & ERR & \textbf{0.00} & 12.82 & 120.51 & \underline{2.56} & \textbf{0.00} & \textbf{0.00} \\
      ftv33 & ERR & \underline{12.36} & 32.12 & 13.30 & 18.66 & 12.60 & \textbf{3.34} \\
      ftv35 & ERR & 8.55 & 32.45 & \underline{3.46} & 31.43 & 15.82 & \textbf{0.00} \\
      ftv38 & ERR & 12.55 & 36.99 & \underline{5.69} & 16.01 & 11.24 & \textbf{0.00} \\
      p43 & ERR & \underline{2.62} & 10.48 & 20.28 & 8.24 & 12.08 & \textbf{1.05} \\
      ftv44 & ERR & 6.63 & 38.62 & \underline{5.95} & 18.97 & 28.27 & \textbf{2.73} \\
      ftv47 & ERR & 12.50 & 48.14 & 5.74 & \textbf{1.24} & 13.12 & \underline{2.98} \\
      ry48p & ERR & \underline{10.75} & 24.95 & 10.98 & 60.46 & 12.50 & \textbf{6.30} \\
      ft53 & 37.68 & \underline{10.59} & 68.23 & 21.49 & 55.35 & 37.54 & \textbf{4.87} \\
      ftv55 & 55.22 & \underline{12.94} & 49.13 & 13.25 & 15.17 & 17.91 & \textbf{2.11} \\
      ftv64 & 67.92 & 19.25 & 51.33 & 6.53 & \underline{2.07} & 25.01 & \textbf{0.76} \\
      ft70 & 43.86 & \underline{3.33} & 45.86 & 5.11 & 4.63 & 11.78 & \textbf{2.17} \\
      ftv70 & 61.23 & 11.69 & 53.95 & 5.85 & \underline{4.92} & 20.56 & \textbf{4.00} \\
      ftv90 & 38.32 & 36.23 & 62.19 & \underline{10.58} & 34.58 & 42.88 & \textbf{6.27} \\
      kro124p & 47.64 & 19.95 & 25.33 & \underline{12.80} & 62.69 & 15.52 & \textbf{8.70} \\
      ftv100 & 40.94 & 40.49 & 64.88 & \underline{9.23} & 43.01 & 49.50 & \textbf{4.47} \\
      ftv110 & 50.36 & 37.69 & 70.94 & \underline{10.42} & 42.75 & 45.81 & \textbf{3.78} \\
      ftv120 & 50.55 & 41.18 & 80.10 & \underline{11.96} & 35.04 & 48.52 & \textbf{8.86} \\
      ftv130 & 44.00 & 34.16 & 68.53 & \textbf{4.81} & 45.99 & 37.71 & \underline{8.89} \\
      ftv140 & 60.17 & 39.46 & 74.46 & \textbf{5.91} & 50.04 & 54.92 & \underline{6.78} \\
      ftv150 & 59.94 & 32.59 & 74.22 & \underline{9.35} & 60.09 & 61.24 & \textbf{5.48} \\
      ftv160 & 67.31 & 34.10 & 77.00 & \underline{15.24} & 69.88 & 56.95 & \textbf{6.78} \\
      ftv170 & 61.89 & 49.15 & 98.69 & \textbf{4.17} & 56.04 & 75.43 & \underline{12.96} \\
      rbg323 & 113.05 & 346.68 & 68.55 & 82.96 & 77.00 & \underline{28.28} & \textbf{14.03} \\
      rbg358 & 113.84 & 506.10 & 84.01 & 168.53 & 72.48 & \textbf{45.06} & \underline{52.54} \\
      rbg403 & 40.37 & 217.65 & 83.65 & 59.88 & 64.18 & \underline{34.65} & \textbf{24.83} \\
      rbg443 & 41.43 & 216.18 & 85.44 & 39.67 & 78.01 & \underline{38.60} & \textbf{24.56} \\
      \bottomrule
    \end{tabular}
  }
\end{table}
\clearpage

\begin{table}[p]
  \centering
  \captionsetup{font=small}
  \caption{Optimality gaps (\%) for each STSP instance in TSPLIB. (OOM indicates out-of-memory issues.)}
  \label{tab:app_stsp_benchmark_1}
  \resizebox{\linewidth}{!}{
    \begin{tabular}{@{}l|cccccccccc@{}}
      \toprule
      Instance & \cellcolor{green!7} POMO & \cellcolor{green!7} Omni-VRP & \cellcolor{green!7} LEHD & \cellcolor{green!7} ELG & \cellcolor{green!7} INViT & \cellcolor{green!7} SIGD & \cellcolor{red!5} ICAM & \cellcolor{red!5} GREAT & \cellcolor{red!5} AR-GCN$_{50}$ & \cellcolor{red!5} AR-GCN$_{100}$ \\
      \midrule
      eil51 & 1.40 & 1.74 & 1.64 & \underline{0.47} & 3.52 & 0.67 & 1.51 & 4.87 & \textbf{0.00} & \textbf{0.00} \\
      berlin52 & 0.04 & 7.75 & 0.03 & \underline{0.01} & 2.32 & 0.03 & 7.64 & 10.03 & \textbf{0.00} & \textbf{0.00} \\
      st70 & 0.33 & 2.63 & 0.33 & \underline{0.15} & 2.96 & 0.31 & 0.51 & 2.92 & 0.59 & \textbf{0.00} \\
      eil76 & \underline{1.24} & 6.32 & 2.54 & 1.49 & 4.65 & \underline{1.24} & 1.90 & 4.82 & \textbf{0.37} & \textbf{0.37} \\
      pr76 & 0.22 & 2.14 & 0.22 & 0.83 & 1.43 & \textbf{0.00} & 3.46 & 2.34 & 0.82 & \underline{0.21} \\
      rat99 & 6.45 & 2.65 & 1.10 & 5.04 & 2.56 & \underline{0.68} & 15.97 & 13.65 & \textbf{0.17} & \textbf{0.17} \\
      kroA100 & 1.52 & 1.11 & 0.12 & 1.99 & 1.26 & \underline{0.02} & 4.66 & 6.21 & \textbf{0.00} & \textbf{0.00} \\
      kroB100 & 1.10 & 4.03 & 0.26 & 2.13 & 2.28 & \underline{0.01} & 5.89 & 6.83 & 0.23 & \textbf{0.00} \\
      kroC100 & 1.49 & 1.32 & 0.32 & 0.10 & 1.26 & \textbf{0.01} & 2.45 & 11.26 & \underline{0.02} & \underline{0.02} \\
      kroD100 & 3.79 & 3.32 & \underline{0.38} & 2.93 & 2.90 & \textbf{0.00} & 4.12 & 9.97 & \textbf{0.00} & \underline{0.38} \\
      kroE100 & 2.12 & 2.32 & 0.43 & 2.01 & 2.28 & \textbf{0.05} & 1.99 & 4.62 & 0.17 & \underline{0.15} \\
      rd100 & \underline{0.01} & 1.36 & \underline{0.01} & 0.58 & 2.93 & \textbf{0.00} & 0.14 & 3.81 & \textbf{0.00} & \textbf{0.00} \\
      eil101 & 2.06 & 3.70 & 2.31 & \underline{1.43} & 4.61 & 1.78 & 2.67 & 6.06 & \textbf{0.00} & \textbf{0.00} \\
      lin105 & 2.57 & 6.42 & 0.34 & 0.58 & 3.00 & \underline{0.03} & 9.59 & 8.52 & \textbf{0.00} & \textbf{0.00} \\
      pr107 & 3.90 & \underline{1.14} & 11.82 & 3.32 & \textbf{0.90} & 14.24 & 3.92 & 8.60 & 1.18 & 11.27 \\
      pr124 & 0.97 & 1.55 & 1.11 & \underline{0.75} & 2.35 & 1.42 & 1.54 & 2.61 & 0.86 & \textbf{0.50} \\
      bier127 & 10.22 & 5.59 & 5.63 & 8.86 & 12.46 & \textbf{0.20} & 8.40 & 14.63 & 1.65 & \underline{0.41} \\
      ch130 & 0.85 & 3.94 & 0.55 & 1.44 & 2.93 & \textbf{0.25} & \underline{0.48} & 5.27 & 0.51 & 0.54 \\
      pr136 & 1.01 & 1.59 & 0.45 & 1.59 & 2.96 & \textbf{0.00} & 0.69 & 23.37 & 0.43 & \underline{0.23} \\
      pr144 & 0.85 & 2.21 & 3.59 & 0.94 & 3.88 & \textbf{0.03} & \underline{0.75} & 4.07 & 4.36 & 1.07 \\
      ch150 & 0.73 & 1.54 & 0.58 & 1.32 & 2.82 & \underline{0.29} & 0.44 & 5.05 & \textbf{0.00} & 0.43 \\
      kroA150 & 1.72 & 2.78 & 1.40 & 2.73 & 4.00 & \textbf{0.00} & 4.02 & 8.31 & \underline{0.54} & \textbf{0.00} \\
      kroB150 & 3.06 & 2.12 & 0.76 & 1.84 & 4.58 & \textbf{0.00} & 2.82 & 12.02 & 0.15 & \underline{0.01} \\
      pr152 & 2.67 & \underline{1.58} & 12.14 & \textbf{1.18} & 7.72 & 8.89 & 5.21 & 13.59 & 8.31 & 9.66 \\
      u159 & 1.75 & 1.34 & 1.45 & 1.55 & \underline{0.85} & \textbf{0.00} & 1.53 & 6.97 & \textbf{0.00} & \textbf{0.00} \\
      rat195 & 13.46 & 7.33 & 1.42 & 4.00 & 3.57 & \textbf{0.70} & 11.38 & 12.01 & 2.80 & \underline{0.77} \\
      d198 & 40.38 & \underline{5.86} & 9.23 & 9.84 & 15.14 & 8.65 & 24.55 & 39.58 & 6.57 & \textbf{2.00} \\
      kroA200 & 3.17 & 2.46 & 0.64 & 2.76 & 2.88 & \underline{0.49} & 4.77 & 9.09 & 1.38 & \textbf{0.22} \\
      kroB200 & 4.97 & 3.63 & \underline{0.16} & 3.60 & 3.42 & \textbf{0.08} & 4.81 & 11.64 & 0.23 & 0.21 \\
      ts225 & 10.01 & 2.77 & \textbf{0.28} & 1.35 & 3.56 & \underline{0.36} & 5.34 & 23.44 & 2.20 & 2.72 \\
      tsp225 & 8.83 & 5.31 & 0.67 & 5.41 & 2.45 & \textbf{0.13} & 4.35 & 10.21 & \underline{0.54} & 0.61 \\
      pr226 & 3.93 & 2.35 & \underline{0.87} & 2.04 & 6.82 & \textbf{0.39} & 1.69 & 7.80 & 10.18 & 0.96 \\
      gil262 & 4.53 & 3.93 & 1.60 & 3.28 & 3.70 & \textbf{0.51} & 0.80 & 13.26 & 1.05 & \underline{0.67} \\
      pr264 & 17.55 & 3.56 & 5.17 & 3.85 & 6.51 & \underline{3.08} & 4.63 & 17.99 & \textbf{0.67} & 3.72 \\
      a280 & 14.41 & 6.92 & 3.02 & 7.02 & 7.13 & \underline{1.14} & 7.37 & 19.92 & 2.64 & \textbf{0.54} \\
      pr299 & 15.09 & 5.59 & 2.91 & 5.88 & 6.65 & \textbf{0.47} & 13.97 & 29.18 & 2.95 & \underline{1.18} \\
      lin318 & 11.09 & 4.84 & 1.41 & 6.06 & 5.64 & \textbf{0.11} & 2.37 & 13.34 & \underline{1.19} & 1.53 \\
      rd400 & 16.22 & 6.56 & 1.00 & 8.97 & 4.78 & \textbf{0.46} & 1.04 & 16.79 & 1.55 & \underline{0.80} \\
      fl417 & 17.38 & 9.23 & \textbf{4.78} & \underline{6.97} & 11.66 & 43.46 & 28.25 & 17.44 & 12.12 & 14.60 \\
      pr439 & 26.77 & 7.52 & 3.37 & 7.63 & 11.69 & \textbf{1.21} & 6.55 & 24.57 & \underline{1.73} & 4.57 \\
      pcb442 & 19.32 & 9.72 & 3.11 & 10.72 & 3.03 & \textbf{0.36} & 3.09 & 17.44 & 3.92 & \underline{2.70} \\
      d493 & 51.10 & 12.02 & 9.49 & 30.01 & \underline{4.50} & \textbf{4.18} & 19.86 & 33.82 & 6.26 & 4.89 \\
      u574 & 31.60 & 11.80 & \underline{2.73} & 13.39 & 8.81 & \textbf{0.86} & 10.97 & 23.46 & 2.77 & 2.91 \\
      rat575 & 25.66 & 15.05 & 3.02 & 11.09 & 5.73 & \textbf{1.19} & 13.90 & 25.22 & \underline{2.07} & 2.50 \\
      p654 & 28.87 & 14.04 & 10.24 & 10.47 & 13.98 & \textbf{7.02} & 28.96 & 22.22 & 13.78 & \underline{7.67} \\
      d657 & 33.72 & 13.33 & 8.05 & 14.64 & 10.79 & \textbf{1.98} & 13.62 & 22.50 & 7.32 & \underline{3.50} \\
      u724 & 27.91 & 15.43 & 3.27 & 12.90 & 5.97 & \textbf{0.94} & 13.09 & 27.03 & 2.95 & \underline{1.31} \\
      rat783 & 33.07 & 20.35 & 4.27 & 14.08 & 5.60 & \underline{1.72} & 15.57 & 25.05 & \textbf{1.65} & 3.71 \\
      pr1002 & 40.47 & 19.79 & 4.44 & 12.95 & 10.37 & \textbf{2.52} & 12.37 & 28.08 & \underline{4.42} & 6.96 \\
      u1060 & 47.00 & 27.49 & 8.92 & 15.13 & 8.84 & \textbf{4.35} & 20.11 & 38.53 & 8.86 & \underline{4.81} \\
      vm1084 & 41.97 & 22.64 & 5.98 & 16.90 & 7.16 & 7.00 & 14.58 & 35.67 & \underline{3.42} & \textbf{1.96} \\
      pcb1173 & 45.12 & 28.43 & 6.34 & 18.57 & 7.21 & \textbf{2.84} & 15.02 & 25.62 & 3.82 & \underline{3.69} \\
      d1291 & 66.76 & 33.35 & 14.13 & 12.69 & 12.33 & \textbf{7.11} & 13.22 & 41.83 & 11.05 & \underline{8.83} \\
      rl1304 & 56.18 & 31.22 & 7.75 & 19.04 & 9.02 & \underline{5.51} & 14.96 & 37.83 & 5.81 & \textbf{2.93} \\
      rl1323 & 62.81 & 31.48 & 9.26 & 15.16 & 9.52 & \textbf{3.69} & 12.65 & 37.11 & 10.26 & \underline{4.59} \\
      nrw1379 & 38.61 & 24.78 & 9.91 & 13.71 & 6.27 & \textbf{2.65} & 12.76 & 29.23 & \underline{2.68} & 5.30 \\
      fl1400 & 43.33 & 22.73 & 18.80 & 15.76 & \textbf{9.55} & 44.43 & 23.23 & 35.27 & 10.52 & \underline{9.86} \\
      u1432 & 33.52 & 22.25 & 3.34 & 11.63 & 3.78 & \textbf{1.32} & 11.84 & 26.53 & \underline{1.81} & 3.03 \\
      fl1577 & 61.80 & 33.70 & 17.62 & 15.53 & 10.27 & 27.51 & 20.91 & 34.34 & \underline{9.41} & \textbf{6.89} \\
      d1655 & 60.94 & 34.55 & 13.89 & 15.78 & 13.04 & 13.11 & 15.35 & 37.43 & \textbf{5.66} & \underline{8.09} \\
      vm1748 & 58.72 & 30.47 & 14.81 & 20.85 & 9.35 & 5.89 & 16.95 & 35.67 & \underline{4.37} & \textbf{3.59} \\
      u1817 & 61.02 & 40.73 & 10.28 & 14.91 & 8.68 & \textbf{5.96} & 13.96 & 46.44 & 8.98 & \underline{6.40} \\
      rl1889 & 62.39 & 39.68 & 10.64 & 15.54 & 9.89 & 8.57 & 13.53 & 44.36 & \underline{7.94} & \textbf{5.38} \\
      d2103 & 65.10 & 36.20 & 14.57 & 11.34 & 9.97 & 12.72 & 12.90 & 31.48 & \underline{6.05} & \textbf{4.08} \\
      u2152 & 62.65 & 42.13 & 11.61 & 17.70 & 7.63 & 6.85 & 16.38 & 51.27 & \textbf{4.86} & \underline{6.21} \\
      u2319 & 23.84 & 19.66 & 2.53 & 5.28 & 0.98 & 0.70 & 6.83 & OOM & \textbf{0.22} & \underline{0.32} \\
      pr2392 & 59.29 & 41.20 & 10.98 & 21.53 & 8.86 & \textbf{5.53} & 14.57 & OOM & 8.06 & \underline{6.70} \\
      pcb3038 & OOM & 40.80 & 13.04 & OOM & 7.02 & 7.52 & 17.31 & OOM & \textbf{5.83} & \underline{6.20} \\
      fl3795 & OOM & 54.40 & 13.55 & OOM & 10.75 & 61.41 & 22.09 & OOM & \textbf{7.03} & \underline{10.34} \\
      fnl4461 & OOM & 45.15 & 18.79 & OOM & 6.93 & 19.13 & 18.44 & OOM & \textbf{4.62} & \underline{5.22} \\
      rl5915 & OOM & OOM & 22.34 & OOM & 10.09 & 33.78 & 20.21 & OOM & \textbf{7.74} & \underline{8.53} \\
      rl5934 & OOM & OOM & 35.47 & OOM & 11.14 & 46.57 & 19.45 & OOM & \underline{9.38} & \textbf{8.54} \\
      \bottomrule
    \end{tabular}
  }
\end{table}
\clearpage

\begin{table}[p]
  \centering
  \captionsetup{font=small}
  \caption{Optimality gaps (\%) for each STSP instance in TSPLIB (continued from \cref{tab:app_stsp_benchmark_1}).}
  \label{tab:app_stsp_benchmark_2}
  \resizebox{\linewidth}{!}{
    \begin{tabular}{@{}l|cccccccccc@{}}
      \toprule
      Instance & \cellcolor{green!7} POMO & \cellcolor{green!7} Omni-VRP & \cellcolor{green!7} LEHD & \cellcolor{green!7} ELG & \cellcolor{green!7} INViT & \cellcolor{green!7} SIGD & \cellcolor{red!5} ICAM & \cellcolor{red!5} GREAT & \cellcolor{red!5} AR-GCN$_{50}$ & \cellcolor{red!5} AR-GCN$_{100}$ \\
      \midrule
      rl11849 & OOM & OOM & 41.69 & OOM & 9.69 & OOM & 21.38 & OOM & \textbf{7.89} & \underline{8.31} \\
      usa13509 & OOM & OOM & 55.80 & OOM & \underline{10.32} & OOM & OOM & OOM & \textbf{8.91} & \underline{10.32} \\
      brd14051 & OOM & OOM & OOM & OOM & 8.60 & OOM & OOM & OOM & \underline{6.81} & \textbf{6.76} \\
      d15112 & OOM & OOM & OOM & OOM & 7.84 & OOM & OOM & OOM & \textbf{5.29} & \underline{6.74} \\
      d18512 & OOM & OOM & OOM & OOM & 7.87 & OOM & OOM & OOM & \textbf{5.22} & \underline{7.57} \\
      \bottomrule
    \end{tabular}
  }
\end{table}

\begin{table}[p]
  \centering
  \captionsetup{font=small}
  \caption{Optimality gaps (\%) for each SCVRP instance in Set X of CVRPLIB.}
  \label{tab:app_scvrp_x_1}
  \resizebox{\linewidth}{!}{
    \begin{tabular}{@{}l|ccccccccccc@{}}
      \toprule
      Instance & \cellcolor{green!7} POMO & \cellcolor{green!7} Omni-VRP & \cellcolor{green!7} LEHD & \cellcolor{green!7} ELG & \cellcolor{green!7} INViT & \cellcolor{green!7} SIGD & \cellcolor{red!5} ICAM & \cellcolor{red!5} GREAT & \cellcolor{red!5} GOAL & \cellcolor{red!5} AR-GCN$_{50}$ & \cellcolor{red!5} AR-GCN$_{100}$ \\
      \midrule
      X-n101-k25 & 6.64 & 8.48 & 13.97 & 6.84 & 6.49 & 13.08 & 7.35 & 8.19 & 11.88 & \textbf{5.86} & \underline{6.25} \\
      X-n106-k14 & 3.07 & 3.68 & 3.75 & 4.62 & 5.01 & \underline{1.90} & 4.17 & 3.30 & \textbf{1.51} & 3.58 & 3.68 \\
      X-n110-k13 & 3.25 & 5.43 & 1.88 & 5.28 & 5.53 & \underline{1.49} & 2.11 & 5.83 & \textbf{1.39} & 3.02 & 2.08 \\
      X-n115-k10 & 15.69 & 12.22 & 9.43 & 10.43 & 8.90 & 24.68 & 9.37 & \textbf{6.06} & 12.12 & 6.65 & \underline{6.28} \\
      X-n120-k6 & 15.34 & 10.94 & 3.89 & 7.93 & 7.62 & \textbf{1.48} & 3.75 & 7.74 & \underline{1.58} & 2.44 & 2.30 \\
      X-n125-k30 & \textbf{5.19} & 8.41 & 17.88 & 7.89 & 8.42 & 44.40 & \underline{6.89} & \textbf{5.19} & 7.72 & 9.97 & 11.66 \\
      X-n129-k18 & 3.51 & 4.66 & 4.01 & 3.49 & 7.63 & 3.63 & \underline{1.87} & 4.39 & \textbf{1.63} & 4.63 & 3.72 \\
      X-n134-k13 & 5.55 & 6.49 & 8.94 & 7.55 & 4.39 & 5.09 & 10.25 & 8.98 & \textbf{3.54} & \underline{4.16} & 4.17 \\
      X-n139-k10 & 6.39 & 3.58 & 3.08 & 5.87 & 4.36 & \underline{2.29} & 3.87 & 11.98 & \textbf{1.64} & 4.41 & 3.75 \\
      X-n143-k7 & 6.47 & 8.18 & 14.00 & 8.46 & 8.33 & 4.69 & \underline{3.92} & 8.77 & \textbf{3.46} & 7.06 & 3.94 \\
      X-n148-k46 & 11.32 & 8.88 & 38.98 & \textbf{5.08} & 11.69 & 59.15 & \underline{6.32} & 45.68 & 11.09 & 11.86 & 6.46 \\
      X-n153-k22 & 16.40 & \textbf{10.72} & 28.93 & 13.26 & 13.58 & 146.50 & 13.68 & 17.67 & 16.38 & \underline{12.43} & 19.21 \\
      X-n157-k13 & 9.46 & \underline{2.17} & 4.72 & 6.59 & 12.79 & 3.90 & 9.29 & 4.61 & 7.47 & \textbf{1.89} & 4.60 \\
      X-n162-k11 & 7.99 & 6.77 & 3.47 & 4.64 & 4.75 & 3.28 & 5.03 & 7.95 & \underline{2.67} & \textbf{2.17} & 2.84 \\
      X-n167-k10 & 5.45 & 6.66 & 5.03 & 5.24 & 6.47 & \underline{2.53} & 3.72 & 4.74 & \textbf{1.16} & 2.94 & 4.37 \\
      X-n172-k51 & 14.56 & 10.41 & 33.28 & 7.87 & \underline{7.78} & 89.78 & \textbf{5.46} & 116.95 & 8.27 & 9.24 & 9.08 \\
      X-n176-k26 & 15.40 & 10.90 & 27.00 & 11.89 & 13.24 & 100.82 & 13.16 & \underline{8.86} & 17.13 & 9.87 & \textbf{7.10} \\
      X-n181-k23 & 6.02 & 2.52 & 1.43 & 3.32 & 14.92 & 1.38 & 3.54 & 2.92 & \textbf{0.98} & 1.27 & \underline{1.19} \\
      X-n186-k15 & 8.91 & 4.24 & 3.64 & 3.78 & 7.49 & \underline{1.89} & 3.84 & 7.93 & \textbf{1.55} & 3.57 & 6.50 \\
      X-n190-k8 & 9.69 & 5.61 & 5.41 & 9.74 & 7.47 & \textbf{1.97} & 5.14 & 10.07 & 5.26 & 5.64 & \underline{4.72} \\
      X-n195-k51 & 16.07 & 11.70 & 15.47 & 7.65 & 8.99 & 59.32 & \textbf{6.19} & 18.93 & 9.37 & 8.23 & \underline{6.34} \\
      X-n200-k36 & 6.62 & 6.30 & 10.25 & 7.90 & 5.36 & 7.51 & \textbf{4.76} & 5.34 & \underline{5.15} & 5.17 & 6.83 \\
      X-n204-k19 & 9.44 & 4.20 & 2.68 & 5.39 & 10.32 & \textbf{2.06} & 3.74 & 6.29 & \underline{2.13} & 5.11 & 5.42 \\
      X-n209-k16 & 7.48 & 4.21 & 3.88 & 4.57 & 7.42 & 3.88 & \underline{2.32} & 6.74 & \textbf{1.71} & 2.60 & 2.97 \\
      X-n214-k11 & 11.60 & 5.22 & 7.21 & 6.13 & 12.45 & \textbf{2.50} & 4.39 & 11.88 & \underline{2.64} & 5.33 & 4.71 \\
      X-n219-k73 & 5.41 & \underline{2.54} & 15.51 & 3.11 & 47.64 & 12.19 & \textbf{1.18} & 50.54 & \textbf{1.18} & 3.22 & 16.55 \\
      X-n223-k34 & 10.02 & 6.28 & 5.80 & 5.20 & 9.33 & 5.33 & \textbf{3.35} & 5.21 & 4.94 & \underline{4.67} & 5.27 \\
      X-n228-k23 & 16.84 & 9.93 & 14.40 & 13.46 & 14.62 & 154.00 & 9.95 & \underline{9.92} & \textbf{7.23} & 11.95 & 12.19 \\
      X-n233-k16 & 10.33 & 7.26 & 5.63 & 8.42 & 11.95 & 5.00 & \textbf{3.74} & 9.99 & \underline{4.00} & 6.49 & 5.27 \\
      X-n237-k14 & 19.01 & 4.62 & 4.05 & 5.89 & 10.68 & 4.13 & 5.73 & 7.58 & \textbf{1.56} & 3.51 & \underline{3.31} \\
      X-n242-k48 & 9.33 & 5.90 & 6.02 & \underline{3.99} & 10.45 & 7.01 & 4.19 & \textbf{3.15} & 6.81 & 4.20 & 6.12 \\
      X-n247-k50 & 15.17 & \underline{11.80} & 44.92 & \textbf{11.13} & 14.29 & 92.50 & 14.04 & 65.47 & 16.98 & 13.96 & 14.10 \\
      X-n251-k28 & 8.83 & 3.80 & \underline{2.37} & 5.44 & 8.27 & 4.51 & 2.83 & 6.29 & 2.68 & \textbf{1.88} & 2.46 \\
      X-n256-k16 & 20.36 & 5.64 & 7.29 & 6.35 & 7.52 & 4.65 & 6.77 & 9.55 & \textbf{1.55} & 3.90 & \underline{3.22} \\
      X-n261-k13 & 11.17 & 5.22 & 8.82 & 6.65 & 7.77 & 3.89 & \underline{3.10} & 10.62 & \textbf{1.89} & 4.62 & 5.92 \\
      X-n266-k58 & 13.67 & 8.42 & 6.38 & 5.69 & 8.07 & 5.60 & 5.68 & \underline{5.20} & 5.23 & \textbf{4.69} & 5.25 \\
      X-n270-k35 & 18.88 & 7.52 & 6.54 & 5.03 & 8.16 & 4.06 & \underline{4.05} & 6.06 & 5.59 & 5.55 & \textbf{3.86} \\
      X-n275-k28 & 16.31 & 5.74 & 6.58 & 7.76 & 14.00 & \underline{2.60} & 4.59 & 6.41 & \textbf{1.17} & 3.82 & 4.22 \\
      X-n280-k17 & 14.14 & \underline{6.02} & 9.64 & 9.80 & 11.26 & 14.32 & \textbf{5.31} & 9.69 & 9.99 & 9.54 & 8.14 \\
      X-n284-k15 & 14.73 & 5.66 & \underline{4.99} & 8.32 & 9.60 & 5.64 & 7.24 & 12.31 & \textbf{3.54} & 6.46 & 6.34 \\
      X-n289-k60 & 12.52 & 7.25 & 9.90 & 6.51 & 7.97 & 12.68 & 5.34 & \underline{4.64} & 8.46 & \textbf{4.53} & 6.53 \\
      X-n294-k50 & 17.16 & 12.29 & 9.68 & 8.63 & 10.60 & 8.28 & \textbf{4.08} & \underline{6.32} & 7.18 & 6.91 & 7.06 \\
      X-n298-k31 & 15.81 & 8.13 & 7.65 & 8.69 & 10.37 & 4.48 & \underline{2.82} & 8.61 & \textbf{1.50} & 5.85 & 3.79 \\
      X-n303-k21 & 15.93 & 4.67 & \textbf{2.83} & 7.33 & 9.63 & 4.49 & 4.00 & 11.62 & \underline{3.82} & 4.59 & 4.59 \\
      X-n308-k13 & 18.98 & 10.11 & \textbf{4.49} & 10.90 & 12.33 & 7.81 & 7.20 & 12.92 & \underline{4.76} & 5.04 & 6.05 \\
      X-n313-k71 & 12.36 & 8.45 & 14.06 & 5.98 & 7.73 & 16.91 & \textbf{4.56} & \underline{5.69} & 7.34 & 6.34 & 8.02 \\
      X-n317-k53 & 21.99 & 3.47 & 3.88 & 6.96 & 21.53 & 3.13 & 2.62 & 3.53 & \underline{1.67} & \textbf{1.13} & 4.23 \\
      X-n322-k28 & 20.17 & 7.64 & 3.89 & 8.64 & 11.63 & 4.67 & \underline{3.73} & 12.20 & \textbf{2.81} & 4.16 & 4.21 \\
      X-n327-k20 & 21.21 & 6.96 & 10.74 & 8.07 & 8.99 & 4.48 & 5.52 & 11.25 & \textbf{2.32} & \underline{3.58} & 3.82 \\
      X-n331-k15 & 42.40 & 4.94 & 3.36 & 6.13 & 10.08 & \underline{2.05} & 2.43 & 12.00 & \textbf{1.49} & 5.24 & 4.34 \\
      X-n336-k84 & 13.03 & 7.26 & 18.78 & \underline{5.90} & 7.61 & 36.70 & 5.91 & \textbf{5.05} & 8.43 & 7.56 & 12.03 \\
      X-n344-k43 & 19.28 & 9.59 & 3.93 & 6.37 & 10.76 & 5.55 & \underline{3.78} & 7.27 & \textbf{3.30} & 3.85 & 5.11 \\
      X-n351-k40 & 23.30 & 8.75 & 7.48 & 8.26 & 10.18 & 7.62 & 9.76 & 8.80 & \textbf{3.63} & 4.53 & \underline{4.46} \\
      X-n359-k29 & 11.32 & 4.78 & 2.79 & 5.01 & 8.17 & 3.45 & \underline{1.90} & 8.58 & \textbf{1.72} & 3.76 & 3.86 \\
      X-n367-k17 & 22.68 & 6.98 & 9.44 & 9.26 & 9.08 & 14.26 & 11.29 & 13.82 & 7.85 & \textbf{6.04} & \underline{6.21} \\
      X-n376-k94 & 11.34 & 3.05 & 5.45 & 5.67 & 33.07 & 3.52 & \underline{1.25} & 2.75 & \textbf{1.16} & 1.82 & 23.86 \\
      X-n384-k52 & 18.51 & 8.23 & 7.79 & 6.33 & 6.40 & 4.66 & 3.64 & 6.90 & \textbf{3.53} & 6.02 & \underline{3.58} \\
      X-n393-k38 & 25.07 & 8.17 & 4.47 & 7.35 & 10.21 & 4.38 & \underline{3.39} & 10.42 & \textbf{1.90} & 5.56 & 5.64 \\
      X-n401-k29 & 11.94 & 4.54 & 5.55 & 4.87 & 7.09 & 5.19 & \textbf{3.00} & 8.48 & \underline{3.93} & 6.14 & 4.58 \\
      X-n411-k19 & 38.76 & 12.31 & 13.49 & 14.46 & 15.72 & 20.65 & 12.66 & 23.60 & \underline{9.23} & \textbf{7.77} & 11.55 \\
      X-n420-k130 & 20.84 & 11.45 & 61.64 & \underline{7.69} & 15.65 & 57.73 & \textbf{5.30} & 110.80 & 10.61 & 11.49 & 10.33 \\
      X-n429-k61 & 28.79 & 10.21 & 6.25 & 7.89 & 7.66 & \textbf{3.78} & \underline{4.08} & 6.99 & 4.31 & 5.55 & 4.40 \\
      X-n439-k37 & 33.91 & 7.70 & 2.00 & 6.05 & 16.94 & 4.83 & 8.66 & 10.77 & \textbf{1.44} & 2.76 & \underline{1.52} \\
      X-n449-k29 & 27.68 & 6.19 & 7.18 & 8.09 & 8.50 & 4.19 & \textbf{3.20} & 10.69 & \underline{3.32} & 5.43 & 4.86 \\
      X-n459-k26 & 40.93 & 7.33 & 8.66 & 11.59 & 12.46 & 6.30 & 7.10 & 20.22 & \textbf{2.93} & 6.41 & \underline{5.69} \\
      X-n469-k138 & 15.27 & 8.75 & 28.32 & 8.07 & \underline{6.89} & 15.17 & 6.91 & 7.26 & \textbf{5.87} & 7.35 & 9.88 \\
      X-n480-k70 & 19.61 & 7.60 & \underline{3.06} & 7.11 & 7.90 & 6.71 & 3.90 & 7.45 & \textbf{2.46} & 4.05 & 4.11 \\
      X-n491-k59 & 27.15 & 8.85 & 5.07 & 7.29 & 7.73 & 6.49 & \textbf{3.22} & 8.35 & 6.28 & \underline{4.93} & 5.04 \\
      X-n502-k39 & 30.26 & 3.13 & 3.31 & 7.62 & 11.67 & 2.34 & 3.75 & 5.07 & \textbf{1.42} & \underline{1.44} & 1.53 \\
      X-n513-k21 & 52.81 & 11.14 & 4.97 & 11.69 & 13.88 & \underline{4.85} & 5.53 & 24.99 & \textbf{4.66} & 6.07 & 5.65 \\

      \bottomrule
    \end{tabular}
  }
\end{table}
\clearpage

\begin{table}[p]
  \centering
  \captionsetup{font=small}
  \caption{Optimality gaps (\%) for each SCVRP instance in Set X of CVRPLIB (continued from \cref{tab:app_scvrp_x_1}).}
  \label{tab:app_scvrp_x_2}
  \resizebox{\linewidth}{!}{
    \begin{tabular}{@{}l|ccccccccccc@{}}
      \toprule
      Instance & \cellcolor{green!7} POMO & \cellcolor{green!7} Omni-VRP & \cellcolor{green!7} LEHD & \cellcolor{green!7} ELG & \cellcolor{green!7} INViT & \cellcolor{green!7} SIGD & \cellcolor{red!5} ICAM & \cellcolor{red!5} GREAT & \cellcolor{red!5} GOAL & \cellcolor{red!5} AR-GCN$_{50}$ & \cellcolor{red!5} AR-GCN$_{100}$ \\
      \midrule
      X-n524-k153 & 19.87 & 13.54 & 78.66 & \underline{13.40} & 13.43 & 83.89 & \textbf{11.99} & 210.04 & 19.19 & 17.54 & 28.30 \\
      X-n536-k96 & 26.41 & 8.86 & 13.92 & 8.42 & 7.54 & 16.43 & 6.63 & 11.22 & \textbf{3.73} & \underline{6.45} & 7.58 \\
      X-n548-k50 & 12.52 & 5.12 & 3.32 & 5.35 & 13.92 & 1.63 & 2.01 & 9.12 & \textbf{0.78} & 2.11 & \underline{1.51} \\
      X-n561-k42 & 72.01 & 8.84 & 5.86 & 9.67 & 13.71 & 4.98 & \underline{3.53} & 14.24 & \textbf{3.03} & 5.37 & 4.71 \\
      X-n573-k30 & 24.57 & \underline{5.68} & 11.35 & 20.21 & 7.55 & 20.64 & 7.78 & 64.05 & 7.35 & 6.38 & \textbf{4.82} \\
      X-n586-k159 & 15.92 & 9.46 & 17.12 & 7.57 & 10.25 & 13.65 & \underline{5.94} & 7.68 & \textbf{5.43} & 6.05 & 8.72 \\
      X-n599-k92 & 31.57 & 8.95 & 8.92 & 7.00 & 6.66 & 5.09 & 4.93 & 7.81 & \textbf{4.35} & 5.70 & \underline{4.48} \\
      X-n613-k62 & 69.80 & 11.89 & 6.89 & 10.03 & 12.26 & 6.52 & \underline{4.11} & 15.07 & \textbf{3.67} & 6.82 & 5.31 \\
      X-n627-k43 & 32.94 & 6.79 & 5.49 & 9.93 & 7.87 & 6.13 & 7.00 & 11.11 & \textbf{2.88} & \underline{4.76} & 4.78 \\
      X-n641-k35 & 21.03 & 6.87 & 5.65 & 7.89 & 8.87 & 4.07 & 4.12 & 14.18 & \textbf{3.18} & 4.66 & \underline{3.94} \\
      X-n655-k131 & 26.84 & 3.81 & 5.24 & 5.77 & 26.04 & 3.62 & 3.02 & 7.95 & \textbf{1.01} & \underline{1.62} & 13.63 \\
      X-n670-k130 & 23.21 & \underline{15.26} & 98.95 & 17.31 & 15.91 & 106.28 & \textbf{12.43} & 228.12 & 21.53 & 19.64 & 26.98 \\
      X-n685-k75 & 78.75 & 10.71 & 8.34 & 9.73 & 11.28 & 8.14 & \textbf{4.30} & 14.34 & \underline{5.00} & 6.41 & 6.57 \\
      X-n701-k44 & 46.36 & 5.88 & 4.11 & 6.56 & 8.30 & 4.49 & \textbf{2.31} & 12.45 & \underline{2.83} & 3.07 & 3.17 \\
      X-n716-k35 & 22.91 & 6.55 & 8.80 & 10.33 & 8.48 & \underline{5.72} & 6.00 & 16.13 & \textbf{5.13} & 7.89 & 6.60 \\
      X-n733-k159 & 55.21 & 12.96 & 14.72 & 6.67 & 12.17 & 16.71 & \textbf{4.83} & 11.48 & 5.86 & \underline{5.40} & 7.65 \\
      X-n749-k98 & 42.09 & 9.69 & 8.97 & 8.06 & 7.94 & 8.27 & \underline{4.72} & 12.34 & \textbf{4.58} & 5.08 & 4.77 \\
      X-n766-k71 & 46.60 & 9.78 & 15.49 & 9.55 & 12.46 & 76.70 & \underline{7.73} & 14.49 & 13.05 & 9.18 & \textbf{7.12} \\
      X-n783-k48 & 106.25 & 9.23 & 5.64 & 9.60 & 8.73 & 5.53 & 3.74 & 18.09 & \textbf{2.58} & 4.81 & \underline{3.51} \\
      X-n801-k40 & 57.72 & 7.84 & \underline{3.48} & 8.94 & 12.76 & 4.64 & 5.09 & 14.24 & \textbf{1.45} & 3.71 & 4.67 \\
      X-n819-k171 & 55.20 & 9.81 & 12.22 & 8.76 & 7.77 & 12.22 & 6.22 & 9.92 & \textbf{5.20} & \underline{5.58} & 6.64 \\
      X-n837-k142 & 23.42 & 8.32 & 6.68 & 6.74 & 8.38 & 6.15 & 3.89 & 8.47 & \underline{3.31} & \textbf{3.25} & 4.20 \\
      X-n856-k95 & 89.05 & 9.61 & 2.97 & 8.83 & 17.35 & 3.65 & 5.15 & 13.86 & \textbf{1.53} & 2.72 & \underline{2.24} \\
      X-n876-k59 & 71.77 & 5.30 & 7.30 & 6.73 & 7.25 & 5.90 & 4.19 & 16.45 & \textbf{3.30} & 4.77 & \underline{3.76} \\
      X-n895-k37 & 53.37 & 10.68 & 8.70 & 12.84 & 9.15 & 6.18 & \underline{4.80} & 21.02 & \textbf{2.90} & 6.15 & 6.39 \\
      X-n916-k207 & 23.72 & 8.21 & 15.36 & 6.95 & 8.89 & 8.46 & 5.04 & 8.88 & \underline{4.54} & \textbf{4.21} & 5.64 \\
      X-n936-k151 & 65.86 & 20.56 & 139.42 & \underline{17.73} & 21.35 & 142.55 & \textbf{17.36} & 322.22 & 19.65 & 24.50 & 21.98 \\
      X-n957-k87 & 89.79 & 8.95 & 3.85 & 9.53 & 15.46 & 4.11 & 3.66 & 13.80 & \textbf{1.36} & 2.61 & \underline{2.51} \\
      X-n979-k58 & 60.42 & 6.50 & 19.79 & 6.33 & 7.72 & 6.63 & 4.90 & 14.37 & \textbf{3.51} & 5.40 & \underline{4.35} \\
      X-n1001-k43 & 26.72 & 11.08 & 7.57 & 9.87 & 10.03 & 6.63 & \textbf{3.49} & 20.23 & \underline{4.19} & 4.77 & 4.45 \\
      \bottomrule
    \end{tabular}
  }
\end{table}

\begin{table}[p]
  \centering
  \captionsetup{font=small}
  \caption{Optimality gaps (\%) for each SCVRP instance in Set XL of CVRPLIB.}
  \label{tab:app_scvrp_xl_1}
  \resizebox{\linewidth}{!}{
    \begin{tabular}{@{}l|ccccccccccc@{}}
      \toprule
      Instance & \cellcolor{green!7} POMO & \cellcolor{green!7} Omni-VRP & \cellcolor{green!7} LEHD & \cellcolor{green!7} ELG & \cellcolor{green!7} INViT & \cellcolor{green!7} SIGD & \cellcolor{red!5} ICAM & \cellcolor{red!5} GREAT & \cellcolor{red!5} GOAL & \cellcolor{red!5} AR-GCN$_{50}$ & \cellcolor{red!5} AR-GCN$_{100}$ \\
      \midrule
      XL-n1048-k237 & 29.77 & 12.94 & 72.75 & \underline{12.83} & 14.67 & 60.80 & \textbf{11.33} & 127.35 & 19.79 & 16.24 & 31.50 \\
      XL-n1094-k157 & 101.46 & 7.86 & 4.85 & 11.06 & 20.52 & 5.85 & 5.55 & 10.77 & \underline{1.46} & 2.06 & \textbf{1.38} \\
      XL-n1141-k112 & 146.50 & 14.36 & 7.57 & 11.04 & 9.00 & 6.58 & 4.65 & 17.16 & \textbf{2.89} & 4.96 & \underline{4.60} \\
      XL-n1188-k96 & 70.33 & 10.05 & 8.64 & 10.62 & 8.30 & 7.62 & \underline{4.03} & 34.54 & \textbf{3.39} & 7.25 & 4.80 \\
      XL-n1234-k55 & 47.88 & 10.95 & 6.06 & 10.03 & 10.11 & 5.56 & \underline{3.71} & 19.30 & \textbf{3.28} & 4.95 & 4.38 \\
      XL-n1281-k29 & 120.51 & 20.36 & 14.50 & 20.89 & 16.87 & 12.05 & 10.66 & 51.31 & \textbf{6.33} & \underline{7.71} & 8.07 \\
      XL-n1328-k19 & 144.87 & 25.71 & 13.71 & 21.21 & 17.02 & 12.98 & 12.51 & 48.77 & \textbf{9.06} & \underline{9.96} & 10.17 \\
      XL-n1374-k278 & 111.52 & 13.45 & 25.37 & 10.01 & 8.67 & 17.42 & \underline{6.82} & 14.47 & \textbf{5.41} & 7.50 & 9.61 \\
      XL-n1421-k232 & 19.61 & 5.77 & 42.35 & 6.77 & 6.01 & 10.38 & \textbf{3.45} & 95.72 & 7.11 & 5.96 & \underline{4.52} \\
      XL-n1468-k151 & 62.84 & 8.68 & 6.71 & 7.20 & 7.09 & 4.52 & \underline{3.57} & 19.26 & \textbf{3.31} & 3.97 & 3.58 \\
      XL-n1514-k106 & 322.28 & 14.53 & 7.76 & 13.04 & 12.10 & 8.45 & 5.89 & OOM & \textbf{2.82} & 4.98 & \underline{4.61} \\
      XL-n1561-k75 & 45.08 & 7.13 & 5.68 & 9.76 & 11.59 & 6.56 & 5.75 & OOM & \textbf{2.82} & 3.04 & \underline{2.95} \\
      XL-n1608-k39 & 689.30 & 29.63 & 12.30 & 30.54 & 18.48 & 16.89 & 12.20 & OOM & \textbf{5.97} & 10.18 & \underline{9.09} \\
      XL-n1654-k11 & 142.42 & 48.94 & 20.68 & 29.86 & 22.61 & 12.39 & 20.00 & OOM & \textbf{10.33} & 12.25 & \underline{11.95} \\
      XL-n1701-k562 & 21.02 & 11.74 & 96.71 & 12.08 & \textbf{8.91} & 20.99 & \underline{9.12} & OOM & 9.96 & 9.80 & 26.02 \\
      XL-n1748-k271 & 30.44 & 12.88 & 15.44 & 12.40 & 8.65 & 15.10 & 7.74 & OOM & \textbf{4.96} & \underline{7.09} & 8.89 \\
      XL-n1794-k163 & 164.59 & 15.53 & 4.85 & 11.88 & 16.70 & 4.63 & 5.47 & OOM & \textbf{1.24} & \underline{1.87} & 2.07 \\
      XL-n1841-k126 & 88.45 & 9.82 & 28.39 & 8.85 & 10.83 & 43.98 & \textbf{4.69} & OOM & 8.94 & 6.10 & \underline{5.77} \\
      XL-n1888-k82 & 186.71 & 12.29 & 6.67 & 9.75 & 9.24 & 6.76 & 4.86 & OOM & \textbf{2.59} & 4.57 & \underline{4.13} \\
      XL-n1934-k46 & 198.58 & 22.65 & 13.78 & 18.48 & 17.23 & 15.97 & 10.62 & OOM & \textbf{6.00} & 12.50 & \underline{9.56} \\
      XL-n1981-k13 & 260.08 & 52.06 & 22.23 & 27.27 & 28.71 & 17.97 & 24.08 & OOM & 17.64 & \textbf{13.67} & \underline{14.29} \\
      XL-n2028-k617 & 25.97 & 13.79 & 74.06 & 8.14 & 7.63 & 15.66 & \underline{7.27} & OOM & 7.74 & \textbf{6.91} & 21.04 \\
      XL-n2074-k264 & 44.78 & 8.38 & 13.51 & 6.91 & 6.43 & 7.16 & \textbf{3.29} & OOM & \underline{3.54} & 4.71 & 3.77 \\
      XL-n2121-k186 & 64.19 & 8.96 & 6.94 & 7.56 & 8.33 & 6.90 & 2.89 & OOM & \underline{2.77} & 2.97 & \textbf{2.31} \\
      XL-n2168-k138 & 502.31 & 18.68 & 8.39 & 15.87 & 13.27 & 9.96 & \underline{6.55} & OOM & \textbf{4.14} & 8.02 & 7.03 \\
      XL-n2214-k131 & 73.64 & 8.50 & 6.09 & 8.18 & 12.51 & 8.24 & 5.69 & OOM & 2.97 & \textbf{2.71} & \underline{2.91} \\
      XL-n2261-k54 & 62.35 & 18.13 & 8.41 & 13.51 & 13.48 & 11.25 & 6.43 & OOM & \underline{5.96} & 6.97 & \textbf{5.83} \\
      XL-n2307-k34 & 1255.44 & 49.68 & 13.42 & 34.46 & 25.63 & 17.81 & 14.91 & OOM & \textbf{11.94} & 13.39 & \underline{12.15} \\
      XL-n2354-k631 & 18.25 & 8.33 & 69.25 & 8.13 & 10.31 & 12.47 & \underline{6.08} & OOM & 6.97 & \textbf{4.14} & 17.17 \\
      XL-n2401-k408 & 119.66 & 11.78 & 24.06 & 9.45 & 7.76 & 11.93 & \underline{5.81} & OOM & \textbf{5.08} & 7.40 & 7.18 \\
      XL-n2447-k290 & 174.54 & 18.02 & 94.00 & 19.34 & 17.78 & 125.72 & \textbf{10.44} & OOM & 17.00 & 18.45 & \underline{15.53} \\
      XL-n2494-k194 & 23.14 & 5.05 & 16.39 & 13.86 & 5.95 & 6.31 & 4.42 & OOM & \textbf{3.36} & 6.98 & \underline{4.30} \\
      XL-n2541-k121 & 79.88 & 15.68 & 7.09 & 11.94 & 13.30 & 8.78 & 6.50 & OOM & \textbf{1.57} & 3.16 & \underline{2.98} \\
      XL-n2587-k66 & 840.90 & 33.58 & 11.78 & 21.16 & 22.11 & 14.18 & 13.46 & OOM & \textbf{6.34} & 9.37 & \underline{8.88} \\
      XL-n2634-k17 & 321.09 & 58.46 & 27.02 & 36.88 & 31.25 & 32.44 & 32.15 & OOM & 18.76 & \underline{18.29} & \textbf{15.61} \\
      XL-n2681-k540 & 27.23 & 7.88 & 76.54 & 6.38 & 5.53 & 11.50 & \textbf{2.90} & OOM & 6.69 & 6.00 & \underline{4.99} \\
      XL-n2727-k546 & 152.08 & 9.73 & 18.96 & 13.70 & 26.40 & 8.60 & 3.73 & OOM & \textbf{0.85} & \underline{1.60} & 16.54 \\
      XL-n2774-k286 & 36.52 & 8.32 & 18.82 & 7.85 & 6.46 & 5.09 & 4.03 & OOM & \underline{2.87} & 3.72 & \textbf{2.84} \\
      XL-n2821-k208 & 352.22 & 18.56 & 18.08 & 15.54 & 13.65 & 69.83 & \textbf{7.37} & OOM & 10.72 & 9.53 & \underline{8.23} \\
      XL-n2867-k120 & 50.67 & 13.60 & 11.45 & 10.99 & 11.12 & 8.22 & 7.41 & OOM & 4.41 & \underline{4.26} & \textbf{3.73} \\
      XL-n2914-k95 & 769.46 & 26.19 & 12.67 & 19.16 & 16.78 & 14.61 & 9.46 & OOM & \textbf{5.84} & 10.32 & \underline{8.97} \\
      XL-n2961-k55 & 66.00 & 25.57 & 11.86 & 17.85 & 14.80 & 11.26 & 9.14 & OOM & \textbf{7.00} & 9.58 & \underline{8.23} \\
      XL-n3007-k658 & 154.90 & 27.35 & 87.10 & 8.30 & 10.29 & 15.78 & \textbf{5.68} & OOM & 5.76 & \underline{5.70} & 7.05 \\
      XL-n3054-k461 & 57.38 & 8.25 & 10.43 & 5.71 & 6.07 & 4.97 & 4.79 & OOM & \textbf{3.28} & 4.27 & \underline{3.76} \\
      XL-n3101-k311 & 82.20 & 15.12 & 207.33 & 14.03 & 13.33 & 83.14 & \textbf{6.89} & OOM & 18.39 & 11.44 & \underline{8.30} \\
      XL-n3147-k232 & 321.54 & 16.30 & 8.20 & 10.06 & 9.08 & 7.85 & 4.43 & OOM & \textbf{2.83} & 3.32 & \underline{3.14} \\
      XL-n3194-k161 & 689.17 & 36.95 & 10.96 & 17.47 & 12.65 & 11.95 & 7.86 & OOM & \textbf{3.97} & 6.90 & \underline{6.44} \\

      \bottomrule
    \end{tabular}
  }
\end{table}
\clearpage

\begin{table}[p]
  \centering
  \captionsetup{font=small}
  \caption{Optimality gaps (\%) for each SCVRP instance in Set XL of CVRPLIB. (continued from \cref{tab:app_scvrp_xl_1}).}
  \label{tab:app_scvrp_xl_2}
  \resizebox{\linewidth}{!}{
    \begin{tabular}{@{}l|ccccccccccc@{}}
      \toprule
      Instance & \cellcolor{green!7} POMO & \cellcolor{green!7} Omni-VRP & \cellcolor{green!7} LEHD & \cellcolor{green!7} ELG & \cellcolor{green!7} INViT & \cellcolor{green!7} SIGD & \cellcolor{red!5} ICAM & \cellcolor{red!5} GREAT & \cellcolor{red!5} GOAL & \cellcolor{red!5} AR-GCN$_{50}$ & \cellcolor{red!5} AR-GCN$_{100}$ \\
      \midrule

      XL-n3241-k115 & 31.58 & 10.25 & 9.33 & 25.51 & 9.78 & 11.44 & \underline{6.54} & OOM & \textbf{4.66} & 10.61 & \textbf{4.66} \\
      XL-n3287-k30 & 546.59 & 39.16 & 46.19 & 32.16 & 23.49 & 30.15 & 24.40 & OOM & \textbf{9.70} & \underline{12.01} & 12.58 \\
      XL-n3334-k934 & 12.04 & 9.46 & 70.80 & \underline{4.77} & 9.15 & 29.60 & \textbf{3.63} & OOM & 7.12 & 8.46 & 6.70 \\
      XL-n3408-k524 & 34.20 & 13.27 & 33.68 & 8.51 & 7.28 & 7.66 & \textbf{4.71} & OOM & \underline{5.53} & 7.97 & 6.30 \\
      XL-n3484-k436 & 41.45 & 4.87 & 14.75 & 5.56 & 17.64 & 2.73 & 2.08 & OOM & \underline{1.09} & \textbf{0.95} & 4.14 \\
      XL-n3561-k229 & 242.19 & 26.70 & 10.04 & 14.37 & 11.36 & 12.68 & \underline{5.15} & OOM & \textbf{3.83} & 6.88 & 6.10 \\
      XL-n3640-k211 & 518.59 & 38.47 & 9.33 & 14.94 & 12.39 & 10.75 & 6.52 & OOM & \textbf{2.68} & 4.98 & \underline{4.33} \\
      XL-n3721-k77 & 509.42 & 25.88 & 16.23 & 17.45 & 14.94 & 20.60 & 8.98 & OOM & \textbf{7.12} & 7.87 & \underline{7.19} \\
      XL-n3804-k29 & 1196.24 & 79.78 & 24.66 & 33.86 & 30.21 & 20.16 & 26.33 & OOM & \textbf{13.01} & 15.44 & \underline{14.40} \\
      XL-n3888-k1010 & 23.84 & 10.14 & 68.11 & 12.21 & \underline{9.39} & 29.15 & \textbf{8.69} & OOM & 18.25 & 12.24 & 15.99 \\
      XL-n3975-k687 & 197.14 & 23.99 & 23.45 & 8.04 & 10.19 & 15.51 & 5.02 & OOM & 4.54 & \textbf{3.87} & \underline{4.48} \\
      XL-n4063-k347 & 180.55 & 14.11 & 15.88 & 8.33 & 6.07 & 6.65 & 6.18 & OOM & \underline{3.82} & 5.91 & \textbf{3.56} \\
      XL-n4153-k291 & 36.44 & 9.41 & 16.81 & 7.83 & 7.36 & 9.94 & \underline{4.46} & OOM & \textbf{3.60} & 8.08 & 4.90 \\
      XL-n4245-k203 & 117.36 & 20.97 & 9.80 & 10.75 & 12.87 & 9.33 & 7.10 & OOM & \textbf{2.10} & 2.90 & \underline{2.63} \\
      XL-n4340-k148 & 84.91 & 20.19 & 10.18 & 11.76 & 9.69 & 10.42 & 8.08 & OOM & \textbf{3.71} & 4.62 & \underline{4.28} \\
      XL-n4436-k48 & 431.67 & 42.19 & 30.93 & 29.54 & 21.61 & 26.58 & 20.36 & OOM & \textbf{7.91} & 11.91 & \underline{10.43} \\
      XL-n4535-k1134 & 76.94 & 5.09 & 54.56 & 6.91 & 33.96 & 4.91 & \underline{1.27} & OOM & 3.10 & \textbf{0.56} & 31.91 \\
      XL-n4635-k790 & 195.08 & 33.15 & 20.30 & 10.18 & 7.68 & 19.10 & 14.48 & OOM & 5.57 & \textbf{4.99} & \underline{5.28} \\
      XL-n4738-k487 & 133.55 & 16.63 & 13.95 & 7.45 & 6.55 & 6.63 & 7.92 & OOM & \underline{3.83} & 6.27 & \textbf{3.56} \\
      XL-n4844-k321 & 271.19 & 23.37 & 23.36 & OOM & 11.54 & 54.16 & 7.21 & OOM & 9.72 & \underline{6.83} & \textbf{6.18} \\
      XL-n4951-k203 & 233.71 & 18.97 & 9.42 & OOM & 9.52 & 9.55 & 6.28 & OOM & \textbf{3.30} & 4.11 & \underline{3.68} \\
      XL-n5061-k184 & 155.12 & 18.09 & 16.66 & OOM & 12.75 & 11.99 & 9.58 & OOM & \textbf{3.74} & 4.64 & \underline{4.08} \\
      XL-n5174-k55 & 1272.57 & 84.42 & 32.62 & OOM & 24.82 & 29.36 & 23.63 & OOM & 14.51 & \underline{14.34} & \textbf{12.31} \\
      XL-n5288-k1246 & 42.81 & 15.09 & 47.18 & OOM & 6.24 & \underline{5.95} & 6.87 & OOM & 6.12 & \textbf{3.44} & 8.93 \\
      XL-n5406-k783 & 49.51 & 14.06 & 20.41 & OOM & 7.20 & 7.25 & 2.65 & OOM & 2.91 & \underline{2.63} & \textbf{2.55} \\
      XL-n5526-k553 & 138.77 & OOM & 24.37 & OOM & 16.05 & 10.41 & 8.01 & OOM & \textbf{1.10} & \underline{1.54} & 1.57 \\
      XL-n5649-k401 & OOM & OOM & 30.48 & OOM & 10.30 & 43.84 & \underline{5.78} & OOM & 9.34 & 6.30 & \textbf{5.16} \\
      XL-n5774-k290 & OOM & OOM & 13.14 & OOM & 13.03 & 14.51 & 7.53 & OOM & \textbf{4.62} & 7.91 & \underline{5.82} \\
      XL-n5902-k122 & OOM & OOM & 14.20 & OOM & 13.11 & 12.83 & \underline{9.11} & OOM & \textbf{6.14} & 13.74 & 10.70 \\
      XL-n6034-k61 & OOM & OOM & 35.39 & OOM & 24.60 & 31.27 & 26.64 & OOM & \textbf{8.68} & \underline{11.20} & 12.19 \\
      XL-n6168-k1922 & OOM & OOM & 116.85 & OOM & \textbf{7.20} & 40.60 & \underline{11.24} & OOM & 11.53 & 12.27 & 11.74 \\
      XL-n6305-k1042 & OOM & OOM & 62.20 & OOM & 7.20 & 13.41 & 7.32 & OOM & \underline{6.82} & \textbf{5.33} & 13.00 \\
      XL-n6445-k628 & OOM & OOM & 13.63 & OOM & 6.55 & 5.03 & 4.51 & OOM & \underline{2.73} & 3.02 & \textbf{2.28} \\
      XL-n6588-k473 & OOM & OOM & 15.29 & OOM & 9.95 & 17.91 & 6.51 & OOM & \underline{3.46} & 3.54 & \textbf{2.97} \\
      XL-n6734-k330 & OOM & OOM & 13.93 & OOM & 8.59 & 8.84 & 6.24 & OOM & \textbf{3.00} & 3.67 & \underline{3.28} \\
      XL-n6884-k148 & OOM & OOM & 39.88 & OOM & 14.28 & 36.50 & 10.64 & OOM & \underline{7.67} & 7.76 & \textbf{6.70} \\
      XL-n7037-k38 & OOM & OOM & 41.07 & OOM & 31.20 & 29.05 & \textbf{9.00} & OOM & 16.67 & 15.78 & \underline{15.72} \\
      XL-n7193-k1683 & OOM & OOM & 68.72 & OOM & 8.87 & 8.67 & \underline{5.43} & OOM & 7.36 & \textbf{3.34} & 17.78 \\
      XL-n7353-k1471 & OOM & OOM & 23.13 & OOM & 25.89 & 4.29 & \underline{1.86} & OOM & 2.14 & \textbf{0.84} & 22.75 \\
      XL-n7516-k859 & OOM & OOM & 37.84 & OOM & 7.19 & 13.78 & \underline{5.82} & OOM & OOM & 7.33 & \textbf{3.84} \\
      XL-n7683-k602 & OOM & OOM & 16.50 & OOM & 6.78 & 7.98 & 7.05 & OOM & OOM & \underline{3.11} & \textbf{2.95} \\
      XL-n7854-k365 & OOM & OOM & 49.05 & OOM & 8.59 & 25.76 & 4.68 & OOM & OOM & \underline{3.53} & \textbf{2.90} \\
      XL-n8028-k294 & OOM & OOM & 16.01 & OOM & 14.28 & 16.14 & 13.52 & OOM & OOM & \underline{9.17} & \textbf{9.09} \\
      XL-n8207-k108 & OOM & OOM & 36.46 & OOM & 18.10 & 31.08 & 17.51 & OOM & OOM & \underline{9.06} & \textbf{8.17} \\
      XL-n8389-k2028 & OOM & OOM & 77.49 & OOM & \textbf{4.79} & 17.87 & 6.20 & OOM & OOM & 7.60 & \underline{6.15} \\
      XL-n8575-k1297 & OOM & OOM & 27.03 & OOM & 8.31 & 15.02 & 5.71 & OOM & OOM & \textbf{3.02} & \underline{3.16} \\
      XL-n8766-k1032 & OOM & OOM & 11.26 & OOM & 6.33 & 8.50 & 6.72 & OOM & OOM & \underline{4.08} & \textbf{3.13} \\
      XL-n8960-k634 & OOM & OOM & 11.14 & OOM & 8.21 & 12.23 & 16.70 & OOM & OOM & \underline{2.97} & \textbf{2.42} \\
      XL-n9160-k379 & OOM & OOM & 20.50 & OOM & 16.79 & 52.11 & 13.60 & OOM & OOM & \underline{8.02} & \textbf{6.49} \\
      XL-n9363-k209 & OOM & OOM & 22.91 & OOM & 19.09 & 20.25 & 13.00 & OOM & OOM & \underline{6.34} & \textbf{5.97} \\
      XL-n9571-k55 & OOM & OOM & 38.07 & OOM & 30.78 & 29.34 & 50.74 & OOM & OOM & \underline{18.32} & \textbf{15.52} \\
      XL-n9784-k2774 & OOM & OOM & 78.40 & OOM & 7.97 & 25.19 & \textbf{2.14} & OOM & OOM & \underline{5.48} & 13.71 \\
      XL-n10001-k1570 & OOM & OOM & 23.22 & OOM & 5.66 & 7.22 & \underline{4.93} & OOM & OOM & \textbf{4.47} & 7.31 \\
      \bottomrule
    \end{tabular}
  }
\end{table}

\end{document}